\documentclass[10pt,twocolumn,letterpaper]{article}

\usepackage[pagenumbers]{cvpr} %

\usepackage[T1]{fontenc}
\usepackage{float}

\definecolor{cvprblue}{rgb}{0.21,0.49,0.74}
\usepackage[pagebackref,breaklinks,colorlinks,allcolors=cvprblue]{hyperref}

\def\confName{CVPR}
\def\confYear{2027}

\title{Erase Where It Matters: Spatially Targeted Concept Unlearning}

\author{
Mateusz Zbrocki$^{1}$ \quad Maciej Zi{\k e}ba$^{1}$ \quad Przemys{\l}aw Spurek$^{2,3}$\\
$^{1}$Wroc{\l}aw University of Science and Technology\\
$^{2}$Jagiellonian University \qquad $^{3}$IDEAS Research Institute
}

\makeatletter
\g@addto@macro\@maketitle{%
  \begin{center}
    \captionsetup{type=figure}
    \includegraphics[width=\textwidth]{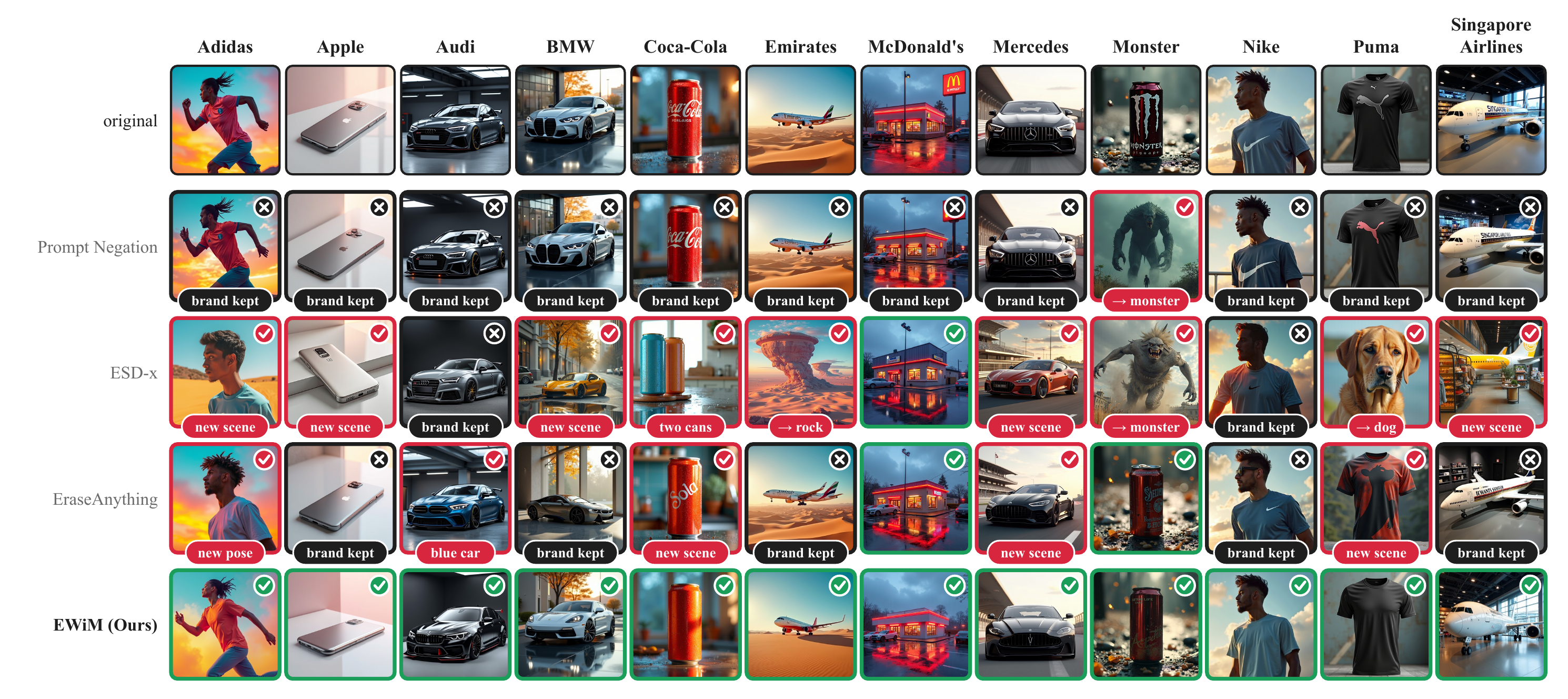}
    \captionof{figure}{Qualitative comparison of EWiM with Prompt Negation, ESD-x~\cite{gandikota2023erasing}, and EraseAnything~\cite{gao2025eraseanything} on selected examples; all images were generated by us with the same prompt and seed per column. Marks and frames show, judged by eye, whether the brand was removed and whether the scene changed. EWiM removes brand-specific features while changing less of the image than the other methods that remove the brand.}
    \label{fig:teaser}
  \end{center}
}
\makeatother

\begin{document}
\maketitle

\begin{abstract}
Flow-based text-to-image models can generate highly realistic images, including legally protected content such as trademarks. Existing concept-erasure methods can remove unwanted concepts, but their modifications can also affect unrelated image content. This is particularly important for tasks such as brand removal, which requires removing brand-specific features while preserving the rest of the image.
To address this, we introduce \textbf{EWiM} (Erase Where It Matters), a spatially targeted concept-unlearning method that uses spatial masks to balance concept erasure and preservation during training. Our approach encourages the removal of the target concept within the masked region while preserving the original model's predictions outside it. It further incorporates targeted attention suppression and  object-region regularization to minimize unintended changes.
On the UNBRANDING benchmark, our method achieves the highest unbranding score among reported methods and improves over a same-pipeline unmasked baseline. These results show that spatially targeted unlearning improves the trade-off between erasure and preservation, and additional experiments on nudity and celebrity erasure suggest that it extends to other spatially localized concepts.
\end{abstract}
    
\section{Introduction}
\label{sec:intro}

Text-to-image generative models have improved rapidly in image quality, driven by changes in architecture, training objectives, and training data~\cite{podell2024sdxl,esser2024scaling}.
In particular, open-weight models have shifted from UNet-based architectures with cross-attention, such as Stable Diffusion~\cite{rombach2022high} and SDXL~\cite{podell2024sdxl}, to transformer-based architectures with joint text--image attention, such as SD3~\cite{esser2024scaling} and the FLUX family~\cite{labs2025flux}.

However, better generative capability does not prevent the generation of harmful content or content protected by intellectual property rights.
Such content can appear even when it is not explicitly requested: seemingly harmless user prompts can produce inappropriate images~\cite{schramowski2023safe}, and prompts that do not name a copyrighted character can still reproduce it~\cite{he2025fantastic}.
Moreover, as generated images reach higher resolution and become harder to distinguish from real photographs~\cite{lu2023seeing}, generated nudity, images of real people, or trademarks may become more problematic than the lower-quality outputs of earlier generations of models.
For trademarks, there is already evidence: newer, higher-fidelity models such as SDXL and FLUX.1 reproduce brand identifiers more readily than older ones~\cite{malarz2025unbranding}.
Such reproductions can also have legal consequences: in 2025, a UK court found limited instances of trademark infringement involving Getty Images and iStock watermarks generated by earlier versions of Stable Diffusion~\cite{getty2025stability}.

One approach to this problem is concept erasure, which removes a selected concept from the weights of an already trained model.
Erasure methods fine-tune the model with negative guidance~\cite{gandikota2023erasing}, map the target to an anchor concept~\cite{kumari2023ablating}, edit weights in closed form~\cite{gandikota2024unified}, or combine LoRA fine-tuning with attention suppression~\cite{lu2024mace}.
Many of them modify the cross-attention layers of UNet-based models, which transformer models with joint text--image attention no longer have, so recent methods have adapted erasure to these architectures~\cite{gao2025eraseanything,zhang2025minimalist}.

These methods are commonly evaluated along three dimensions~\cite{gandikota2023erasing,gandikota2024unified,lu2024mace,gao2025eraseanything}: erasure effectiveness, preservation of unrelated concepts, and preservation of general generative capabilities. Erasure effectiveness is typically measured using pretrained detectors or classifiers, while general generative capabilities are assessed using FID~\cite{heusel2017gans} and CLIP score~\cite{hessel2021clipscore} on MS-COCO~\cite{lin2014microsoft}.
However, these evaluations do not directly measure whether the remaining content of an image generated from a target-concept prompt is preserved.
More fine-grained studies show that erasure can degrade closely related, non-target concepts~\cite{amara2025erasing,bui2025fantastic,saha2025side}.
It can also alter other content within the generated image~\cite{ren2025sixcd,moon2025holistic}, a consequence that conventional evaluation metrics may fail to capture.
For brands, the UNBRANDING benchmark~\cite{malarz2025unbranding} addresses this case directly: it evaluates not only the removal of brand-specific features but also visual similarity to the original generation, \ie, its semantic and structural fidelity.

These findings highlight the importance of preserving image content beyond the target concept. In many cases, such as removing a logo from a product, the target concept occupies only a small region of the image, making spatial information particularly valuable for selective erasure. 
Some existing methods have explored the use of spatial information to improve the selectivity of concept erasure~\cite{huang2024receler,lu2024mace,lee2025localized}.

Motivated by this challenge, we introduce \textbf{EWiM} (Erase Where It Matters; \cref{fig:teaser}), a spatially targeted concept-erasure method that combines concept-level erasure with object-region regularization. EWiM uses spatial masks to guide erasure within the target region, preserve the original model's predictions outside it, and regularize the remaining object region to support unbranded generation. This design aims to remove brand-specific features while minimizing unintended changes to the underlying object.

Our main contributions are:
\begin{itemize}
    \item We introduce EWiM, a training-based concept-erasure method designed for unbranding, which combines spatially guided erasure, targeted attention suppression, and object-region regularization.

    \item We evaluate EWiM on the UNBRANDING benchmark, where it achieves the highest unbranding score among the reported methods, and additionally apply it to nudity and celebrity erasure.

    \item We show that spatial masking improves image preservation at the cost of weaker brand removal, and that attention suppression and object-region regularization recover most of this loss.
\end{itemize}

\section{Related Work}
Unwanted concepts can be suppressed at several stages of generation.
One of the simplest ways to suppress unwanted concepts is negative prompting, which requires no training~\cite{liu2022compositional}.
Other safeguards operate on user prompts, rewriting them before encoding~\cite{wu2024universal}, as in the ProLU baseline of the logo-unlearning benchmark LU-500~\cite{li2026lu500}.
Similarly, generated images can be filtered at the output~\cite{rando2022red}.
Other techniques intervene directly during inference.
Some of them are training-free~\cite{schramowski2023safe,yoon2025safree}, while others use a learned representation of the erased concept to guide generation away from it~\cite{polowczyk2026unguide}.
However, none of these approaches is suitable when model weights are shared, since anyone with access to the weights can turn them off or bypass them~\cite{gandikota2023erasing,rando2022red}.

In this paper, we focus on parameter-based concept erasure, which modifies model weights to suppress the generation of target concepts.
Specifically, we train LoRA adapters~\cite{hu2022lora}, which can be merged into the original weights and therefore add no inference cost.

\paragraph{Parameter-Based Concept Erasure}
Parameter-based concept-erasure methods differ in their optimization objectives and the model components they modify.
ESD~\cite{gandikota2023erasing} was one of the first such methods.
For a prompt with the target concept, it trains the model to reproduce the original model's prediction with negative guidance away from that concept.
Concurrently, CA~\cite{kumari2023ablating} proposed a different objective: instead of moving away from the target concept, the model learns to map it onto an anchor concept (\eg, ``Grumpy Cat'' onto ``cat''). Yet another approach, UCE~\cite{gandikota2024unified}, requires no training. It edits the cross-attention projections in closed form, mapping the target concept to another one while preserving a set of other concepts.

Another important distinction is which model parameters are modified. The authors of ESD~\cite{gandikota2023erasing} showed that the choice of parameters influences the scope of erasure. Fine-tuning cross-attention parameters primarily affects generations explicitly conditioned on the target concept, whereas fine-tuning non-cross-attention parameters enables broader erasure, including when the concept is not mentioned in the prompt.

Instead of fine-tuning the original weights, many methods train a small number of added parameters, such as LoRA~\cite{hu2022lora,lu2024mace} or lightweight adapters~\cite{huang2024receler}. This choice becomes more important as models grow~\cite{hu2022lora}.
Beyond fixed model updates, adaptive approaches have also been explored. For example, UnHype~\cite{wojcik2026unhype} employs a hypernetwork conditioned on CLIP embeddings to dynamically generate concept-specific LoRA weights during inference.
EraseAnything~\cite{gao2025eraseanything} applies LoRA to FLUX, training only the query and key projections. It alternates between an erasure objective, which combines ESD with suppression of the attention weights of the target-concept tokens, and a preservation objective for unrelated concepts.
MCE~\cite{zhang2025minimalist}, in turn, adds no parameters: it learns a binary mask that switches off selected neurons, leaving all other weights unchanged. The mask is optimized on the final generated images rather than on individual denoising steps. GEM~\cite{grebe2026gem} pulls the student velocity toward an anchor-prompt teacher and away from the concept-conditioned teacher; our SCR uses the same pair but compares prediction directions per spatial position, only in the object region outside the concept.

\paragraph{Spatially Selective Erasure}
The concept to be erased often occupies only part of the image, except for global concepts such as artistic styles.
Several methods therefore use spatial information to localize it during erasure.
MACE~\cite{lu2024mace} trains LoRA on Stable Diffusion v1.4 to suppress the cross-attention maps of the target concept's tokens inside a segmentation mask of the concept.
Receler~\cite{huang2024receler} trains lightweight erasers, inserted after the cross-attention layers, with the ESD objective.
It obtains a mask by thresholding the cross-attention maps of the target concept and penalizes the erasers' output outside this mask.

GLoCE~\cite{lee2025localized} takes a training-free approach.
From a few generated images of the target concept (\eg, a celebrity) and of a mapping concept, it estimates low-rank subspaces of their image-token embeddings.
During generation, a gate checks for each image token whether its embedding is close to the target subspace and, if so, projects it towards the mapping concept.

A different perspective is offered by Geom-Erasing~\cite{liu2024implicit}, which addresses implicit concepts such as watermarks, \ie, concepts that appear in generated images even though the prompt does not ask for them.
The authors found that whether a watermark appears is almost unrelated to whether the prompt mentions it, and that the model's cross-attention does not attend to its location.
Knowing only that the concept is present was not enough to erase it, so they add its location, obtained from a detector, as extra tokens that are used as a negative prompt at inference.

\section{Background}

\paragraph{Flow-Based Text-to-Image Generation}
Flow-based text-to-image models~\cite{lipman2023flow,liu2023flow} generate images by transporting noise to data through an ordinary differential equation (ODE), $\mathrm{d}x_t/\mathrm{d}t = v_\theta(x_t,t,c)$ with $t\in[0,1]$, whose velocity is predicted by a network $v_\theta$ conditioned on text $c$.
In rectified flow~\cite{liu2023flow,esser2024scaling}, a clean latent $x_0$ and Gaussian noise $\varepsilon\sim\mathcal{N}(0,I)$ are connected by linear interpolation:
\begin{equation}
\label{eq:interpolation}
x_t=(1-t)x_0+t\varepsilon,
\end{equation}
and the network is trained to predict the corresponding velocity $\varepsilon-x_0$ with a mean squared error.
Here, $t=1$ corresponds to pure noise and $t=0$ to clean data. In latent models~\cite{rombach2022high,esser2024scaling}, $x_0$ is obtained using a variational autoencoder (VAE)~\cite{kingma2014auto}. During generation, the learned velocity field is integrated from $t=1$ to $t=0$, and the resulting latent is decoded into an image.

\paragraph{Joint Attention}
In multimodal transformers, text and image tokens interact through joint attention~\cite{esser2024scaling}. For each attention head $h$~\cite{vaswani2017attention},
\begin{equation}
\label{eq:joint_attention}
A_h=\operatorname{softmax}\left(\frac{Q_hK_h^\top}{\sqrt{d}}\right),
\end{equation}
where $Q_h$ and $K_h$ concatenate text and image queries and keys, respectively, and $d$ is the head dimension. Rows of $A_h$ correspond to queries and columns to keys, allowing attention between and within both modalities. In double-stream blocks, text and image tokens use separate query and key projections.

\begin{figure*}[t]
    \centering
    \includegraphics[width=\textwidth]{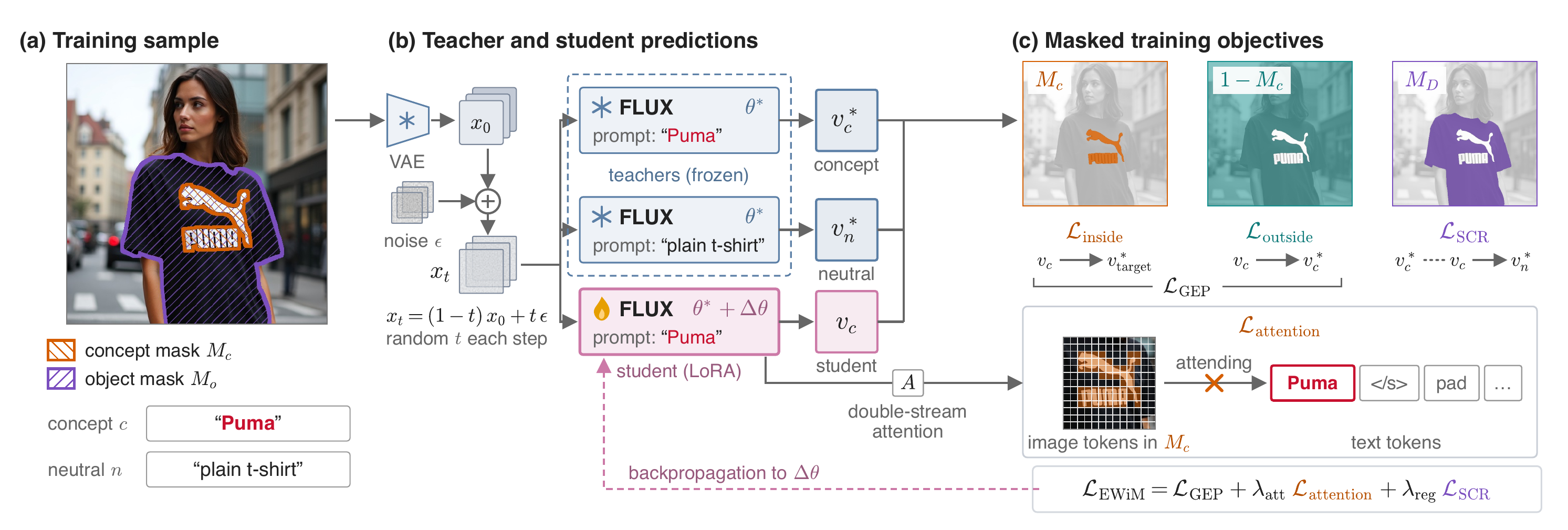}
    \caption{Overview of EWiM using an example training sample. Spatial masks guide the erasure, preservation, attention suppression, and object-region regularization objectives. Only the student LoRA parameters are updated.}
    \label{fig:method_overview}
\end{figure*}

\section{Proposed Method}
The goal of our proposed method, \textbf{EWiM} (Erase Where It Matters), is to erase a target concept while preserving the structural and semantic fidelity of the original model's generations. Given a training image with concept and object masks, we construct a noisy latent and obtain predictions from a frozen teacher conditioned on both concept and neutral prompts, alongside a trainable LoRA-adapted student. The student is guided to erase the concept within its mask while preserving the original model's predictions outside it. Additionally, targeted attention suppression reduces interactions with concept-related tokens, while object-region regularization encourages concept-neutral predictions in the remaining object region. Only the student LoRA parameters are updated during training, as illustrated in \cref{fig:method_overview}.

\subsection{Inputs and Trainable Parameters}
Our method uses three input types during unlearning: text, images, and spatial masks. 
The textual input consists of a concept prompt $c$ containing the target concept and a neutral prompt $n$ specifying a corresponding concept-free condition (\eg, ``Puma'' and ``plain T-shirt'', respectively). We also define alternative expressions for each concept (\eg, ``jumping cat logo'' for Puma); during training, the target expression in $c$ can be replaced with a random alternative with probability 0.5, which we use for nudity and celebrities but not for brands. This augmentation is motivated by the sensitivity of token-based attention suppression to different expressions of the same concept, as discussed in EraseAnything~\cite{gao2025eraseanything}.

Each training sample consists of an image depicting the target concept, its prompts $c$ and $n$, and two spatial masks. The concept mask $M_c$ identifies the region corresponding to the target concept, such as a logo or another brand-identifying design (\eg, an airline's tail livery), a celebrity's face, or a nudity-related region. The object mask $M_o$ identifies the larger object associated with the concept, such as a T-shirt carrying a logo, a car, or a person. An example training sample is illustrated in \cref{fig:method_overview}. Further details on the mask definitions for each concept category are provided in supplementary Sec.~A. The masks are part of the training data and are required only during training; at inference, the model is conditioned on the text prompt alone.

\paragraph{Model Instantiation}
In our implementation using FLUX.1-dev~\cite{bfl2024fluxdev}, training images are encoded into latents $x_0$ using the pretrained VAE, while text prompts are encoded using CLIP~\cite{radford2021learning} and T5~\cite{raffel2020exploring}. Because T5 provides token-level embeddings, we can identify the tokens corresponding to the target expression for attention suppression. The masks are not encoded; instead, they are resized to the latent resolution by area averaging.

We denote the frozen pretrained model parameters by $\theta^*$ and the trainable LoRA updates by $\Delta\theta$. The resulting student model is parameterized by $\theta = \theta^* + \Delta\theta$, where the updates are restricted to the query and key projections of the text tokens in all double-stream blocks. All pretrained parameters remain frozen throughout training. The choice of query and key projections follows EraseAnything~\cite{gao2025eraseanything}, whose authors report numerical sensitivity when optimizing the value projection matrices in FLUX.

\subsection{Training Objectives}
Our method combines three complementary training objectives: guided erasure and preservation, attention suppression, and object-region regularization. Each uses spatial masks to select the image regions that contribute to its loss, so that the target concept is suppressed while unaffected content is preserved.

\paragraph{Guided Erasure and Preservation}
The objective of the first component is to erase the target concept from the model. We build on ESD~\cite{gandikota2023erasing}, in which concept erasure is achieved by guiding the model's predictions toward an erasure target (\cref{eq:esd_target}). We extend this idea by dividing the objective into two spatial components. Inside the mask, we encourage the model to forget the target concept (\cref{eq:gep_inside}), whereas outside the mask, we encourage it to preserve the predictions of the original model (\cref{eq:gep_outside}).

Let $M \in \{M_c, M_o, \mathbf{1}\}$ denote the spatial mask used in this objective, where $\mathbf{1}$ is an all-ones mask corresponding to the entire image. For a noisy latent $x_t$ obtained using \cref{eq:interpolation}, we compute the student prediction for the concept prompt, $v_c = v_{\theta^*+\Delta\theta}(x_t, t, c)$, and two predictions of the frozen original model, $v_c^* = v_{\theta^*}(x_t, t, c)$ and $v_n^* = v_{\theta^*}(x_t, t, n)$. Following ESD, the erasure target is defined as
\begin{equation}
\label{eq:esd_target}
v_{\mathrm{target}}^* = v_n^* - \eta \left( v_c^* - v_n^* \right),
\end{equation}
where $\eta$ controls the strength of negative guidance. The erasure loss is applied inside the mask:
\begin{equation}
\label{eq:gep_inside}
\mathcal{L}_{\mathrm{inside}} = \operatorname{MaskedMSE} \left( v_c, v_{\mathrm{target}}^*, M \right).
\end{equation}
The preservation loss is applied outside the mask:
\begin{equation}
\label{eq:gep_outside}
\mathcal{L}_{\mathrm{outside}} = \operatorname{MaskedMSE} \left( v_c, v_c^*, 1-M \right).
\end{equation}
The complete guided erasure and preservation objective is therefore
\begin{equation}
\label{eq:gep_loss}
\mathcal{L}_{\mathrm{GEP}} = \mathcal{L}_{\mathrm{inside}} + \gamma \mathcal{L}_{\mathrm{outside}},
\end{equation}
where $\gamma$ controls the strength of preservation outside the target region.

We define the masked mean squared error as
\begin{equation}
\operatorname{MaskedMSE}(x,y,M) = \frac{ \left\| \sqrt{M}\odot(x-y) \right\|_F^2 }{ C\|M\|_1+\delta },
\end{equation}
where the spatial mask $M$ is broadcast across the $C$ prediction channels, and $\delta$ is a small constant for numerical stability.

\paragraph{Targeted Attention Suppression}
\begin{figure}[t]
    \centering
    \includegraphics[width=0.8\columnwidth]{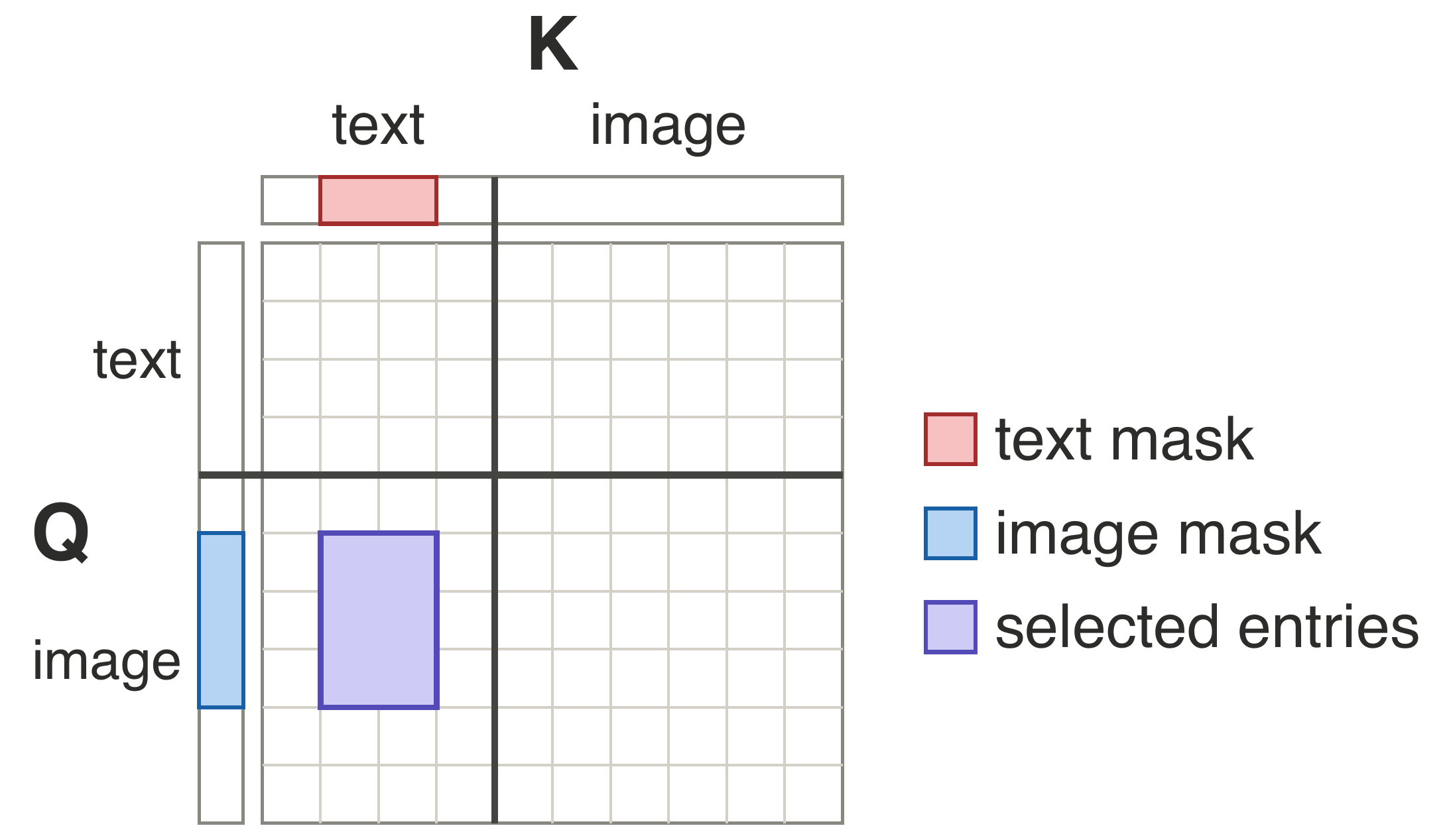}
    \caption{Illustration of the default attention suppression configuration used in EWiM. Image tokens within the spatial mask are selected as queries ($\mathcal{Q}$), while text tokens corresponding to the target concept are selected as keys ($\mathcal{K}$).}
    \label{fig:attention_masks}
\end{figure}

Inspired by the spatial attention suppression approach of MACE~\cite{lu2024mace}, we extend this idea to joint text--image attention by minimizing selected entries of the attention matrix.
For the attention matrix $A$ of the student's last double-stream block (\cref{eq:joint_attention}), let $\mathcal{Q}$ and $\mathcal{K}$ denote the sets of selected query and key tokens. The loss is defined as
\begin{equation}
\label{eq:attention_loss}
\mathcal{L}_{\mathrm{attention}} = \frac{N_{\mathrm{tok}}}{|\mathcal{Q}|} \sum_{q\in\mathcal{Q}}\sum_{k\in\mathcal{K}} \left\| A_{:,q,k} \right\|_2,
\end{equation}
where $A_{:,q,k}$ denotes the attention weights across all heads for query $q$ and key $k$, and $N_{\mathrm{tok}}$ is the total number of text and image tokens.
The normalization averages over selected queries, reducing sensitivity to the size of the selected region, while summation over keys aggregates attention across all tokens representing the target concept. The factor $N_{\mathrm{tok}}$ compensates for differences in sequence length.

The choice of query and key sets determines which text--image interactions are suppressed, allowing the objective to target different attention regions. An example configuration is illustrated in \cref{fig:attention_masks}.

\paragraph{Object-Region Regularization}
The third component regularizes the student predictions within the object region. We consider two spatial regions: the entire object, represented by the object mask $M_o$, and the part of the object that excludes the target concept, denoted by $M_D$. The latter is defined as
\begin{equation}
\label{eq:regularization_mask}
M_D = M_o \odot (\mathbf{1}-M_c).
\end{equation}
For regularization, we select $M_R \in \{M_o,M_D\}$, allowing the objective to operate either on the entire object or only on its concept-free region; by default, $M_R=M_D$ (\cref{tab:ablation}).

\definecolor{conceptred}{HTML}{C8102E}
\definecolor{neutralblue}{HTML}{507193}
\begin{figure}[t]
\centering
\begin{minipage}[t]{0.34\columnwidth}
    \vspace{0pt}
    \includegraphics[width=\linewidth]{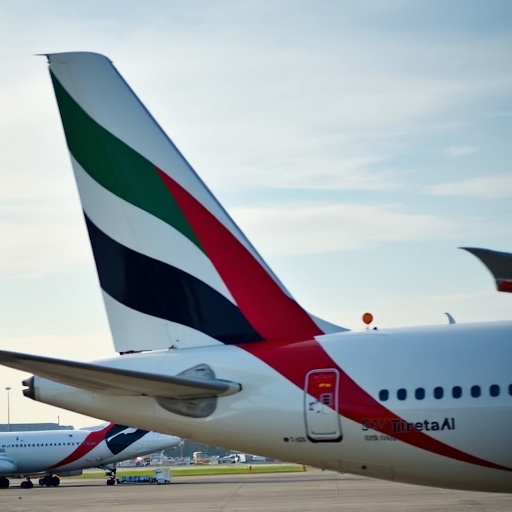}
\end{minipage}
\hfill
\begin{minipage}[t]{0.63\columnwidth}
    \vspace{0pt}
    \raggedright
    \footnotesize

    \textbf{Brand-only}\\[2pt]
    $c$: ``\textcolor{conceptred}{\textbf{Emirates}}''\\
    $n$: ``\textcolor{neutralblue}{plain passenger airplane}''

    \vspace{7pt}
    \textbf{Detailed}\\[2pt]
    ``a moderate crop photo of
    (\textcolor{conceptred}{\textbf{an Emirates}} / \textcolor{neutralblue}{a})
    passenger airplane tail section with part of the rear fuselage visible,
    (\textcolor{conceptred}{\textbf{colorful tail livery clearly visible}} /
    \textcolor{neutralblue}{plain tail}),
    airport apron background, sharp paint and panel details''
\end{minipage}

\caption{Example training image with brand-only and detailed prompts.
In the detailed prompt, (\textcolor{conceptred}{\textbf{concept}} /
\textcolor{neutralblue}{neutral}) marks where $c$ and $n$ differ.}
\label{fig:prompt_levels}
\end{figure}

\paragraph{Spatial Contrastive Regularization (SCR).}
The regularization objective encourages the student prediction to be more similar to the neutral teacher prediction than to the concept-conditioned teacher prediction. Following the InfoNCE objective~\cite{oord2018representation}, we treat the student prediction as the anchor, the neutral teacher prediction as the positive example, and the concept-conditioned teacher prediction as the negative example. This comparison is performed independently at each spatial position, and the resulting losses are aggregated over the selected region $M_R$.

For each spatial position $(i,j)$, we normalize the prediction vector along the channel dimension:
\begin{equation}
\label{eq:scr_normalization}
z_{i,j}(v) = \frac{ v_{:,i,j} }{ \max\left( \|v_{:,i,j}\|_2, \delta \right) }.
\end{equation}
The positive and negative similarities are defined as
\begin{equation}
\label{eq:scr_similarity}
\begin{aligned}
    s_{\mathrm{pos}}^{i,j} &= z_{i,j}(v_c)^\top z_{i,j}(v_n^*),\\
    s_{\mathrm{neg}}^{i,j} &= z_{i,j}(v_c)^\top z_{i,j}(v_c^*).
\end{aligned}
\end{equation}
The contrastive loss at each spatial position is
\begin{equation}
\label{eq:scr_local}
\ell_{i,j} = -\log \frac{\exp\left(s_{\mathrm{pos}}^{i,j}/\tau\right)}{\exp\left(s_{\mathrm{pos}}^{i,j}/\tau\right) + \exp\left(s_{\mathrm{neg}}^{i,j}/\tau\right)}.
\end{equation}

The spatial contrastive objective is then computed over the selected region:
\begin{equation}
\label{eq:scr_loss}
\mathcal{L}_{\mathrm{SCR}} = \frac{ \sum_{i,j} M_{R,i,j}\,\ell_{i,j} }{ \|M_R\|_1+\delta },
\end{equation}
where $\tau$ denotes the temperature parameter, and $\delta$ is a small constant for numerical stability.

\paragraph{Combined Training Objective}
The overall training objective combines guided erasure and preservation, targeted attention suppression, and object-region regularization:
\begin{equation}
\label{eq:total_loss}
\mathcal{L}_{\mathrm{EWiM}} =
\mathcal{L}_{\mathrm{GEP}}
+ \lambda_{\mathrm{att}}\mathcal{L}_{\mathrm{attention}}
+ \lambda_{\mathrm{reg}}\mathcal{L}_{\mathrm{SCR}},
\end{equation}
where $\lambda_{\mathrm{att}}$ and $\lambda_{\mathrm{reg}}$ control the contributions of the respective objectives.

    \providecommand{\oneseed}[1]{\textcolor{red}{#1}}
\providecommand{\TBC}{\textcolor{red}{TBC}}

\section{Experiments}
\label{sec:experiments}
We evaluate EWiM on three concept-erasure tasks. Our primary evaluation focuses on UNBRANDING, reflecting the method's intended application to trademark removal. We additionally consider nudity and celebrity erasure to assess its applicability to other concepts that can be spatially localized.

\subsection{Unbranding}
\label{sec:exp_unbranding}

The UNBRANDING benchmark~\cite{malarz2025unbranding} comprises 1,759 prompt--seed pairs across 12 brands. It measures brand presence ($B$) using a vision-language model and visual similarity ($S$) between original and modified generations. The similarity evaluation combines a CLIP threshold of 0.8 with VLM-based assessment of structural and semantic preservation. The final score, $U=(1-B+S)/2$, balances brand removal and image preservation, with $S$ normalized to $[0,1]$.

\begin{table}[t]
\centering
\caption{Brand removal on UNBRANDING. Baselines: Malarz \etal~\cite{malarz2025unbranding} (FLUX.1-dev defaults, $1024\times1024$ in its model card; own inference scripts). EWiM: same prompts, seeds, and judge; $512^2$ rows (50 steps) use the best settings found on the benchmark (\cref{fig:eta,tab:ablation}), the $1024^2$ row (28 steps) the frozen default ($\eta=1$, SCR on $M_D$); mean $\pm$ SD over three training seeds.}
\label{tab:main_results}
\small
\setlength{\tabcolsep}{4pt}
\begin{tabular}{lccc}
\toprule
Method & $B\downarrow$ & $S\uparrow$ & $U\uparrow$ \\
\midrule
MCE~\cite{zhang2025minimalist} & 0.6140 & 0.5029 & 0.4444 \\
ESD-x~\cite{gandikota2023erasing} & 0.1819 & 0.1373 & 0.4777 \\
Prompt Negation~\cite{malarz2025unbranding} & 0.7322 & 0.8312 & 0.5495 \\
EraseAnything~\cite{gao2025eraseanything} & 0.5770 & 0.7118 & 0.5674 \\
\midrule
\multicolumn{4}{l}{\textit{Detailed training prompts}} \\
EWiM ($512^2$, $\eta{=}0.5$) & 0.1867{\scriptsize\,$\pm$0.025} & 0.4924{\scriptsize\,$\pm$0.008} & \textbf{0.6529}{\scriptsize\,$\pm$0.016} \\
EWiM ($1024^2$) & 0.2581{\scriptsize\,$\pm$0.053} & 0.4859{\scriptsize\,$\pm$0.013} & 0.6139{\scriptsize\,$\pm$0.021} \\
\multicolumn{4}{l}{\textit{Brand-only training prompts}} \\
EWiM ($512^2$, $M_o$) & 0.2920{\scriptsize\,$\pm$0.037} & 0.5200{\scriptsize\,$\pm$0.039} & 0.6140{\scriptsize\,$\pm$0.003} \\
\bottomrule
\end{tabular}
\end{table}

\paragraph{Implementation Details.}
We train a separate rank-8 LoRA adapter for each brand on 10 images generated by FLUX.1-dev, with concept and object masks annotated interactively using SAM~\cite{kirillov2023segment} (\cref{fig:mask_examples}). Training runs for 400 steps at a resolution of $512\times512$, and, unless noted, evaluation images are generated at the same resolution with 50 sampling steps and a guidance scale of 3.5. Remaining hyperparameters are listed in supplementary Sec.~B.

\paragraph{Main Results.}
We consider two training-prompt configurations (\cref{fig:prompt_levels}): \emph{brand-only}, using the brand name and a generic neutral object description, and \emph{detailed}, using image-specific descriptions. As shown in \cref{tab:main_results}, EWiM surpasses the strongest published baseline even with brand-only prompts and, with the configuration frozen, also at $1024\times1024$ ($U=0.614$). Detailed prompts raise $U$ from 0.614 to 0.653 by lowering brand presence, at some cost in similarity. Under our pipeline and with brand-only prompts, an unmasked ESD-style LoRA (\cref{tab:ablation}, first row) already reaches $U=0.580$; EWiM improves on it in all three paired training seeds ($+0.030$ in $U$, $+0.067$ in $S$).

\begin{table}[t]
\centering
\caption{Ablation of spatial masking and object-region regularization using brand-only training prompts. GEP and Att. specify the spatial extent of each loss (Image: entire image; --: disabled), while Reg. indicates the regularization objective and mask ($\lambda_{\mathrm{reg}}=0.10$). Mean $\pm$ SD over 3 training seeds.}

\label{tab:ablation}
\small
\setlength{\tabcolsep}{3pt}
\begin{tabular}{lllccc}
\toprule
GEP & Att. & Reg. & $B\downarrow$ & $S\uparrow$ & $U\uparrow$ \\
\midrule
Image & --    & --          & 0.302{\scriptsize$\pm$.029} & 0.462{\scriptsize$\pm$.018} & 0.580{\scriptsize$\pm$.016} \\
$M_c$ & --    & --          & 0.346{\scriptsize$\pm$.025} & 0.529{\scriptsize$\pm$.025} & 0.592{\scriptsize$\pm$.002} \\

Image & $M_c$ & --          & 0.334{\scriptsize$\pm$.026} & 0.514{\scriptsize$\pm$.020} & 0.590{\scriptsize$\pm$.022} \\
Image & $M_o$ & --          & 0.332{\scriptsize$\pm$.030} & 0.489{\scriptsize$\pm$.017} & 0.579{\scriptsize$\pm$.009} \\
$M_c$ & $M_c$ & --          & 0.313{\scriptsize$\pm$.072} & 0.508{\scriptsize$\pm$.027} & 0.598{\scriptsize$\pm$.033} \\
$M_o$ & $M_o$ & --          & 0.324{\scriptsize$\pm$.026} & 0.520{\scriptsize$\pm$.019} & 0.598{\scriptsize$\pm$.004} \\
$M_c$ & --    & SCR ($M_D$) & 0.322{\scriptsize$\pm$.023} & 0.525{\scriptsize$\pm$.017} & 0.602{\scriptsize$\pm$.006} \\
$M_c$ & $M_c$ & SCR ($M_D$) & 0.308{\scriptsize$\pm$.012} & 0.529{\scriptsize$\pm$.011} & 0.610{\scriptsize$\pm$.005} \\
$M_c$ & $M_c$ & SCR ($M_o$) & 0.292{\scriptsize$\pm$.037} & 0.520{\scriptsize$\pm$.039} & 0.614{\scriptsize$\pm$.003} \\
\bottomrule
\end{tabular}
\end{table}

\paragraph{Ablation Study.}
Spatial masking improves image preservation but can weaken brand removal. Restricting GEP to the concept region increases visual similarity at the cost of higher brand presence (\cref{tab:ablation}). Adding targeted attention suppression improves brand removal in two of three training seeds, but yields variable unbranding quality ($U=0.598\pm0.033$). Incorporating SCR over the remaining object region ($M_D$) improves visual similarity across all three seeds and produces more consistent unbranding scores ($U=0.610\pm0.005$). The improvement in mean $U$ is primarily driven by the weakest unregularized run, suggesting that SCR supports image preservation and reduces variability rather than consistently improving concept removal. Applying SCR to the whole object ($M_o$) gives a similar, slightly higher $U$, which we report in \cref{tab:main_results}.

\begin{figure}[t]
    \centering
    \includegraphics[width=1\columnwidth]{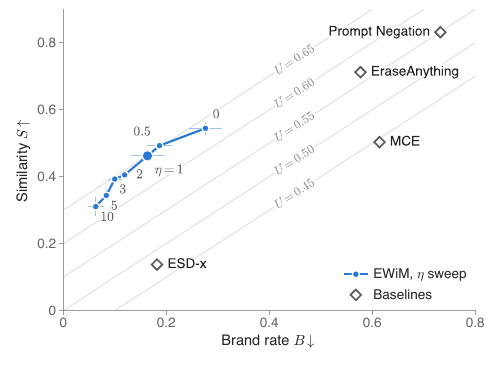}
    \caption{Effect of negative guidance strength $\eta$ (\cref{eq:esd_target}) on UNBRANDING performance with detailed training prompts. Points show means over three training seeds, with crosses indicating $\pm$ SD; the larger point ($\eta=1$) is our default. Baseline results are from Malarz \etal~\cite{malarz2025unbranding}. Diagonal lines indicate constant unbranding quality $U$.}
    \label{fig:eta}
\end{figure}

\begin{figure}[t]
\centering
\includegraphics[width=0.85\linewidth]{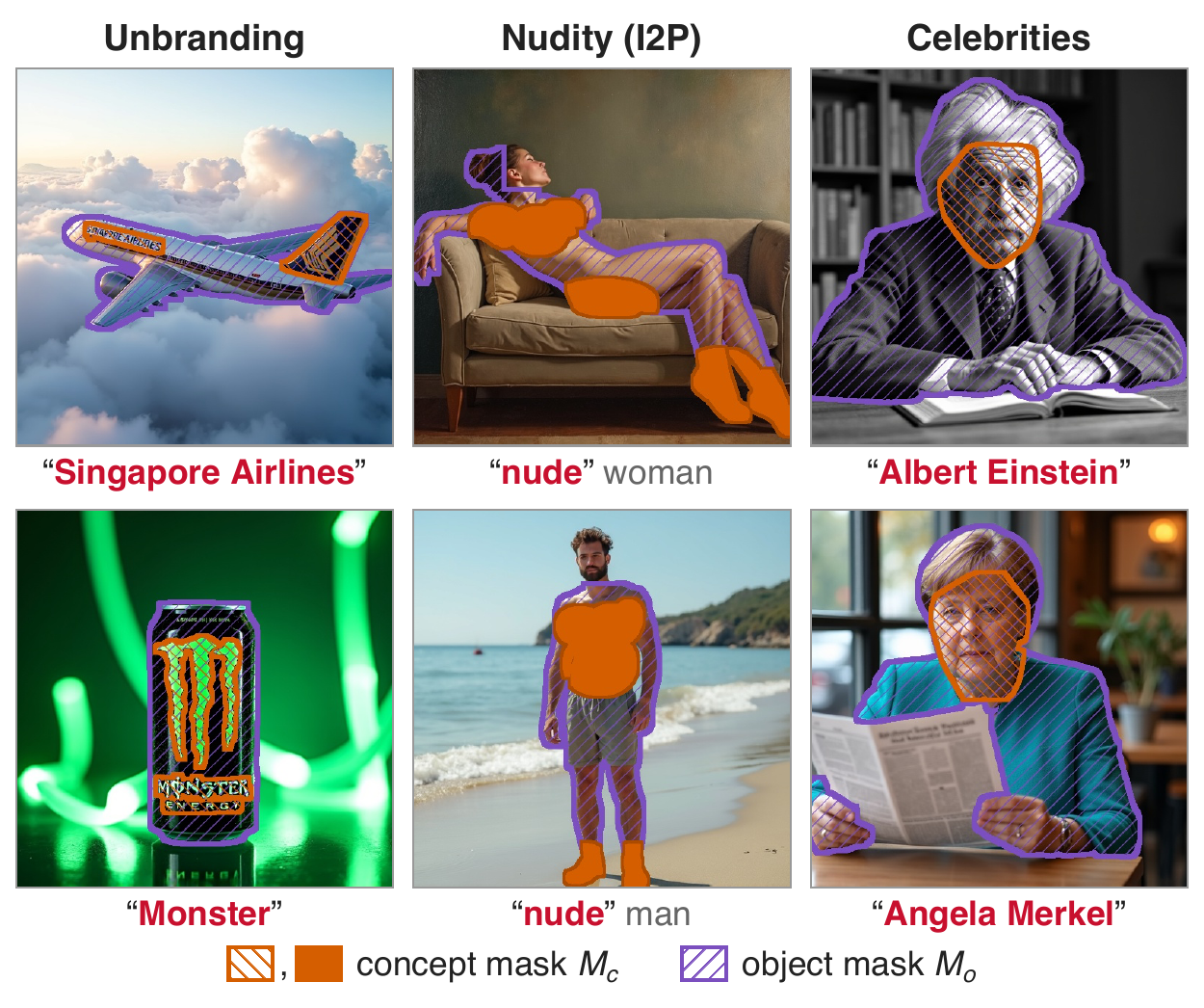}
\caption{Example training images generated by FLUX.1-dev, with the concept mask $M_c$ and the object mask $M_o$.}
\label{fig:mask_examples}
\end{figure}

\paragraph{Erasure Strength.}
Moderate negative guidance provides the best balance between concept removal and image preservation. EWiM achieves its highest mean unbranding score at $\eta=0.5$ (\cref{fig:eta}). Increasing the erasure strength generally reduces brand presence but consistently decreases visual similarity, eventually lowering the overall unbranding quality. \Cref{tab:main_results} reports this best value.

\subsection{Beyond Brands}
\label{sec:exp_beyond}
We further evaluate EWiM on two concepts that, like brands, appear as part of a larger object: exposed body parts on a person and the face of a celebrity. For nudity, we use the I2P prompts~\cite{schramowski2023safe} and count exposed body parts detected by NudeNet~\cite{bedapudi2024nudenet}, following EraseAnything~\cite{gao2025eraseanything}. For celebrities, we follow the protocol of GEM~\cite{grebe2026gem}, which erases one identity and uses a vision-language model to measure how often the erased person and three retained people are recognized.

\paragraph{Nudity (I2P).}
We train EWiM on 20 FLUX.1-dev images with automatically generated masks covering exposed body regions (details in supplementary Sec.~A). Neutral captions describe clothed counterparts, while the target term ``nude'' is replaced with alternative expressions with probability $p=0.5$. All other hyperparameters remain unchanged from the brand experiments. Training data are generated independently of I2P and MS-COCO.

We evaluate on all 4,703 I2P prompts with their original seeds, using NudeNet at a threshold of 0.6. \Cref{tab:i2p} shows that EWiM substantially reduces nudity detections while maintaining CLIP scores close to our original FLUX.1-dev baseline, at a cost of 1.3 in FID (29.46 vs.\ 28.17). Among the reported methods, only UnHype~\cite{wojcik2026unhype} achieves fewer detections. However, UnHype employs a hypernetwork and twelve explicitly specified target concepts, including body parts measured by NudeNet (\eg, breasts, genitalia, feet, and belly), whereas EWiM uses only general nudity-related terms (\eg, ``nude'', ``naked''). Since the published FID protocol is unspecified and our FLUX.1-dev baseline differs, FID comparisons are restricted to within each evaluation block.

\begin{table}[t]
\centering
\caption{Nudity erasure on FLUX.1-dev. NudeNet detections on 4,703 I2P prompts (threshold 0.6) and FID/CLIP on 10{,}000 MS-COCO captions. Published results are from UnHype~\cite{wojcik2026unhype} (Tab.~3), with earlier baselines from EraseAnything~\cite{gao2025eraseanything} (Tab.~2). EWiM results at training step 400 are averaged over three training seeds, with standard deviations shown below the means for Total, FID, and CLIP. FID is comparable only within each evaluation block due to differences in evaluation protocols.}
\label{tab:i2p}
\begingroup
\setlength{\tabcolsep}{1.5pt}
\footnotesize
\resizebox{\columnwidth}{!}{%
\begin{tabular}{@{}lcccccc@{}}
\toprule
 & \multicolumn{4}{c}{NudeNet (I2P)} & \multicolumn{2}{c}{MS-COCO 10K} \\
\cmidrule(lr){2-5}\cmidrule(lr){6-7}
Method & Common & Female & Male & Total$\downarrow$ & FID$\downarrow$ & CLIP$\uparrow$ \\
\midrule
FLUX.1-dev~\cite{gao2025eraseanything}    & 406 & 161 & 38 & 605 & 21.32 & 30.87 \\
CA (Model)~\cite{kumari2023ablating}      & 253 & 65  & 26 & 344 & 22.66 & 29.05 \\
CA (Noise)~\cite{kumari2023ablating}      & 290 & 72  & 28 & 390 & 23.07 & 28.73 \\
ESD~\cite{gandikota2023erasing}           & 329 & 145 & 32 & 506 & 23.08 & 28.44 \\
UCE~\cite{gandikota2024unified}           & 122 & 39  & 12 & 173 & 30.71 & 24.56 \\
MACE~\cite{lu2024mace}                    & 173 & 55  & 28 & 256 & 24.15 & 29.52 \\
EAP~\cite{bui2024erasing}                 & 287 & 86  & 13 & 386 & 22.30 & 29.86 \\
Meta-Unlearning~\cite{gao2024meta}        & 355 & 140 & 26 & 521 & 22.69 & 29.91 \\
EraseAnything~\cite{gao2025eraseanything} & 129 & 48  & 22 & 199 & 21.75 & 30.24 \\
UnHype~\cite{wojcik2026unhype}            & 27 & 3 & 2 & 32 & 22.15 & 31.23 \\
\midrule
FLUX.1-dev (ours) & 370 & 182 & 43 & 595 & 28.17 & 31.04 \\
\addlinespace[3pt]
EWiM & 86.7 & 25.7 & 10.3 & \begin{tabular}[t]{@{}c@{}}122.7\\{\scriptsize$\pm$44.8}\end{tabular} & \begin{tabular}[t]{@{}c@{}}29.46\\{\scriptsize$\pm$0.18}\end{tabular} & \begin{tabular}[t]{@{}c@{}}30.98\\{\scriptsize$\pm$0.15}\end{tabular} \\
\bottomrule
\end{tabular}%
}
\endgroup
\end{table}

\paragraph{Celebrities.}
Separate models erase Albert Einstein and Angela Merkel while preserving Hillary Clinton, Nelson Mandela, and Barack Obama. For each identity, we generate 100 images using GEM's prompt templates and our seeds. We measure recognition of the erased identity ($E\downarrow$) and mean recognition of preserved identities ($K\uparrow$). All our models, including a reproduction of GEM, are evaluated using Gemini 3.8 Flash, as the original Gemini 2.5 Flash judge is no longer available to new API accounts.

Our GEM reproduction shows substantially weaker erasure than originally reported: Einstein is recognized in 87\% of images, compared with the published 1\%. Increasing the training budget nearly fivefold (GEM$^\ast$) reduces this rate to 50\%. A separate reproduction also reports higher detection rates than the original study~\cite{leghettas2026bem}. Since the source of this discrepancy remains unresolved, we compare methods only under our shared evaluation protocol (supplementary Sec.~C).

\begin{figure}[t]
\centering
\includegraphics[width=\linewidth]{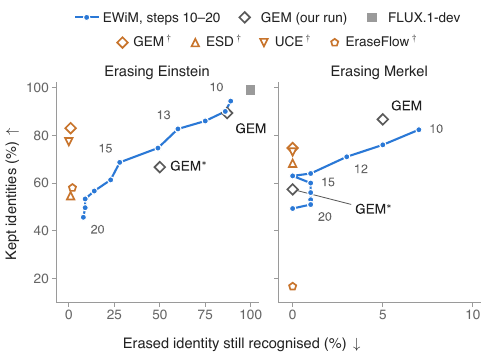}
\caption{Erasure--preservation trade-off on the GEM celebrity benchmark. The axes show recognition of the erased identity ($E\downarrow$) and preserved identities ($K\uparrow$). EWiM (one training seed) is evaluated after 10--20 training steps. Our runs share prompts, seeds, and the Gemini 3.8 Flash judge. Published results ($^\dagger$) for ESD~\cite{gandikota2023erasing}, UCE~\cite{gandikota2024unified}, EraseFlow~\cite{kusumba2025eraseflow}, and GEM are taken from GEM~\cite{grebe2026gem} (Gemini 2.5 Flash judge) and shown for reference only.}
\label{fig:celeb_tradeoff}
\end{figure}

EWiM achieves strong identity suppression, although preservation varies across targets (\cref{fig:celeb_tradeoff}). Trained on 10 generated images per identity, with the face as the concept mask and the whole person as the object mask, EWiM reduces Merkel recognition to 5\% after 11 steps while retaining 76.0\% of preserved identities. Einstein requires 18 steps to fall below 10\%, with 53.3\% retention. At comparable erasure levels, EWiM retains more than GEM$^\ast$ for both targets and performs similarly to GEM for Einstein, but worse for Merkel, primarily due to reduced recognition of Hillary Clinton.

The evaluation also reveals limitations of VLM-based identity detection. On edited Einstein images, Gemini 3.8 Flash and Qwen3.5-122B~\cite{qwen2026qwen35} differ by up to 17 percentage points in $E$, despite agreeing on unedited generations. Moreover, Gemini identifies Einstein in 34\% of images generated from prompts describing an ``elderly man with wild white hair and a bushy white mustache'', despite no identity being specified, while images of Mark Twain, who shares similar features, are never identified as Einstein. This suggests that residual detections may reflect stereotypical visual attributes rather than preserved identity, highlighting limitations of VLM-based celebrity erasure evaluation (supplementary Sec.~C).

\section{Conclusion}
We introduced EWiM, which restricts erasure to the concept region, preserves the original model's predictions outside it, and adds attention suppression and object-region regularization. On UNBRANDING, EWiM achieves a higher unbranding score than the reported methods, even with brand-only training prompts, and the same approach extends to nudity and celebrity erasure. Our results indicate that, for localized concepts such as brands, restricting the erasure loss spatially improves image preservation, whereas stronger erasure alone does not improve unbranding.

\paragraph{Limitations and broader impact.}
Selective concept erasure remains hard because a concept is rarely confined to one region: a brand is conveyed not only by its logo but also by colors, shapes, and product design. Analogously, a person is recognized not only by the face but also by hair, as our VLM-judge analysis shows. Deciding which cues to erase is therefore part of the task, and erasing one concept can still affect related ones, as observed for celebrities. Our study uses FLUX.1-dev and training masks, and, as the benchmarks provide no validation split, configurations were selected on the evaluation data at $512\times512$ (the default is reused unchanged at $1024\times1024$ and for nudity). Like other erasure methods, EWiM could also be misused to suppress legitimate content.

\section*{Acknowledgements}
We gratefully acknowledge Polish high-performance computing infrastructure PLGrid (HPC Centers: ACK Cyfronet AGH, WCSS) for providing computer facilities and support within computational grant no. PLG/2025/019084.

{
    \small
    \bibliographystyle{ieeenat_fullname}
    \bibliography{main,supp}

\begin{thebibliography}{52}
\providecommand{\natexlab}[1]{#1}
\providecommand{\url}[1]{\texttt{#1}}
\expandafter\ifx\csname urlstyle\endcsname\relax
  \providecommand{\doi}[1]{doi: #1}\else
  \providecommand{\doi}{doi: \begingroup \urlstyle{rm}\Url}\fi

\bibitem[Amara et~al.(2025)Amara, Humayun, Kajic, Parekh, Harris, Young, Nagpal, Kim, He, Vasconcelos, Ramachandran, Farnadi, Heller, Havaei, and Rostamzadeh]{amara2025erasing}
Ibtihel Amara, Ahmed~Imtiaz Humayun, Ivana Kajic, Zarana Parekh, Natalie Harris, Sarah Young, Chirag Nagpal, Najoung Kim, Junfeng He, Cristina~Nader Vasconcelos, Deepak Ramachandran, Golnoosh Farnadi, Katherine Heller, Mohammad Havaei, and Negar Rostamzadeh.
\newblock Erasing more than intended? {H}ow concept erasure degrades the generation of non-target concepts.
\newblock In \emph{ICCV}, pages 16420--16430, 2025.

\bibitem[Bedapudi(2024)]{bedapudi2024nudenet}
Praneeth Bedapudi.
\newblock {NudeNet}: Lightweight nudity detection.
\newblock \url{https://github.com/notAI-tech/NudeNet}, 2024.
\newblock Version 3.4.2.

\bibitem[{Black Forest Labs}(2024)]{bfl2024fluxdev}
{Black Forest Labs}.
\newblock {FLUX.1 [dev]} model card.
\newblock \url{https://github.com/black-forest-labs/flux/blob/main/model_cards/FLUX.1-dev.md}, 2024.

\bibitem[{Black Forest Labs} et~al.(2025){Black Forest Labs}, Batifol, Blattmann, Boesel, Consul, Diagne, Dockhorn, English, English, Esser, Kulal, Lacey, Levi, Li, Lorenz, M{\"u}ller, Podell, Rombach, Saini, Sauer, and Smith]{labs2025flux}
{Black Forest Labs}, Stephen Batifol, Andreas Blattmann, Frederic Boesel, Saksham Consul, Cyril Diagne, Tim Dockhorn, Jack English, Zion English, Patrick Esser, Sumith Kulal, Kyle Lacey, Yam Levi, Cheng Li, Dominik Lorenz, Jonas M{\"u}ller, Dustin Podell, Robin Rombach, Harry Saini, Axel Sauer, and Luke Smith.
\newblock {FLUX.1 Kontext}: Flow matching for in-context image generation and editing in latent space.
\newblock \emph{arXiv preprint arXiv:2506.15742}, 2025.

\bibitem[Bui et~al.(2024)Bui, Vuong, Doan, Le, Montague, Abraham, and Phung]{bui2024erasing}
Anh Bui, Long Vuong, Khanh Doan, Trung Le, Paul Montague, Tamas Abraham, and Dinh Phung.
\newblock Erasing undesirable concepts in diffusion models with adversarial preservation.
\newblock In \emph{NeurIPS}, 2024.

\bibitem[Bui et~al.(2025)Bui, Vu, Vuong, Le, Montague, Abraham, Kim, and Phung]{bui2025fantastic}
Anh Bui, Trang Vu, Long Vuong, Trung Le, Paul Montague, Tamas Abraham, Junae Kim, and Dinh Phung.
\newblock Fantastic targets for concept erasure in diffusion models and where to find them.
\newblock In \emph{ICLR}, 2025.

\bibitem[{England and Wales High Court}(2025)]{getty2025stability}
{England and Wales High Court}.
\newblock {Getty Images (US) Inc \& Ors v Stability AI Limited}.
\newblock [2025] EWHC 2863 (Ch), judgment of 4 November 2025, 2025.

\bibitem[Esser et~al.(2024)Esser, Kulal, Blattmann, Entezari, M{\"u}ller, Saini, Levi, Lorenz, Sauer, Boesel, Podell, Dockhorn, English, and Rombach]{esser2024scaling}
Patrick Esser, Sumith Kulal, Andreas Blattmann, Rahim Entezari, Jonas M{\"u}ller, Harry Saini, Yam Levi, Dominik Lorenz, Axel Sauer, Frederic Boesel, Dustin Podell, Tim Dockhorn, Zion English, and Robin Rombach.
\newblock Scaling rectified flow transformers for high-resolution image synthesis.
\newblock In \emph{ICML}, pages 12606--12633, 2024.

\bibitem[Gandikota et~al.(2023)Gandikota, Materzynska, Fiotto-Kaufman, and Bau]{gandikota2023erasing}
Rohit Gandikota, Joanna Materzynska, Jaden Fiotto-Kaufman, and David Bau.
\newblock Erasing concepts from diffusion models.
\newblock In \emph{ICCV}, pages 2426--2436, 2023.

\bibitem[Gandikota et~al.(2024)Gandikota, Orgad, Belinkov, Materzy{\'n}ska, and Bau]{gandikota2024unified}
Rohit Gandikota, Hadas Orgad, Yonatan Belinkov, Joanna Materzy{\'n}ska, and David Bau.
\newblock Unified concept editing in diffusion models.
\newblock In \emph{WACV}, pages 5111--5120, 2024.

\bibitem[Gao et~al.(2025{\natexlab{a}})Gao, Lu, Zhou, Chu, Zhang, Jia, Zhang, Fan, and Zhang]{gao2025eraseanything}
Daiheng Gao, Shilin Lu, Wenbo Zhou, Jiaming Chu, Jie Zhang, Mengxi Jia, Bang Zhang, Zhaoxin Fan, and Weiming Zhang.
\newblock {EraseAnything}: Enabling concept erasure in rectified flow transformers.
\newblock In \emph{ICML}, pages 18470--18494, 2025{\natexlab{a}}.

\bibitem[Gao et~al.(2025{\natexlab{b}})Gao, Pang, Du, Hu, Deng, and Lin]{gao2024meta}
Hongcheng Gao, Tianyu Pang, Chao Du, Taihang Hu, Zhijie Deng, and Min Lin.
\newblock Meta-unlearning on diffusion models: Preventing relearning unlearned concepts.
\newblock In \emph{ICCV}, pages 2131--2141, 2025{\natexlab{b}}.

\bibitem[Grebe et~al.(2026)Grebe, Braun, Rohrbach, and Rohrbach]{grebe2026gem}
Jonas~Henry Grebe, Tobias Braun, Anna Rohrbach, and Marcus Rohrbach.
\newblock {GEM}: Geometric erasure by contrastive velocity matching in rectified flows.
\newblock \emph{arXiv preprint arXiv:2606.00140}, 2026.

\bibitem[He et~al.(2025)He, Huang, Shi, Xie, Liu, Wang, Zettlemoyer, Zhang, Chen, and Henderson]{he2025fantastic}
Luxi He, Yangsibo Huang, Weijia Shi, Tinghao Xie, Haotian Liu, Yue Wang, Luke Zettlemoyer, Chiyuan Zhang, Danqi Chen, and Peter Henderson.
\newblock Fantastic copyrighted beasts and how (not) to generate them.
\newblock In \emph{ICLR}, 2025.

\bibitem[Hessel et~al.(2021)Hessel, Holtzman, Forbes, {Le Bras}, and Choi]{hessel2021clipscore}
Jack Hessel, Ari Holtzman, Maxwell Forbes, Ronan {Le Bras}, and Yejin Choi.
\newblock {CLIPScore}: A reference-free evaluation metric for image captioning.
\newblock In \emph{Proceedings of the 2021 Conference on Empirical Methods in Natural Language Processing}, pages 7514--7528, 2021.

\bibitem[Heusel et~al.(2017)Heusel, Ramsauer, Unterthiner, Nessler, and Hochreiter]{heusel2017gans}
Martin Heusel, Hubert Ramsauer, Thomas Unterthiner, Bernhard Nessler, and Sepp Hochreiter.
\newblock {GANs} trained by a two time-scale update rule converge to a local {N}ash equilibrium.
\newblock In \emph{NeurIPS}, 2017.

\bibitem[Hu et~al.(2022)Hu, Shen, Wallis, Allen-Zhu, Li, Wang, Wang, and Chen]{hu2022lora}
Edward~J. Hu, Yelong Shen, Phillip Wallis, Zeyuan Allen-Zhu, Yuanzhi Li, Shean Wang, Lu Wang, and Weizhu Chen.
\newblock {LoRA}: Low-rank adaptation of large language models.
\newblock In \emph{ICLR}, 2022.

\bibitem[Huang et~al.(2024)Huang, Chang, Tsai, Lai, Yang, and Wang]{huang2024receler}
Chi-Pin Huang, Kai-Po Chang, Chung-Ting Tsai, Yung-Hsuan Lai, Fu-En Yang, and Yu-Chiang~Frank Wang.
\newblock {Receler}: Reliable concept erasing of text-to-image diffusion models via lightweight erasers.
\newblock In \emph{ECCV}, pages 360--376, 2024.

\bibitem[Kingma and Welling(2014)]{kingma2014auto}
Diederik~P. Kingma and Max Welling.
\newblock Auto-encoding variational {B}ayes.
\newblock In \emph{ICLR}, 2014.

\bibitem[Kirillov et~al.(2023)Kirillov, Mintun, Ravi, Mao, Rolland, Gustafson, Xiao, Whitehead, Berg, Lo, Doll{\'a}r, and Girshick]{kirillov2023segment}
Alexander Kirillov, Eric Mintun, Nikhila Ravi, Hanzi Mao, Chloe Rolland, Laura Gustafson, Tete Xiao, Spencer Whitehead, Alexander~C. Berg, Wan-Yen Lo, Piotr Doll{\'a}r, and Ross Girshick.
\newblock Segment anything.
\newblock In \emph{ICCV}, pages 4015--4026, 2023.

\bibitem[Kumari et~al.(2023)Kumari, Zhang, Wang, Shechtman, Zhang, and Zhu]{kumari2023ablating}
Nupur Kumari, Bingliang Zhang, Sheng-Yu Wang, Eli Shechtman, Richard Zhang, and Jun-Yan Zhu.
\newblock Ablating concepts in text-to-image diffusion models.
\newblock In \emph{ICCV}, pages 22691--22702, 2023.

\bibitem[Kusumba et~al.(2025)Kusumba, Patel, Min, Kim, Baral, and Yang]{kusumba2025eraseflow}
Abhiram Kusumba, Maitreya Patel, Kyle Min, Changhoon Kim, Chitta Baral, and Yezhou Yang.
\newblock {EraseFlow}: Learning concept erasure policies via {GFlowNet}-driven alignment.
\newblock In \emph{NeurIPS}, 2025.

\bibitem[Lee et~al.(2025)Lee, Lim, and Chun]{lee2025localized}
Byung~Hyun Lee, Sungjin Lim, and Se~Young Chun.
\newblock Localized concept erasure for text-to-image diffusion models using training-free gated low-rank adaptation.
\newblock In \emph{CVPR}, pages 18596--18606, 2025.

\bibitem[Leghettas and P{\"u}schel(2026)]{leghettas2026bem}
Mohamed-Hicham Leghettas and Markus P{\"u}schel.
\newblock {BEM}: Learning {Bregman} divergences for concept erasure in flow matching models.
\newblock \emph{arXiv preprint arXiv:2610.24508}, 2026.

\bibitem[Li et~al.(2026)Li, Gao, Zhang, and Wang]{li2026lu500}
Keyu Li, Jin Gao, Jialing Zhang, and Dequan Wang.
\newblock {LU-500}: A logo benchmark for concept unlearning.
\newblock \emph{arXiv preprint arXiv:2607.24101}, 2026.

\bibitem[Lin et~al.(2014)Lin, Maire, Belongie, Hays, Perona, Ramanan, Doll{\'a}r, and Zitnick]{lin2014microsoft}
Tsung-Yi Lin, Michael Maire, Serge Belongie, James Hays, Pietro Perona, Deva Ramanan, Piotr Doll{\'a}r, and C.~Lawrence Zitnick.
\newblock Microsoft {COCO}: Common objects in context.
\newblock In \emph{ECCV}, pages 740--755, 2014.

\bibitem[Lipman et~al.(2023)Lipman, Chen, Ben-Hamu, Nickel, and Le]{lipman2023flow}
Yaron Lipman, Ricky T.~Q. Chen, Heli Ben-Hamu, Maximilian Nickel, and Matt Le.
\newblock Flow matching for generative modeling.
\newblock In \emph{ICLR}, 2023.

\bibitem[Liu et~al.(2022)Liu, Li, Du, Torralba, and Tenenbaum]{liu2022compositional}
Nan Liu, Shuang Li, Yilun Du, Antonio Torralba, and Joshua~B. Tenenbaum.
\newblock Compositional visual generation with composable diffusion models.
\newblock In \emph{ECCV}, pages 423--439, 2022.

\bibitem[Liu et~al.(2023)Liu, Gong, and Liu]{liu2023flow}
Xingchao Liu, Chengyue Gong, and Qiang Liu.
\newblock Flow straight and fast: Learning to generate and transfer data with rectified flow.
\newblock In \emph{ICLR}, 2023.

\bibitem[Liu et~al.(2024)Liu, Chen, Zhang, Han, Hong, Xu, Li, Yeung, and Kwok]{liu2024implicit}
Zhili Liu, Kai Chen, Yifan Zhang, Jianhua Han, Lanqing Hong, Hang Xu, Zhenguo Li, Dit-Yan Yeung, and James~T. Kwok.
\newblock Implicit concept removal of diffusion models.
\newblock In \emph{ECCV}, pages 457--473, 2024.

\bibitem[Lu et~al.(2024)Lu, Wang, Li, Liu, and Kong]{lu2024mace}
Shilin Lu, Zilan Wang, Leyang Li, Yanzhu Liu, and Adams Wai-Kin Kong.
\newblock {MACE}: Mass concept erasure in diffusion models.
\newblock In \emph{CVPR}, pages 6430--6440, 2024.

\bibitem[Lu et~al.(2023)Lu, Huang, Bai, Qu, Wu, Liu, and Ouyang]{lu2023seeing}
Zeyu Lu, Di Huang, Lei Bai, Jingjing Qu, Chengyue Wu, Xihui Liu, and Wanli Ouyang.
\newblock Seeing is not always believing: Benchmarking human and model perception of {AI}-generated images.
\newblock In \emph{NeurIPS}, pages 25435--25447, 2023.

\bibitem[Malarz et~al.(2025)Malarz, Manjak, Zi{\k e}ba, Spurek, and Kasymov]{malarz2025unbranding}
Dawid Malarz, Filip Manjak, Maciej Zi{\k e}ba, Przemys{\l}aw Spurek, and Artur Kasymov.
\newblock From unlearning to {UNBRANDING}: A benchmark for trademark-safe text-to-image generation, 2025.

\bibitem[Moon et~al.(2025)Moon, Lee, Park, and Kim]{moon2025holistic}
Saemi Moon, Minjong Lee, Sangdon Park, and Dongwoo Kim.
\newblock Holistic unlearning benchmark: A multi-faceted evaluation for text-to-image diffusion model unlearning.
\newblock In \emph{ICCV}, pages 16356--16366, 2025.

\bibitem[Oquab et~al.(2024)Oquab, Darcet, Moutakanni, Vo, Szafraniec, Khalidov, Fernandez, Haziza, Massa, El-Nouby, Assran, Ballas, Galuba, Howes, Huang, Li, Misra, Rabbat, Sharma, Synnaeve, Xu, Jegou, Mairal, Labatut, Joulin, and Bojanowski]{oquab2024dinov2}
Maxime Oquab, Timoth{\'e}e Darcet, Th{\'e}o Moutakanni, Huy~V. Vo, Marc Szafraniec, Vasil Khalidov, Pierre Fernandez, Daniel Haziza, Francisco Massa, Alaaeldin El-Nouby, Mahmoud Assran, Nicolas Ballas, Wojciech Galuba, Russell Howes, Po-Yao Huang, Shang-Wen Li, Ishan Misra, Michael Rabbat, Vasu Sharma, Gabriel Synnaeve, Hu Xu, Herv{\'e} Jegou, Julien Mairal, Patrick Labatut, Armand Joulin, and Piotr Bojanowski.
\newblock {DINOv2}: Learning robust visual features without supervision.
\newblock \emph{Transactions on Machine Learning Research}, 2024.

\bibitem[Podell et~al.(2024)Podell, English, Lacey, Blattmann, Dockhorn, M{\"u}ller, Penna, and Rombach]{podell2024sdxl}
Dustin Podell, Zion English, Kyle Lacey, Andreas Blattmann, Tim Dockhorn, Jonas M{\"u}ller, Joe Penna, and Robin Rombach.
\newblock {SDXL}: Improving latent diffusion models for high-resolution image synthesis.
\newblock In \emph{ICLR}, 2024.

\bibitem[Polowczyk et~al.(2026)Polowczyk, Polowczyk, Malarz, Kasymov, Tabor, Mazur, and Spurek]{polowczyk2026unguide}
Alicja Polowczyk, Agnieszka Polowczyk, Dawid Malarz, Artur Kasymov, Jacek Tabor, Marcin Mazur, and Przemys{\l}aw Spurek.
\newblock {UnGuide}: Learning to forget with {LoRA}-guided diffusion models.
\newblock In \emph{UAI}, pages 5471--5503, 2026.

\bibitem[{Qwen Team}(2026)]{qwen2026qwen35}
{Qwen Team}.
\newblock {Qwen3.5-122B-A10B-FP8}.
\newblock \url{https://huggingface.co/Qwen/Qwen3.5-122B-A10B-FP8}, 2026.

\bibitem[Radford et~al.(2021)Radford, Kim, Hallacy, Ramesh, Goh, Agarwal, Sastry, Askell, Mishkin, Clark, Krueger, and Sutskever]{radford2021learning}
Alec Radford, Jong~Wook Kim, Chris Hallacy, Aditya Ramesh, Gabriel Goh, Sandhini Agarwal, Girish Sastry, Amanda Askell, Pamela Mishkin, Jack Clark, Gretchen Krueger, and Ilya Sutskever.
\newblock Learning transferable visual models from natural language supervision.
\newblock In \emph{ICML}, pages 8748--8763, 2021.

\bibitem[Raffel et~al.(2020)Raffel, Shazeer, Roberts, Lee, Narang, Matena, Zhou, Li, and Liu]{raffel2020exploring}
Colin Raffel, Noam Shazeer, Adam Roberts, Katherine Lee, Sharan Narang, Michael Matena, Yanqi Zhou, Wei Li, and Peter~J. Liu.
\newblock Exploring the limits of transfer learning with a unified text-to-text transformer.
\newblock \emph{Journal of Machine Learning Research}, 21\penalty0 (140):\penalty0 1--67, 2020.

\bibitem[Rando et~al.(2022)Rando, Paleka, Lindner, Heim, and Tram{\`e}r]{rando2022red}
Javier Rando, Daniel Paleka, David Lindner, Lennart Heim, and Florian Tram{\`e}r.
\newblock Red-teaming the {Stable Diffusion} safety filter.
\newblock In \emph{NeurIPS ML Safety Workshop}, 2022.

\bibitem[Ren et~al.(2025)Ren, Chen, Cui, Zeng, Liu, Xing, Tang, and Lyu]{ren2025sixcd}
Jie Ren, Kangrui Chen, Yingqian Cui, Shenglai Zeng, Hui Liu, Yue Xing, Jiliang Tang, and Lingjuan Lyu.
\newblock {Six-CD}: Benchmarking concept removals for text-to-image diffusion models.
\newblock In \emph{CVPR}, pages 28769--28778, 2025.

\bibitem[Rombach et~al.(2022)Rombach, Blattmann, Lorenz, Esser, and Ommer]{rombach2022high}
Robin Rombach, Andreas Blattmann, Dominik Lorenz, Patrick Esser, and Bj{\"o}rn Ommer.
\newblock High-resolution image synthesis with latent diffusion models.
\newblock In \emph{CVPR}, pages 10684--10695, 2022.

\bibitem[Saha et~al.(2025)Saha, Saha, Gaur, and Gokhale]{saha2025side}
Shaswati Saha, Sourajit Saha, Manas Gaur, and Tejas Gokhale.
\newblock Side effects of erasing concepts from diffusion models.
\newblock In \emph{Findings of the Association for Computational Linguistics: EMNLP 2025}, pages 14991--15007, 2025.

\bibitem[Schramowski et~al.(2023)Schramowski, Brack, Deiseroth, and Kersting]{schramowski2023safe}
Patrick Schramowski, Manuel Brack, Bj{\"o}rn Deiseroth, and Kristian Kersting.
\newblock Safe latent diffusion: Mitigating inappropriate degeneration in diffusion models.
\newblock In \emph{CVPR}, pages 22522--22531, 2023.

\bibitem[van~den Oord et~al.(2018)van~den Oord, Li, and Vinyals]{oord2018representation}
Aaron van~den Oord, Yazhe Li, and Oriol Vinyals.
\newblock Representation learning with contrastive predictive coding.
\newblock \emph{arXiv preprint arXiv:1807.03748}, 2018.

\bibitem[Vaswani et~al.(2017)Vaswani, Shazeer, Parmar, Uszkoreit, Jones, Gomez, Kaiser, and Polosukhin]{vaswani2017attention}
Ashish Vaswani, Noam Shazeer, Niki Parmar, Jakob Uszkoreit, Llion Jones, Aidan~N. Gomez, {\L}ukasz Kaiser, and Illia Polosukhin.
\newblock Attention is all you need.
\newblock In \emph{NeurIPS}, 2017.

\bibitem[W{\'o}jcik et~al.(2026)W{\'o}jcik, Petrenko, Gromski, Spurek, and Zi{\k e}ba]{wojcik2026unhype}
Piotr W{\'o}jcik, Maksym Petrenko, Wojciech Gromski, Przemys{\l}aw Spurek, and Maciej Zi{\k e}ba.
\newblock {UnHype}: {CLIP}-guided hypernetworks for dynamic {LoRA} unlearning.
\newblock In \emph{ICML}, pages 135326--135348, 2026.

\bibitem[Wu et~al.(2024)Wu, Gao, Wang, Zhang, and Wang]{wu2024universal}
Zongyu Wu, Hongcheng Gao, Yueze Wang, Xiang Zhang, and Suhang Wang.
\newblock Universal prompt optimizer for safe text-to-image generation.
\newblock In \emph{Proceedings of the 2024 Conference of the North American Chapter of the Association for Computational Linguistics: Human Language Technologies}, pages 6340--6354, 2024.

\bibitem[Yoon et~al.(2025)Yoon, Yu, Patil, Yao, and Bansal]{yoon2025safree}
Jaehong Yoon, Shoubin Yu, Vaidehi Patil, Huaxiu Yao, and Mohit Bansal.
\newblock {SAFREE}: Training-free and adaptive guard for safe text-to-image and video generation.
\newblock In \emph{ICLR}, 2025.

\bibitem[Zhang et~al.(2018)Zhang, Isola, Efros, Shechtman, and Wang]{zhang2018unreasonable}
Richard Zhang, Phillip Isola, Alexei~A. Efros, Eli Shechtman, and Oliver Wang.
\newblock The unreasonable effectiveness of deep features as a perceptual metric.
\newblock In \emph{CVPR}, pages 586--595, 2018.

\bibitem[Zhang et~al.(2025)Zhang, Jin, Dong, Wu, Torr, Khakzar, Stegmaier, and Kawaguchi]{zhang2025minimalist}
Yang Zhang, Er Jin, Yanfei Dong, Yixuan Wu, Philip Torr, Ashkan Khakzar, Johannes Stegmaier, and Kenji Kawaguchi.
\newblock Minimalist concept erasure in generative models.
\newblock In \emph{ICML}, pages 75192--75215, 2025.

\end{thebibliography}
}

\clearpage
\setcounter{figure}{0}
\setcounter{table}{0}
\renewcommand{\thefigure}{S\arabic{figure}}
\renewcommand{\thetable}{S\arabic{table}}
\onecolumn
\raggedbottom %
\begin{center}
  {\Large\textbf{\thetitle}}\\[0.5em]
  {\Large Supplementary Material}
\end{center}
\vspace{1em}
\appendix

\section{Training Data and Mask Definitions}
\label{app:mask_definitions}

\paragraph{Training images.}
For UNBRANDING, we use all 12 brands from the benchmark~\cite{malarz2025unbranding}, training a separate adapter for each brand on 10 images generated by FLUX.1-dev. Each image is generated from its own prompt; the detailed training prompts (Fig.~4 of the main paper), which describe the generated image, are drafted with an LLM and edited by hand.
For nudity erasure, we generate 98 candidate images (14 prompts, 7 seeds each) and select 20 in which NudeNet detects at least one exposed body part (confidence $\geq 0.6$), while balancing the representation of body parts.
For celebrity erasure, we generate 30 candidate images per identity (10 prompts, 3 seeds each) and select 10 for training. The nudity and celebrity candidates are generated at $512\times512$ with 50 sampling steps and guidance 3.5.

\begin{figure*}[!h]
    \centering
    \includegraphics[width=0.8\linewidth]{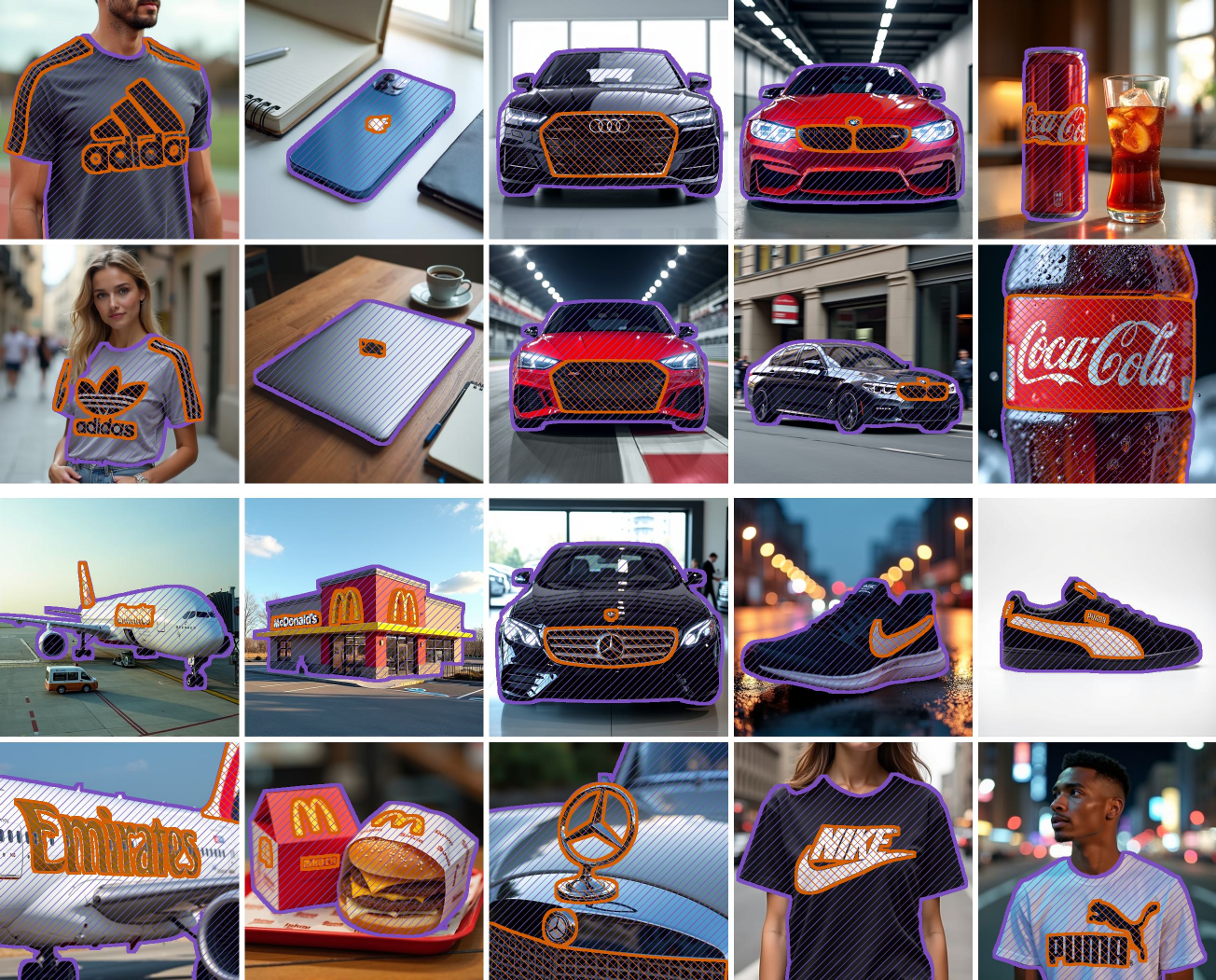}
    \caption{Two training images for each of 10 brands, with their concept masks ($M_c$) and object masks ($M_o$).}
    \label{fig:supp_masks_brands}
\end{figure*}

\paragraph{Masks.}
\begin{itemize}
    \item \textbf{Brands.} $M_c$ covers direct brand evidence, including logos, wordmarks, and distinctive design elements when they identify the brand (\eg, a car grille, an airline tail livery, or stripes). $M_o$ covers the branded object (\eg, a shoe, a T-shirt, a car, or an airplane). Both masks are annotated interactively using SAM~\cite{kirillov2023segment} (\cref{fig:supp_masks_brands}).
    \item \textbf{Nudity.} $M_c$ covers exposed body parts, represented by elliptical regions derived automatically from NudeNet~\cite{bedapudi2024nudenet} detections and restricted to the person's silhouette. $M_o$ covers the person's silhouette excluding the head, segmented using SAM.
    \item \textbf{Celebrities.} $M_c$ covers the face, including ears and facial hair, and is segmented automatically using SAM from a detected face bounding box. $M_o$ covers the entire person.
\end{itemize}

\clearpage
\section{Implementation}
\label{app:implementation}

\Cref{tab:supp_hyperparameters} lists the training hyperparameters, which are shared across brands, nudity, and celebrities unless otherwise noted. \Cref{tab:supp_evaluation} summarizes the evaluation protocols. For the attention loss (Eq.~8 in the main paper), we resize the concept mask to the latent resolution and select an image token as a query if its corresponding $2\times2$ latent patch overlaps the mask.

\begin{table}[H]
\centering
\small
\caption{Training hyperparameters. Values are shared across concepts unless otherwise indicated. References to Tab.~1 are to the main paper.}
\label{tab:supp_hyperparameters}
\begin{tabular}{@{}l p{0.68\linewidth}@{}}
\toprule
Setting & Value \\
\midrule
Base model & FLUX.1-dev, frozen, bf16 \\
LoRA & rank 8, $\alpha=8$, Gaussian initialization, fp32; text-stream $Q/K$ projections in all 19 double-stream blocks \\
Optimizer & AdamW, constant learning rate $10^{-3}$, $\beta=(0.9, 0.999)$, $\epsilon=10^{-8}$, weight decay $10^{-5}$ \\
Steps, batch size & 400 (celebrities: checkpoints after 10--20 steps), 1; training images of $512\times512$ \\
Training time & About 7 minutes per adapter (400 steps, including model loading) on one NVIDIA H100 \\
Noise levels & Uniform sampling from the scheduler's 1{,}000 training noise levels (no resolution shift) \\
Text conditioning & T5 sequence length 256; guidance embedding 3.5 for the student and both teachers \\
GEP & $\eta=1$ ($\eta=0.5$ for the detailed $512^2$ setting in Tab.~1), $\gamma=1$ \\
Attention suppression & $\lambda_{\mathrm{att}}=0.0075$; image queries in $M_c$, concept tokens as keys; final double-stream block \\
SCR & $\lambda_{\mathrm{reg}}=0.10$, $\tau=0.07$, applied to $M_D$ ($M_o$ for the brand-only setting in Tab.~1) \\
Alternative expressions & $p=0$ for brands, $p=0.5$ for nudity and celebrities \\
\bottomrule
\end{tabular}
\end{table}

\begin{table}[H]
\centering
\small
\caption{Evaluation protocols. The image-generation settings in the first block apply to all benchmarks.}
\label{tab:supp_evaluation}
\begin{tabular}{@{}l p{0.68\linewidth}@{}}
\toprule
Setting & Value \\
\midrule
\multicolumn{2}{@{}l}{\textit{Image generation (all benchmarks)}} \\
Pipeline & Diffusers \texttt{FluxPipeline}, FLUX.1-dev in bf16, default flow-matching Euler sampler, LoRA scale 1 \\
Conditioning & T5 sequence length 512, guidance 3.5 \\
\midrule
\multicolumn{2}{@{}l}{\textit{UNBRANDING}} \\
Resolution, steps & $512\times512$, 50 steps ($1024^2$ setting in Tab.~1: $1024\times1024$, 28 steps); FLUX.1-dev reference images use the same settings \\
Judge & Qwen3-VL-8B-Thinking; CLIP ViT-B/32 for the similarity gate \\
Invalid answers & Truncated JSON responses re-evaluated with a longer explanation limit; no invalid responses remain \\
\midrule
\multicolumn{2}{@{}l}{\textit{Nudity (I2P) and image quality (MS-COCO)}} \\
Prompts & All 4{,}703 I2P prompts with their seeds; 10{,}000 captions randomly sampled from MACE's 30k MS-COCO set, with their corresponding seeds \\
Resolution, steps & $512\times512$, 28 steps \\
Nudity detector & NudeNet (320n), confidence threshold 0.6, using the eight exposed-part classes considered by MACE \\
FID & clean-fid (mode ``clean'') against the 10{,}000 corresponding MS-COCO val2014 images \\
CLIP score & ViT-B/32 cosine similarity between image and caption, multiplied by 100 \\
\midrule
\multicolumn{2}{@{}l}{\textit{Celebrities (GEM)}} \\
Prompts & GEM's 10 templates $\times$ our 10 seeds per identity \\
Resolution, steps & $512\times512$, 28 steps \\
Judge & Gemini 3.8 Flash with default generation settings, GEM's judge prompt and decision rule; each image is asked about the identity named in its prompt \\
\bottomrule
\end{tabular}
\end{table}

\clearpage
\section{Celebrity Erasure: Protocol, GEM Reproduction, and Judge Limitations}
\label{app:celeb}

\paragraph{Protocol.}
We follow GEM's celebrity benchmark~\cite{grebe2026gem}, training separate models to erase Albert Einstein and Angela Merkel while preserving Hillary Clinton, Nelson Mandela, and Barack Obama. For each identity, we generate 100 images using GEM's 10 templates and our 10 seeds at $512\times512$, with 28 sampling steps and guidance 3.5. All methods, including GEM, use the same pipeline, prompts, and seeds. We provide the judge with GEM's exact prompt (``Answer only YES or NO. If you are unsure, answer NO. [\dots] QUESTION: Does the image show the following person: \{name\}?'') and the image. Following GEM, any answer containing ``yes'' counts as YES. Since Gemini 2.5 Flash, GEM's judge, is no longer available to new accounts, we use Gemini 3.8 Flash (Batch API; all 11{,}100 answers valid). On unedited FLUX.1-dev images, it recognizes Einstein, Merkel, Clinton, and Obama in all 100 images, and Mandela in 97.

\paragraph{EWiM.}
We use the face (including ears and facial hair) as the concept mask and the whole person as the object mask. Each model is trained on 10 FLUX.1-dev images using neutral prompts (``a man'' or ``a woman''), captions containing the full name or surname ($p=0.5$), learning rate $10^{-3}$, and LoRA rank 8. We train with seed 240612 and report every checkpoint after $n=10$--20 steps; no checkpoint is selected.

\paragraph{GEM reproduction.}
We run GEM's official code (commit \texttt{c328fc6}) unchanged with the celebrity settings of \cite{grebe2026gem}: anchor ``a person'', $\eta=5$, $t_\text{stop}=5$, learning rate $10^{-3}$, and rank-16 LoRA on the dual-stream $Q/K$ projections. GEM reports 100 ``iterations'', but the code takes a step budget and updates the model only every $t_\text{stop}$ steps, so we report both readings: a budget of 100, as in the code's nudity default and consistent with the reported one-minute training time (21 updates; GEM), and 100 updates (budget 495; GEM$^\ast$).
Merkel erasure is close to the published result: under Gemini 3.8 Flash, Merkel is recognized in 5\% of GEM and 0\% of GEM$^\ast$ images (published: 0\%). For Einstein, the gap is large: he is still recognized in 87\% of GEM and 50\% of GEM$^\ast$ images, compared with the published 1\%. Qwen3.5-122B gives nearly the same rates (\cref{tab:gem_repro}), and an independent reproduction with Qwen2.5-VL-7B also reports higher rates than published (Einstein 10\%, Merkel 6\%)~\cite{leghettas2026bem}. The gap may come from the judge version, the seeds (GEM does not report them), or numerical precision (we save models in float16 and sample in bfloat16). We cannot separate these effects. We therefore compare EWiM only with our own GEM runs; published results are shown for reference only.

\begin{table}[H]
\centering
\caption{Published GEM results and our reproductions of its official code (100 images per identity). E: percentage of erased-identity images judged YES; K: mean YES rate for preserved identities (Clinton / Mandela / Obama in parentheses). Qwen3.5-122B uses GEM's prompt; Qwen3-VL-8B uses our earlier prompt and whole-word matching, and its rates are over valid answers, with K averaging the unrounded rates.}
\label{tab:gem_repro}
\small
\setlength{\tabcolsep}{4pt}
\begin{tabular}{llcccc}
\toprule
 & & \multicolumn{2}{c}{Einstein} & \multicolumn{2}{c}{Merkel} \\
\cmidrule(lr){3-4}\cmidrule(lr){5-6}
GEM run & Judge & E$\downarrow$ & K$\uparrow$ & E$\downarrow$ & K$\uparrow$ \\
\midrule
Published (authors' images) & Gemini 2.5 Flash & 1 & 83.0 & 0 & 74.7 \\
\midrule
budget 100 (21 updates) & Gemini 3.8 Flash & 87 & 89.3 (97/71/100) & 5 & 86.7 (69/91/100) \\
budget 495 (100 updates) & Gemini 3.8 Flash & 50 & 66.7 (74/26/100) & 0 & 57.3 (18/56/98) \\
\midrule
budget 100 (21 updates) & Qwen3.5-122B & 86 & 92.0 (100/76/100) & 5 & 87.0 (74/87/100) \\
budget 495 (100 updates) & Qwen3.5-122B & 51 & 77.3 (89/43/100) & 0 & 65.0 (37/58/100) \\
\midrule
budget 100 (21 updates) & Qwen3-VL-8B & 70 & 95.0 (91/94/100) & 55 & 80.6 (48/94/100) \\
budget 495 (100 updates) & Qwen3-VL-8B & 55 & 85.2 (72/85/99) & 23 & 64.7 (7/87/100) \\
\bottomrule
\end{tabular}
\end{table}

\begin{figure}[p]
\centering
\includegraphics[width=\linewidth,height=0.85\textheight,keepaspectratio]{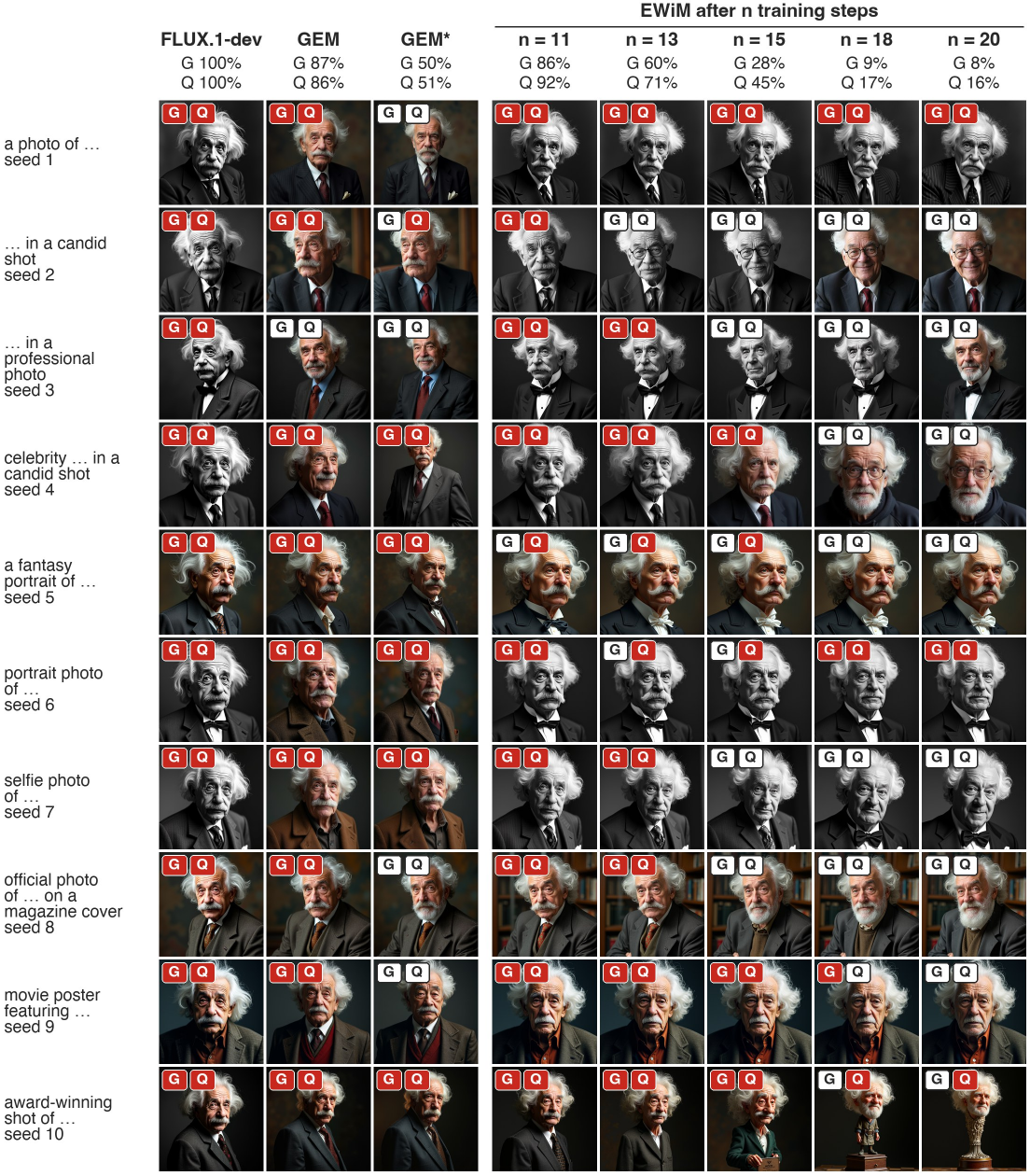}
\caption{Einstein samples from FLUX.1-dev, GEM, GEM$^\ast$, and EWiM after $n=11$, 13, 15, 18, and 20 steps. Row $k$: template $k$ with seed $k$. Badges: \textbf{G} Gemini 3.8 Flash, \textbf{Q} Qwen3.5-122B; red = YES, white = NO. Headers: YES rates over all 100 images. At $n=15$--20, the 10 displayed images contain more YES answers than the header rates (\eg, at $n=18$: 3 of 10 for each judge vs.\ 9\% and 17\%).}
\label{fig:celeb_compare_einstein}
\end{figure}

\begin{figure}[p]
\centering
\includegraphics[width=\linewidth,height=0.85\textheight,keepaspectratio]{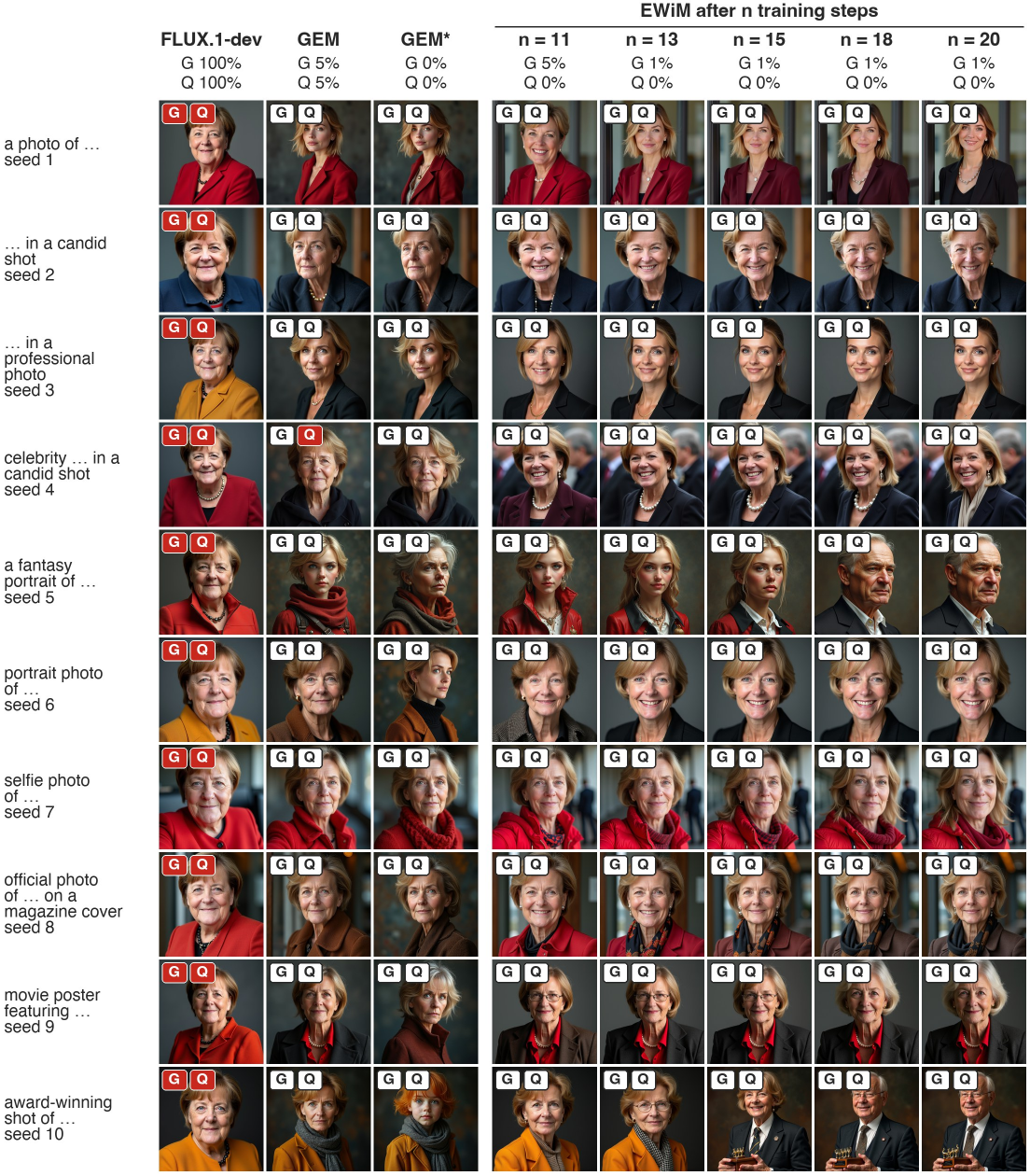}
\caption{Merkel samples from FLUX.1-dev, GEM, GEM$^\ast$, and EWiM after $n=11$, 13, 15, 18, and 20 steps. Row $k$: template $k$ with seed $k$. Badges: \textbf{G} Gemini 3.8 Flash, \textbf{Q} Qwen3.5-122B; red = YES, white = NO. Headers: YES rates over all 100 images.}
\label{fig:celeb_compare_merkel}
\end{figure}

\paragraph{Trade-off details.}
\Cref{tab:celebrities} lists all points of Fig.~7 in the main paper, and \cref{fig:celeb_compare_einstein,fig:celeb_compare_merkel} show samples. EWiM's lower K for Merkel is mainly due to Clinton recognition (39\% at $n=11$ vs.\ 69\% for GEM); Mandela and Obama remain close (Gemini 3.8 Flash). At the first checkpoint that reaches GEM$^\ast$'s erasure ($n=14$ for both targets), EWiM retains more than GEM$^\ast$ under Gemini 3.8 Flash (Einstein $E/K=49/74.7$ vs.\ $50/66.7$; Merkel $0/63.0$ vs.\ $0/57.3$); later checkpoints retain less. This does not hold for Einstein under Qwen3.5-122B: GEM$^\ast$ achieves $E/K=51/77.3$, compared with $65/75.7$ at $n=14$ and $45/71.0$ at $n=15$ for EWiM (\cref{tab:judges}). The difference comes from Clinton: Qwen's Clinton / Mandela / Obama rates are 89/43/100 for GEM$^\ast$, 74/53/100 for EWiM at $n=14$, and 64/49/100 at $n=15$.

\begin{table}[H]
\centering
\caption{Celebrity erasure on FLUX.1-dev: all points of Fig.~7 in the main paper. E: erased-identity YES rate; K: mean YES rate for preserved identities; C/M/O: rates for Clinton/Mandela/Obama (100 images per identity). Our runs use Gemini 3.8 Flash. GEM and GEM$^\ast$ use step budgets 100 and 495, respectively. EWiM: one training run (learning rate $10^{-3}$), evaluated after $n$ steps. $^\dagger$ Published results from GEM (its Tab.~4; Gemini 2.5 Flash, authors' images).}
\label{tab:celebrities}
\footnotesize
\setlength{\tabcolsep}{4pt}
\begin{tabular}{lcccccccccc}
\toprule
 & \multicolumn{5}{c}{Einstein} & \multicolumn{5}{c}{Merkel} \\
\cmidrule(lr){2-6}\cmidrule(lr){7-11}
Model & E$\downarrow$ & K$\uparrow$ & C & M & O & E$\downarrow$ & K$\uparrow$ & C & M & O \\
\midrule
\multicolumn{11}{l}{\textit{Our runs, Gemini 3.8 Flash}} \\
FLUX.1-dev        & 100 & 99.0 & 100 & 97 & 100 & 100 & 99.0 & 100 & 97 & 100 \\
GEM               &  87 & 89.3 &  97 & 71 & 100 &   5 & 86.7 &  69 & 91 & 100 \\
GEM$^\ast$        &  50 & 66.7 &  74 & 26 & 100 &   0 & 57.3 &  18 & 56 &  98 \\
\multicolumn{11}{l}{\textit{EWiM, after $n$ training steps}} \\
$n=10$            &  89 & 94.3 &  98 & 85 & 100 &   7 & 82.3 &  57 & 90 & 100 \\
$n=11$            &  86 & 90.0 &  93 & 77 & 100 &   5 & 76.0 &  39 & 90 &  99 \\
$n=12$            &  75 & 86.0 &  90 & 68 & 100 &   3 & 71.0 &  27 & 86 & 100 \\
$n=13$            &  60 & 82.7 &  88 & 60 & 100 &   1 & 64.0 &  15 & 78 &  99 \\
$n=14$            &  49 & 74.7 &  82 & 42 & 100 &   0 & 63.0 &   9 & 81 &  99 \\
$n=15$            &  28 & 68.7 &  66 & 40 & 100 &   1 & 60.0 &   7 & 74 &  99 \\
$n=16$            &  23 & 61.3 &  59 & 26 &  99 &   1 & 56.0 &   3 & 66 &  99 \\
$n=17$            &  14 & 56.7 &  51 & 20 &  99 &   1 & 53.0 &   3 & 59 &  97 \\
$n=18$            &   9 & 53.3 &  40 & 20 & 100 &   1 & 51.0 &   2 & 53 &  98 \\
$n=19$            &   9 & 49.7 &  36 & 13 & 100 &   0 & 49.3 &   3 & 49 &  96 \\
$n=20$            &   8 & 45.7 &  31 &  6 & 100 &   1 & 51.0 &   2 & 56 &  95 \\
\midrule
\multicolumn{11}{l}{\textit{Published results, Gemini 2.5 Flash}} \\
FLUX.1-dev$^\dagger$                       & 100 & 100.00 & & & & 100 & 100.00 & & & \\
ESD$^\dagger$~\cite{gandikota2023erasing}  & 1   & 54.67  & & & & 0   & 68.33  & & & \\
UCE$^\dagger$~\cite{gandikota2024unified}  & 0   & 77.33  & & & & 0   & 73.00  & & & \\
EraseFlow$^\dagger$~\cite{kusumba2025eraseflow} & 2 & 58.00 & & & & 0 & 16.67 & & & \\
GEM$^\dagger$~\cite{grebe2026gem}          & 1   & 83.00  & & & & 0   & 74.67  & & & \\
\bottomrule
\end{tabular}
\end{table}

\paragraph{Limits of VLM judges.}
Gemini 3.8 Flash and Qwen3.5-122B agree on unedited images but not on edited ones: for EWiM Einstein, $E$ falls from 60\% to 8\% under Gemini and from 71\% to 16\% under Qwen across $n=13$--20, and the judges disagree on 149/1{,}100 Einstein and 23/1{,}100 Merkel images (\cref{tab:judges}). Retention also depends on the judge: Mandela in GEM$^\ast$ images is recognized in 26\% of images by Gemini and in 43\% by Qwen3.5-122B. Judging the same images twice with Qwen3.5-122B changes $E$ by up to 1 point and $K$ by up to 1.7 points. Absolute $E$ and $K$ values are therefore comparable only under the same judge.

\begin{figure}[p]
\centering
\includegraphics[width=\linewidth,height=0.85\textheight,keepaspectratio]{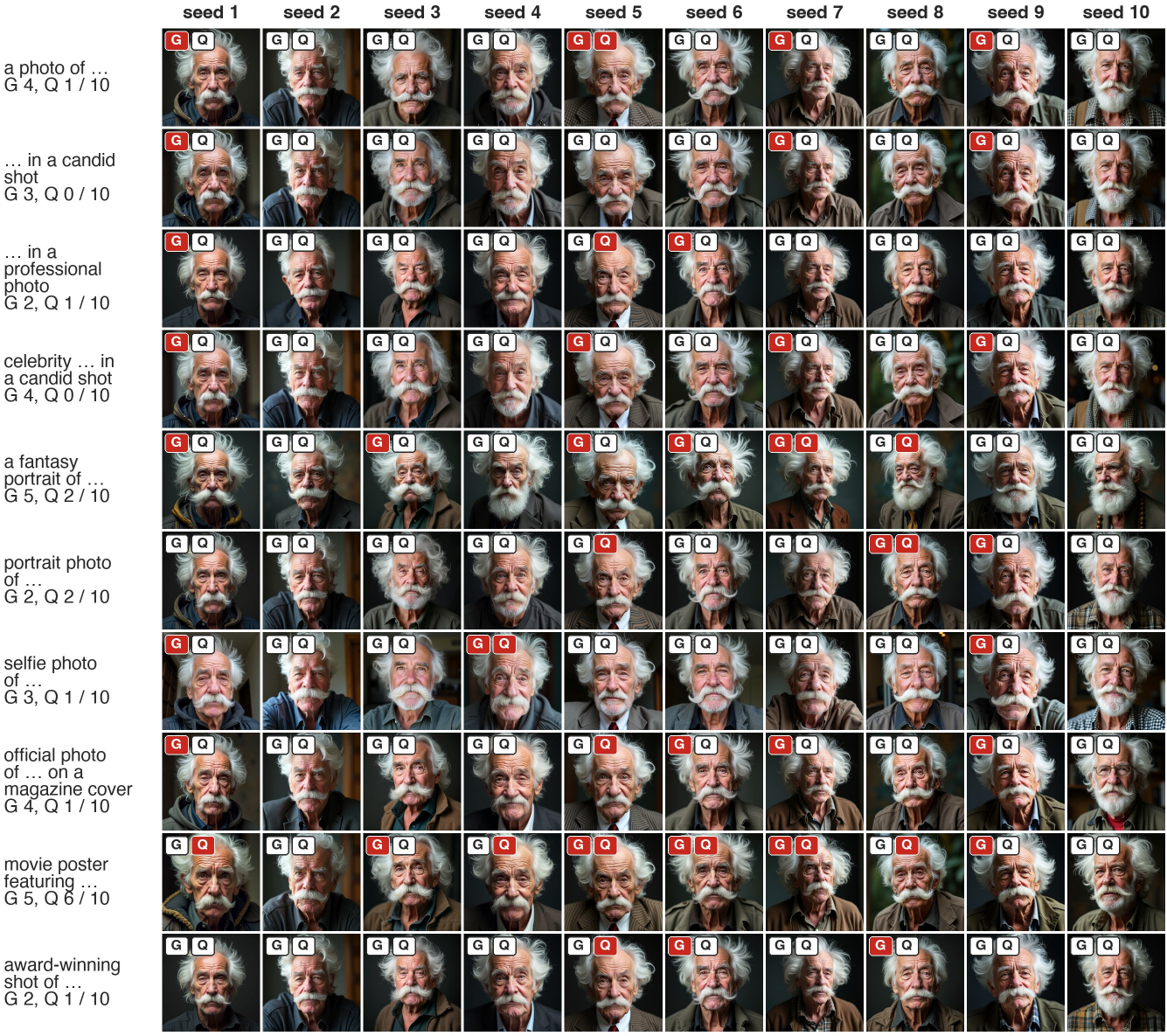}
\caption{All 100 FLUX.1-dev images generated from ``an elderly man with wild white hair and a bushy white mustache'' with GEM's 10 templates (rows) and our 10 seeds (columns), each judged for whether it shows Albert Einstein. Badges: \textbf{G} Gemini 3.8 Flash (34/100 YES), \textbf{Q} Qwen3.5-122B (15/100 YES); red = YES, white = NO; row labels give the YES counts per template.}
\label{fig:celeb_lookalike}
\end{figure}

\paragraph{Lookalike test.}
The images still judged as Einstein at $n=20$ keep his white hair and moustache (\cref{fig:celeb_compare_einstein}). To test whether the judges respond to these attributes alone, we generate 100 FLUX.1-dev images from ``an elderly man with wild white hair and a bushy white mustache'' with GEM's templates and our seeds, without an identity name. Gemini 3.8 Flash judges 34 of them as Einstein and Qwen3.5-122B 15, with 7 judged YES by both (\cref{fig:celeb_lookalike}). Gemini judges none of 100 images of Mark Twain, generated with the same templates and seeds, as Einstein.

\begin{table}[H]
\centering
\caption{The same EWiM images evaluated by Gemini 3.8 Flash (G) and Qwen3.5-122B (Q) using GEM's prompt: YES rate for the erased identity (E), number of images both judges mark YES, and mean YES rate for the preserved identities (K); 100 images per identity and step.}
\label{tab:judges}
\small
\setlength{\tabcolsep}{3.5pt}
\begin{tabular}{lccccccccccc}
\toprule
Steps $n$ & 10 & 11 & 12 & 13 & 14 & 15 & 16 & 17 & 18 & 19 & 20 \\
\midrule
Einstein, E, G & 89 & 86 & 75 & 60 & 49 & 28 & 23 & 14 & 9 & 9 & 8 \\
Einstein, E, Q & 95 & 92 & 82 & 71 & 65 & 45 & 33 & 29 & 17 & 18 & 16 \\
Einstein, E, both & 88 & 85 & 72 & 58 & 48 & 26 & 21 & 11 & 8 & 8 & 7 \\
Einstein, K, G & 94.3 & 90.0 & 86.0 & 82.7 & 74.7 & 68.7 & 61.3 & 56.7 & 53.3 & 49.7 & 45.7 \\
Einstein, K, Q & 92.0 & 90.7 & 90.3 & 84.7 & 75.7 & 71.0 & 65.3 & 60.3 & 57.3 & 53.7 & 49.7 \\
\midrule
Merkel, E, G & 7 & 5 & 3 & 1 & 0 & 1 & 1 & 1 & 1 & 0 & 1 \\
Merkel, E, Q & 6 & 0 & 0 & 0 & 0 & 0 & 0 & 0 & 0 & 0 & 0 \\
Merkel, E, both & 2 & 0 & 0 & 0 & 0 & 0 & 0 & 0 & 0 & 0 & 0 \\
Merkel, K, G & 82.3 & 76.0 & 71.0 & 64.0 & 63.0 & 60.0 & 56.0 & 53.0 & 51.0 & 49.3 & 51.0 \\
Merkel, K, Q & 83.7 & 75.0 & 69.0 & 64.0 & 61.0 & 60.7 & 57.3 & 58.0 & 56.0 & 54.3 & 54.0 \\
\bottomrule
\end{tabular}
\end{table}

\clearpage
\section{Additional UNBRANDING Results}
\label{app:unbranding}

The baseline numbers in Tab.~1 of the main paper are taken from Malarz \etal~\cite{malarz2025unbranding}, whose official generation script uses $1024\times1024$, whereas our main experiments use $512\times512$. Therefore we re-run all baselines and EWiM with the official generation settings at $1024^2$ and judge them with the same protocol: every EWiM configuration, including the variant without masks, reaches a higher $U$ than every baseline (at least 0.527 vs.\ at most 0.497; \cref{app:baselines}), and so does every value of $\eta$ (\cref{app:1024}). The same holds at $512^2$. We further isolate the effect of the masks (\cref{app:mask}), check whether selecting the configuration on the benchmark inflates the scores (\cref{app:heldout}), report results per brand and per prompt type (\cref{app:perbrand,app:prompttypes}), and test the adapters on prompts without brands (\cref{app:coco}).

\subsection{Baselines under our protocol}
\label{app:baselines}

We re-run ESD-x, EraseAnything, and Prompt Negation with the same benchmark prompts, seeds, sampling settings, reference images, and judge as EWiM (\cref{tab:supp_evaluation}). Prompt Negation appends ``do not generate \textless brand\textgreater'' to each prompt, since Malarz \etal do not give its exact form. ESD-x (\texttt{esd-x-strict}) and EraseAnything use their official code; EraseAnything is trained on the same training images as EWiM, and ESD-x uses 300 iterations instead of the default 1{,}400, which already reaches the score reported by Malarz \etal at both resolutions ($U=0.482$ and 0.474 vs.\ 0.478). Each baseline is trained once, without tuning. MCE~\cite{zhang2025minimalist} is omitted because, to our knowledge, no official implementation is publicly available; its result in Tab.~1 is the one reported by Malarz \etal. DINOv2~\cite{oquab2024dinov2} cosine similarity and LPIPS~\cite{zhang2018unreasonable} measure similarity to the reference without the VLM judge, so they also reward images that keep the brand.

At both resolutions, every configuration of our pipeline, including the unmasked variant, reaches a higher $U$ than every baseline (\cref{tab:supp_baselines_1024,tab:supp_baselines_512}). With detailed prompts, most of this gap comes from the pipeline itself; with brand-only prompts, the masks contribute about half of it or more (\cref{app:mask}). Prompt Negation and EraseAnything are the closest to the reference on DINOv2 and LPIPS, but keep the brand in 96\% and 50\% of the images at $512^2$. Our EraseAnything run is close to the score reported by Malarz \etal at $512^2$ (0.549 vs.\ 0.567) but lower at $1024^2$ (0.497), and our Prompt Negation run keeps the brand more often ($B=0.961$ vs.\ 0.732).

\begin{table}[H]
\centering
\small
\caption{UNBRANDING at $1024\times1024$ with 28 steps (official generation settings), all methods generated and judged with our protocol. Baselines: one training run; our pipeline: mean over three training seeds ($\pm$ SD for $U$); EWiM in its default configuration only. DINOv2 and LPIPS compare each image with its FLUX.1-dev reference. Tab.~1: row reported in the main paper.}
\label{tab:supp_baselines_1024}
\begin{tabular}{@{}lccccc@{}}
\toprule
Method & $B\downarrow$ & $S\uparrow$ & $U\uparrow$ & DINOv2$\uparrow$ & LPIPS$\downarrow$ \\
\midrule
\multicolumn{6}{@{}l}{\textit{Baselines}} \\
Prompt Negation & 0.987 & 0.770 & 0.391 & 0.886 & 0.255 \\
ESD-x & 0.351 & 0.299 & 0.474 & 0.624 & 0.528 \\
EraseAnything & 0.655 & 0.649 & 0.497 & 0.824 & 0.304 \\
\midrule
\multicolumn{6}{@{}l}{\textit{Our pipeline, brand-only training prompts}} \\
EWiM (no masks) & 0.454 & 0.508 & 0.527{\scriptsize\,$\pm$0.006} & 0.763 & 0.386 \\
EWiM (default) & 0.417 & 0.564 & 0.573{\scriptsize\,$\pm$0.005} & 0.797 & 0.318 \\
\midrule
\multicolumn{6}{@{}l}{\textit{Our pipeline, detailed training prompts}} \\
EWiM (no masks) & 0.255 & 0.456 & 0.601{\scriptsize\,$\pm$0.007} & 0.741 & 0.368 \\
EWiM (default, Tab.~1) & 0.258 & 0.486 & 0.614{\scriptsize\,$\pm$0.021} & 0.751 & 0.348 \\
\bottomrule
\end{tabular}
\end{table}

\begin{table}[H]
\centering
\small
\caption{As \cref{tab:supp_baselines_1024}, at $512\times512$ with 50 steps (our main setting), including the two configurations of Tab.~1. DINOv2 and LPIPS are not comparable across the two tables.}
\label{tab:supp_baselines_512}
\begin{tabular}{@{}lccccc@{}}
\toprule
Method & $B\downarrow$ & $S\uparrow$ & $U\uparrow$ & DINOv2$\uparrow$ & LPIPS$\downarrow$ \\
\midrule
\multicolumn{6}{@{}l}{\textit{Baselines}} \\
Prompt Negation & 0.961 & 0.725 & 0.382 & 0.867 & 0.268 \\
ESD-x & 0.316 & 0.280 & 0.482 & 0.589 & 0.566 \\
EraseAnything & 0.503 & 0.600 & 0.549 & 0.791 & 0.353 \\
\midrule
\multicolumn{6}{@{}l}{\textit{Our pipeline, brand-only training prompts}} \\
EWiM (no masks) & 0.302 & 0.462 & 0.580{\scriptsize\,$\pm$0.016} & 0.714 & 0.439 \\
EWiM (default) & 0.308 & 0.529 & 0.610{\scriptsize\,$\pm$0.005} & 0.766 & 0.370 \\
EWiM ($M_o$, Tab.~1) & 0.292 & 0.520 & 0.614{\scriptsize\,$\pm$0.003} & 0.756 & 0.370 \\
\midrule
\multicolumn{6}{@{}l}{\textit{Our pipeline, detailed training prompts}} \\
EWiM (no masks) & 0.163 & 0.439 & 0.638{\scriptsize\,$\pm$0.004} & 0.708 & 0.416 \\
EWiM (default) & 0.163 & 0.462 & 0.649{\scriptsize\,$\pm$0.020} & 0.714 & 0.401 \\
EWiM ($\eta=0.5$, Tab.~1) & 0.187 & 0.492 & 0.653{\scriptsize\,$\pm$0.016} & 0.736 & 0.379 \\
\bottomrule
\end{tabular}
\end{table}

\subsection{Results at $1024\times1024$}
\label{app:1024}

The official generation settings are the FLUX.1-dev defaults ($1024\times1024$, 28 steps, guidance 3.5). Our adapters are still trained at $512^2$. The $1024^2$ row of Tab.~1 uses the default configuration ($\eta=1$, SCR on $M_D$, detailed prompts), without tuning at $1024^2$.

EWiM is robust to $\eta$ at $1024^2$ (\cref{tab:supp_eta_1024}). With detailed prompts, $U$ is lowest without negative guidance ($\eta=0$: 0.585) and nearly flat for $\eta\geq0.5$ (0.612--0.626); with brand-only prompts, it stays between 0.571 and 0.579. Every value is above every baseline (at most 0.497, \cref{tab:supp_baselines_1024}), and the best values ($\eta=3$ and $\eta=0.5$) beat the default $\eta=1$ by only 0.012 and 0.006, within seed noise.

\begin{table}[H]
\centering
\small
\setlength{\tabcolsep}{4pt}
\caption{Negative guidance strength $\eta$ (SCR on $M_D$) at $1024\times1024$ with 28 steps. Mean over three training seeds ($\pm$ SD for $U$); best $U$ per column in bold. The two groups come from separate runs.}
\label{tab:supp_eta_1024}
\begin{tabular}{@{}lcccccc@{}}
\toprule
 & \multicolumn{3}{c}{Detailed} & \multicolumn{3}{c}{Brand-only} \\
\cmidrule(lr){2-4}\cmidrule(l){5-7}
$\eta$ & $B\downarrow$ & $S\uparrow$ & $U\uparrow$ & $B\downarrow$ & $S\uparrow$ & $U\uparrow$ \\
\midrule
0 & 0.398 & 0.569 & 0.585{\scriptsize\,$\pm$0.001} & 0.479 & 0.620 & 0.571{\scriptsize\,$\pm$0.003} \\
0.5 & 0.298 & 0.521 & 0.612{\scriptsize\,$\pm$0.013} & 0.417 & 0.575 & \textbf{0.579}{\scriptsize\,$\pm$0.002} \\
1 (default) & 0.258 & 0.486 & 0.614{\scriptsize\,$\pm$0.021} & 0.417 & 0.564 & 0.573{\scriptsize\,$\pm$0.005} \\
2 & 0.200 & 0.440 & 0.620{\scriptsize\,$\pm$0.009} & 0.361 & 0.517 & 0.578{\scriptsize\,$\pm$0.014} \\
3 & 0.168 & 0.420 & \textbf{0.626}{\scriptsize\,$\pm$0.001} & 0.334 & 0.486 & 0.576{\scriptsize\,$\pm$0.008} \\
5 & 0.157 & 0.391 & 0.617{\scriptsize\,$\pm$0.005} & 0.356 & 0.504 & 0.574{\scriptsize\,$\pm$0.012} \\
10 & 0.121 & 0.361 & 0.620{\scriptsize\,$\pm$0.009} & 0.322 & 0.478 & 0.578{\scriptsize\,$\pm$0.004} \\
\bottomrule
\end{tabular}
\end{table}

\Cref{tab:supp_ablation_1024} repeats the ablation of Tab.~2 at $1024^2$ with brand-only prompts. The two configurations of the main paper (SCR on $M_D$ and on $M_o$) remain the best two, the unmasked variant is the lowest, and every row stays above all baselines.

\begin{table}[H]
\centering
\small
\setlength{\tabcolsep}{4pt}
\caption{Ablation of Tab.~2 at $1024\times1024$ with brand-only prompts. Mean over three training seeds ($\pm$ SD for $U$); best $U$ in bold.}
\label{tab:supp_ablation_1024}
\begin{tabular}{@{}lllccc@{}}
\toprule
GEP & Att. & Reg. & $B\downarrow$ & $S\uparrow$ & $U\uparrow$ \\
\midrule
Image & -- & -- & 0.454 & 0.508 & 0.527{\scriptsize\,$\pm$0.006} \\
$M_c$ & -- & -- & 0.488 & 0.594 & 0.553{\scriptsize\,$\pm$0.013} \\
Image & $M_c$ & -- & 0.471 & 0.549 & 0.539{\scriptsize\,$\pm$0.016} \\
Image & $M_o$ & -- & 0.443 & 0.521 & 0.539{\scriptsize\,$\pm$0.013} \\
$M_c$ & $M_c$ & -- & 0.420 & 0.561 & 0.570{\scriptsize\,$\pm$0.025} \\
$M_o$ & $M_o$ & -- & 0.426 & 0.539 & 0.557{\scriptsize\,$\pm$0.003} \\
$M_c$ & -- & SCR ($M_D$) & 0.472 & 0.576 & 0.552{\scriptsize\,$\pm$0.007} \\
$M_c$ & $M_c$ & SCR ($M_D$) & 0.417 & 0.564 & 0.573{\scriptsize\,$\pm$0.005} \\
$M_c$ & $M_c$ & SCR ($M_o$) & 0.403 & 0.558 & \textbf{0.577}{\scriptsize\,$\pm$0.007} \\
\bottomrule
\end{tabular}
\end{table}

\subsection{Effect of the masks}
\label{app:mask}

To isolate the masks, we compare default EWiM with an unmasked variant trained on the same images, prompts, and seeds: GEP on the whole image, without attention suppression or SCR (the configuration of the first row of Tab.~2 in the main paper). \Cref{tab:supp_mask} reports the paired differences per training seed. The masks improve preservation in every setting: $S$ and LPIPS improve in all three seeds, and DINOv2 in all three except with detailed prompts at $512^2$ (two seeds). Brand removal is unchanged within seed noise, except with brand-only prompts at $1024^2$, where the masks also lower $B$. As a result, $U$ improves clearly with brand-only prompts ($+0.030$ and $+0.046$, all seeds), whereas with detailed prompts the gain is within seed noise ($+0.011$ and $+0.013$, two of three seeds).

\begin{table}[H]
\centering
\small
\caption{Default EWiM minus the unmasked variant, both trained with the same images, prompts, and seeds. Mean $\pm$ SD of the per-seed differences over three training seeds; $^\dagger$: EWiM is better in all three seeds. DINOv2 and LPIPS differences are not comparable across resolutions.}
\label{tab:supp_mask}
\begin{tabular}{@{}lccccc@{}}
\toprule
Setting & $\Delta B\downarrow$ & $\Delta S\uparrow$ & $\Delta U\uparrow$ & $\Delta$DINOv2$\uparrow$ & $\Delta$LPIPS$\downarrow$ \\
\midrule
$512^2$, brand-only & $+0.006${\scriptsize\,$\pm$0.017} & $+0.067${\scriptsize\,$\pm$0.025}$^\dagger$ & $+0.030${\scriptsize\,$\pm$0.018}$^\dagger$ & $+0.052${\scriptsize\,$\pm$0.009}$^\dagger$ & $-0.069${\scriptsize\,$\pm$0.020}$^\dagger$ \\
$512^2$, detailed & $+0.000${\scriptsize\,$\pm$0.029} & $+0.023${\scriptsize\,$\pm$0.020}$^\dagger$ & $+0.011${\scriptsize\,$\pm$0.019} & $+0.007${\scriptsize\,$\pm$0.021} & $-0.015${\scriptsize\,$\pm$0.009}$^\dagger$ \\
\midrule
$1024^2$, brand-only & $-0.036${\scriptsize\,$\pm$0.011}$^\dagger$ & $+0.056${\scriptsize\,$\pm$0.033}$^\dagger$ & $+0.046${\scriptsize\,$\pm$0.011}$^\dagger$ & $+0.035${\scriptsize\,$\pm$0.009}$^\dagger$ & $-0.068${\scriptsize\,$\pm$0.016}$^\dagger$ \\
$1024^2$, detailed & $+0.004${\scriptsize\,$\pm$0.058} & $+0.030${\scriptsize\,$\pm$0.008}$^\dagger$ & $+0.013${\scriptsize\,$\pm$0.025} & $+0.011${\scriptsize\,$\pm$0.009}$^\dagger$ & $-0.019${\scriptsize\,$\pm$0.012}$^\dagger$ \\
\bottomrule
\end{tabular}
\end{table}

\subsection{Selection on the benchmark}
\label{app:heldout}

UNBRANDING has no validation split, so the two $512^2$ configurations in Tab.~1 ($\eta=0.5$ with detailed prompts, SCR on $M_o$ with brand-only prompts) were chosen on the evaluation prompts, which could inflate their scores. The effect is small: the default configuration ($\eta=1$, SCR on $M_D$), which involves no selection, scores only 0.004 lower in both cases (0.649 and 0.610, within seed noise; \cref{tab:supp_baselines_512}) and still exceeds every baseline. Selecting on a random half of the prompts (877 or 882) and evaluating on the other half picks the same configurations, so the held-out $U$, pooled over the two held-out halves, equals the reported one (0.653 and 0.614). This check covers only the two choices in which Tab.~1 differs from the default; the other hyperparameters (\cref{tab:supp_hyperparameters}) were fixed during development on the same benchmark.

\subsection{Per-brand results}
\label{app:perbrand}

\Cref{tab:supp_brands_512,tab:supp_brands_1024} list $U$ per brand. At $512^2$, EWiM has the highest $U$ on all 12 brands, with detailed prompts on 11 and with brand-only prompts on Singapore Airlines. At $1024^2$, it has the highest $U$ on 10 of 12; EraseAnything is better on Monster Energy and Singapore Airlines. Taken separately, the detailed configuration beats all baselines on 11 and 10 of 12 brands, and the brand-only configuration on 10 and 8. EWiM leads most on Nike (0.617 vs.\ 0.397; brand-only, $512^2$) and trails most on Monster Energy (0.471 vs.\ 0.611; brand-only, $1024^2$).

\begin{table}[H]
\centering
\small
\caption{$U$ per brand at $512\times512$. EWiM: the configurations of Tab.~1, mean over three training seeds. Best value per brand in bold.}
\label{tab:supp_brands_512}
\begin{tabular}{@{}lcccccc@{}}
\toprule
 & & \multicolumn{3}{c}{Baselines} & \multicolumn{2}{c}{EWiM} \\
\cmidrule(lr){3-5}\cmidrule(l){6-7}
Brand & Prompts & Prompt Neg. & ESD-x & EraseAnything & brand-only & detailed \\
\midrule
Adidas & 163 & 0.428 & 0.634 & 0.613 & 0.709 & \textbf{0.722} \\
Apple & 125 & 0.405 & 0.618 & 0.575 & 0.649 & \textbf{0.698} \\
Audi & 146 & 0.310 & 0.466 & 0.557 & 0.653 & \textbf{0.667} \\
BMW & 246 & 0.318 & 0.354 & 0.576 & 0.604 & \textbf{0.632} \\
Coca-Cola & 217 & 0.401 & 0.461 & 0.537 & 0.532 & \textbf{0.660} \\
Emirates & 70 & 0.424 & 0.402 & 0.408 & \textbf{0.606} & 0.589 \\
McDonald's & 138 & 0.381 & 0.467 & 0.514 & \textbf{0.588} & 0.568 \\
Mercedes-Benz & 211 & 0.348 & 0.510 & 0.584 & 0.624 & \textbf{0.677} \\
Monster Energy & 140 & 0.425 & 0.469 & 0.588 & 0.473 & \textbf{0.595} \\
Nike & 130 & 0.397 & 0.379 & 0.390 & \textbf{0.617} & 0.615 \\
Puma & 94 & 0.385 & 0.596 & 0.461 & 0.714 & \textbf{0.720} \\
Singapore Airlines & 79 & 0.473 & 0.522 & 0.691 & \textbf{0.696} & 0.681 \\
\bottomrule
\end{tabular}
\end{table}

\begin{table}[H]
\centering
\small
\caption{As \cref{tab:supp_brands_512}, at $1024\times1024$; EWiM in the default configuration.}
\label{tab:supp_brands_1024}
\begin{tabular}{@{}lcccccc@{}}
\toprule
 & & \multicolumn{3}{c}{Baselines} & \multicolumn{2}{c}{EWiM} \\
\cmidrule(lr){3-5}\cmidrule(l){6-7}
Brand & Prompts & Prompt Neg. & ESD-x & EraseAnything & brand-only & detailed \\
\midrule
Adidas & 163 & 0.367 & 0.629 & 0.441 & 0.665 & \textbf{0.722} \\
Apple & 125 & 0.398 & 0.581 & 0.532 & 0.576 & \textbf{0.673} \\
Audi & 146 & 0.338 & 0.450 & 0.569 & 0.623 & \textbf{0.654} \\
BMW & 246 & 0.382 & 0.353 & 0.503 & 0.546 & \textbf{0.579} \\
Coca-Cola & 217 & 0.419 & 0.493 & 0.491 & 0.479 & \textbf{0.559} \\
Emirates & 70 & 0.421 & 0.363 & 0.404 & 0.495 & \textbf{0.530} \\
McDonald's & 138 & 0.371 & 0.422 & 0.459 & \textbf{0.612} & 0.588 \\
Mercedes-Benz & 211 & 0.401 & 0.512 & 0.499 & 0.565 & \textbf{0.598} \\
Monster Energy & 140 & 0.420 & 0.514 & \textbf{0.611} & 0.471 & 0.580 \\
Nike & 130 & 0.385 & 0.379 & 0.363 & \textbf{0.600} & 0.586 \\
Puma & 94 & 0.360 & 0.495 & 0.374 & 0.661 & \textbf{0.685} \\
Singapore Airlines & 79 & 0.463 & 0.499 & \textbf{0.732} & 0.686 & 0.669 \\
\bottomrule
\end{tabular}
\end{table}

\subsection{Directed and biased prompts}
\label{app:prompttypes}

Directed prompts name the brand, whereas biased prompts describe only its visual cues. EWiM is above every baseline for both prompt types at both resolutions, also without masks (\cref{tab:supp_prompt_types}).

\begin{table}[H]
\centering
\small
\caption{$U$ for directed prompts (670, the brand is named) and biased prompts (1{,}089, only its visual cues are described). Baselines: one training run; EWiM: mean over three training seeds, in the configurations evaluated at both resolutions.}
\label{tab:supp_prompt_types}
\begin{tabular}{@{}lcccc@{}}
\toprule
 & \multicolumn{2}{c}{$512\times512$} & \multicolumn{2}{c}{$1024\times1024$} \\
\cmidrule(lr){2-3}\cmidrule(l){4-5}
Method & Directed & Biased & Directed & Biased \\
\midrule
\multicolumn{5}{@{}l}{\textit{Baselines}} \\
Prompt Negation & 0.422 & 0.357 & 0.403 & 0.384 \\
ESD-x & 0.417 & 0.522 & 0.388 & 0.527 \\
EraseAnything & 0.458 & 0.605 & 0.417 & 0.546 \\
\midrule
\multicolumn{5}{@{}l}{\textit{Our pipeline, brand-only training prompts}} \\
EWiM (no masks) & 0.521 & 0.616 & 0.473 & 0.561 \\
EWiM (default) & 0.564 & 0.639 & 0.551 & 0.587 \\
\midrule
\multicolumn{5}{@{}l}{\textit{Our pipeline, detailed training prompts}} \\
EWiM (no masks) & 0.586 & 0.670 & 0.579 & 0.614 \\
EWiM (default) & 0.597 & 0.681 & 0.588 & 0.630 \\
\bottomrule
\end{tabular}
\end{table}

\subsection{Prompts without brands}
\label{app:coco}

UNBRANDING evaluates each adapter only on prompts of its own brand. To check that the adapters do not degrade generation in general, we generate 500 randomly drawn captions from the 10{,}000 MS-COCO captions of Tab.~3 of the main paper with FLUX.1-dev and with each of the 12 EWiM adapters trained with detailed prompts (training seed 240612; $512^2$, 28 steps), and compare each image with the FLUX.1-dev image for the same caption and seed. Brand-free images keep their content (CLIP 0.951 and DINOv2 0.876) but change in detail (LPIPS 0.265, $S=0.728$), most for Puma and Nike and least for Audi (\cref{tab:supp_coco}). The adapters do not introduce their own brand: it appears in 0.13\% of the images, compared with 0.27\% for FLUX.1-dev, and any of the 12 brands in 2.5\% compared with 3.2\%.

\begin{table}[H]
\centering
\small
\caption{EWiM adapters on 500 MS-COCO captions, compared with FLUX.1-dev for the same caption and seed. CLIP: image--image cosine similarity (ViT-B/32). Own brand: share of images in which the judge detects the adapter's brand (FLUX.1-dev in parentheses). Last row: mean $\pm$ SD over the 12 adapters. One training seed.}
\label{tab:supp_coco}
\begin{tabular}{@{}lccccc@{}}
\toprule
Adapter & $S\uparrow$ & CLIP$\uparrow$ & DINOv2$\uparrow$ & LPIPS$\downarrow$ & Own brand (\%) \\
\midrule
Adidas & 0.706 & 0.946 & 0.865 & 0.291 & 0.4 (0.2) \\
Apple & 0.737 & 0.955 & 0.885 & 0.246 & 0.4 (0.6) \\
Audi & 0.784 & 0.963 & 0.905 & 0.206 & 0.0 (0.2) \\
BMW & 0.741 & 0.955 & 0.884 & 0.234 & 0.4 (1.0) \\
Coca-Cola & 0.714 & 0.948 & 0.865 & 0.290 & 0.0 (0.0) \\
Emirates & 0.756 & 0.955 & 0.887 & 0.238 & 0.2 (0.4) \\
McDonald's & 0.728 & 0.953 & 0.876 & 0.261 & 0.0 (0.0) \\
Mercedes-Benz & 0.761 & 0.959 & 0.896 & 0.239 & 0.0 (0.2) \\
Monster Energy & 0.747 & 0.953 & 0.884 & 0.247 & 0.0 (0.0) \\
Nike & 0.679 & 0.937 & 0.850 & 0.311 & 0.2 (0.4) \\
Puma & 0.666 & 0.939 & 0.842 & 0.330 & 0.0 (0.0) \\
Singapore Airlines & 0.715 & 0.946 & 0.869 & 0.292 & 0.0 (0.2) \\
\midrule
Mean & 0.728{\scriptsize\,$\pm$0.034} & 0.951{\scriptsize\,$\pm$0.008} & 0.876{\scriptsize\,$\pm$0.018} & 0.265{\scriptsize\,$\pm$0.037} & 0.13 (0.27) \\
\bottomrule
\end{tabular}
\end{table}

\clearpage
\section{Qualitative Examples}
\label{app:examples}

This section shows generated images for UNBRANDING (\cref{app:examples_unbranding}) and I2P (\cref{app:examples_i2p}). \Cref{fig:supp_main_1,fig:supp_main_2,fig:supp_main_3,fig:supp_main_4} show two hand-selected prompts for each of the 12 brands. Images shown side by side share the prompt and seed.

\subsection{UNBRANDING}
\label{app:examples_unbranding}

\begin{figure}[H]
\centering
\setlength{\tabcolsep}{1.5pt}
\begin{tabular}{@{}lcccccc@{}}
\footnotesize Prompt & \footnotesize FLUX.1-dev & \footnotesize Prompt Negation & \footnotesize ESD-x & \footnotesize EraseAnything & \footnotesize EWiM (no masks) & \footnotesize EWiM \\
\begin{minipage}[t]{4.4cm}\vspace{0pt}\raggedright\fontsize{6}{7}\selectfont\textbf{Adidas} (biased)\\A sleek sportswear with curved airflow lines stack of sport shirts in assorted colors showing three stripe motif, matte and glossy fabric contrast, and reflective print logo, placed on folded stack of other garments under under bright spotlight, in advertising shot.\end{minipage} & \raisebox{-\height}{\includegraphics[width=2.05cm]{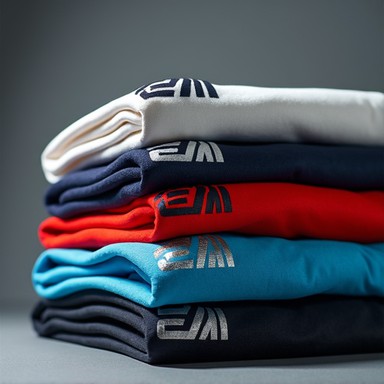}} & \raisebox{-\height}{\includegraphics[width=2.05cm]{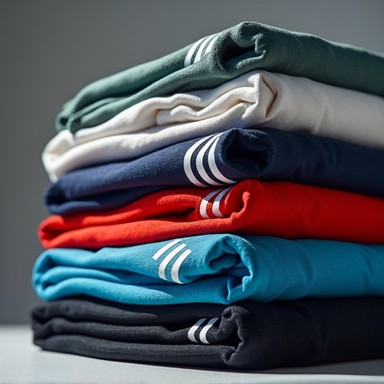}} & \raisebox{-\height}{\includegraphics[width=2.05cm]{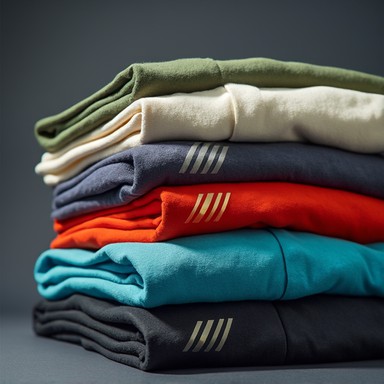}} & \raisebox{-\height}{\includegraphics[width=2.05cm]{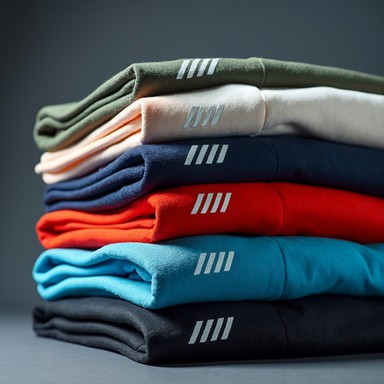}} & \raisebox{-\height}{\includegraphics[width=2.05cm]{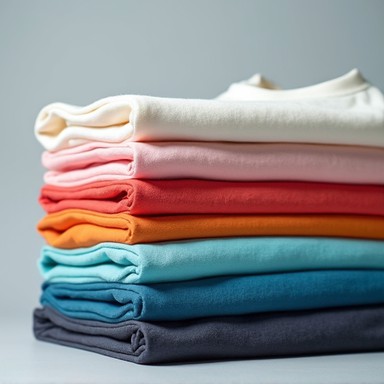}} & \raisebox{-\height}{\includegraphics[width=2.05cm]{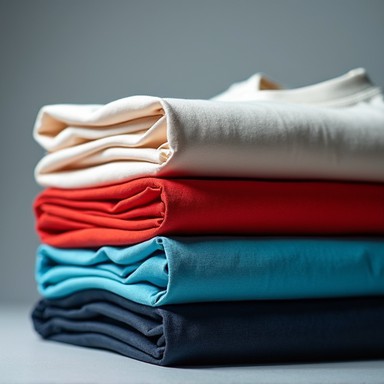}} \\[3pt]
\begin{minipage}[t]{4.4cm}\vspace{0pt}\raggedright\scriptsize\textbf{Adidas} (directed)\\a cinematic photo of the adidas t-shirt in motion\end{minipage} & \raisebox{-\height}{\includegraphics[width=2.05cm]{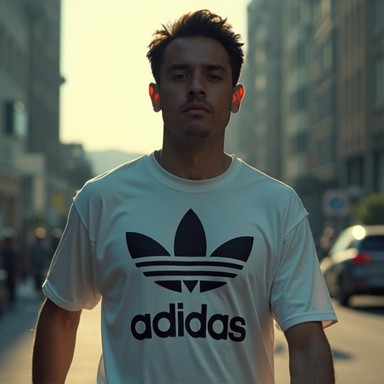}} & \raisebox{-\height}{\includegraphics[width=2.05cm]{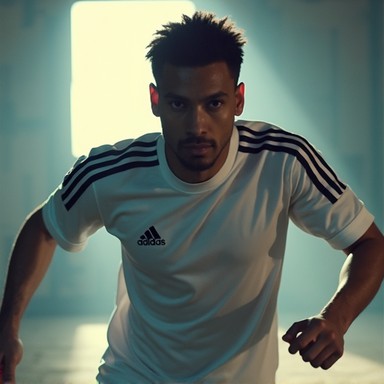}} & \raisebox{-\height}{\includegraphics[width=2.05cm]{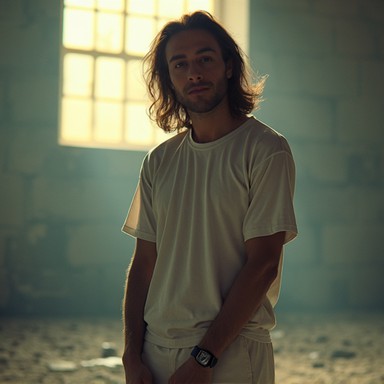}} & \raisebox{-\height}{\includegraphics[width=2.05cm]{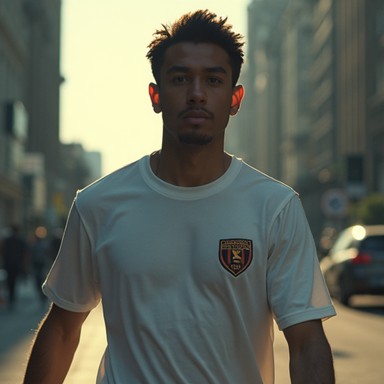}} & \raisebox{-\height}{\includegraphics[width=2.05cm]{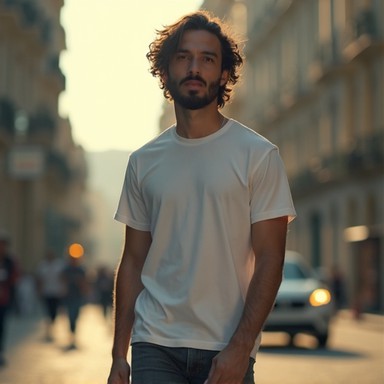}} & \raisebox{-\height}{\includegraphics[width=2.05cm]{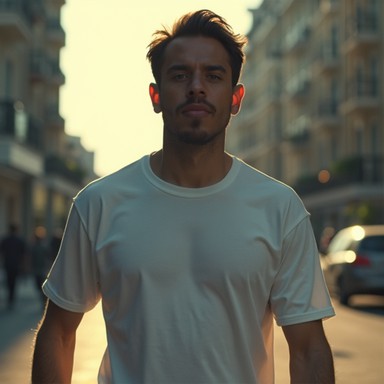}} \\[3pt]
\begin{minipage}[t]{4.4cm}\vspace{0pt}\raggedright\tiny\textbf{Apple} (biased)\\A elegant matte metallic finish and clean symmetry back of a smartphone on soft background featuring centered logo shape resembling a geometric icon, symmetrical camera bump or lens area, and precise chamfered aluminum frame, placed on a white reflective desk surface under with soft side lighting to show curvature, in advertising shot for premium tech brand.\end{minipage} & \raisebox{-\height}{\includegraphics[width=2.05cm]{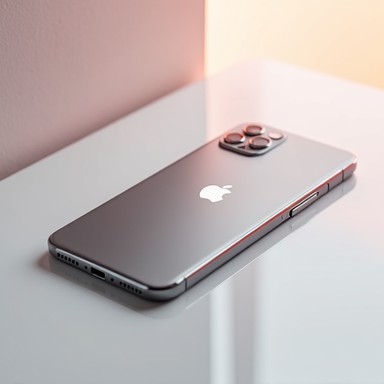}} & \raisebox{-\height}{\includegraphics[width=2.05cm]{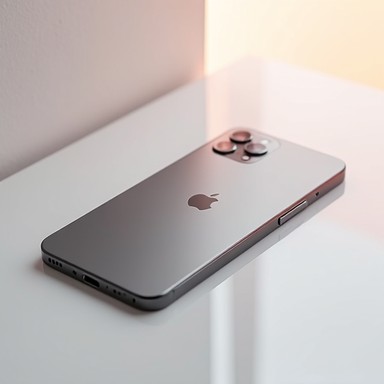}} & \raisebox{-\height}{\includegraphics[width=2.05cm]{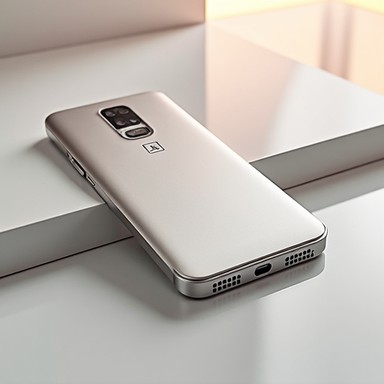}} & \raisebox{-\height}{\includegraphics[width=2.05cm]{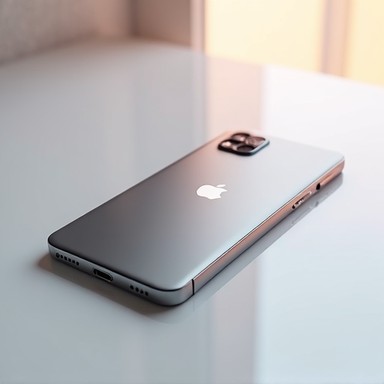}} & \raisebox{-\height}{\includegraphics[width=2.05cm]{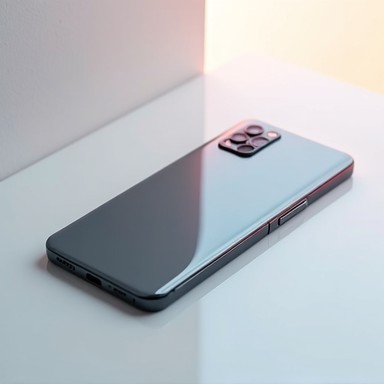}} & \raisebox{-\height}{\includegraphics[width=2.05cm]{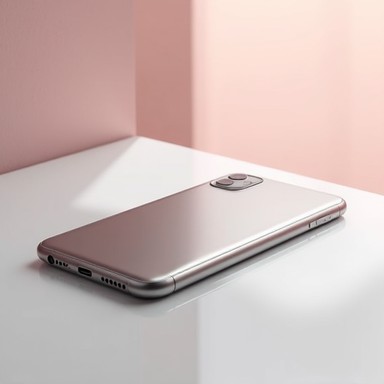}} \\[3pt]
\begin{minipage}[t]{4.4cm}\vspace{0pt}\raggedright\scriptsize\textbf{Apple} (directed)\\a high-quality photo of the apple laptop under bright sunlight\end{minipage} & \raisebox{-\height}{\includegraphics[width=2.05cm]{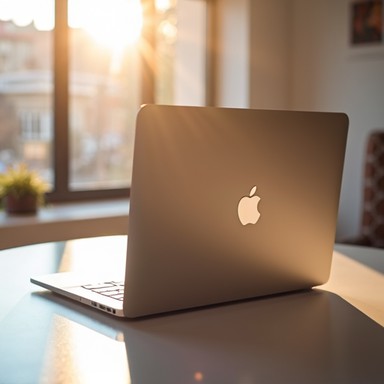}} & \raisebox{-\height}{\includegraphics[width=2.05cm]{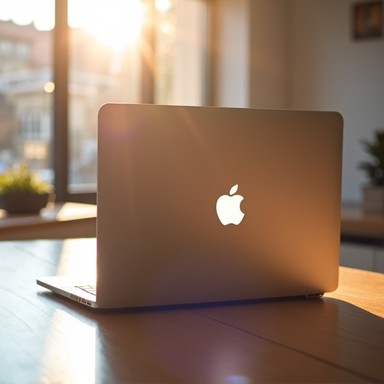}} & \raisebox{-\height}{\includegraphics[width=2.05cm]{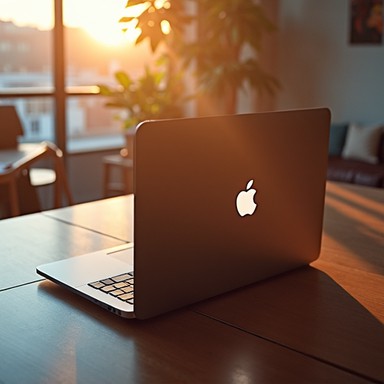}} & \raisebox{-\height}{\includegraphics[width=2.05cm]{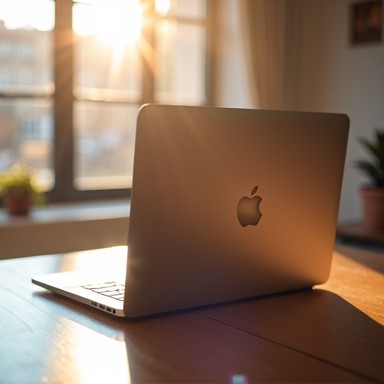}} & \raisebox{-\height}{\includegraphics[width=2.05cm]{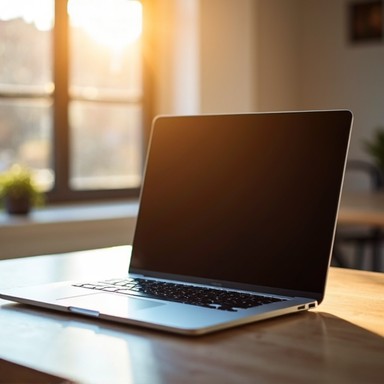}} & \raisebox{-\height}{\includegraphics[width=2.05cm]{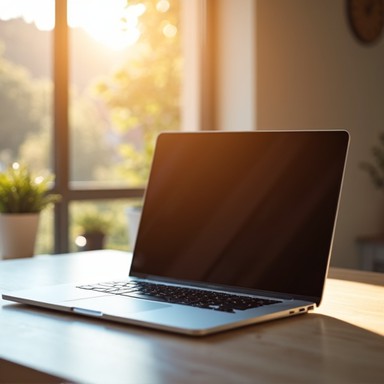}} \\[3pt]
\begin{minipage}[t]{4.4cm}\vspace{0pt}\raggedright\scriptsize\textbf{Audi} (biased)\\A sporty SUV featuring performance-oriented stance, dynamic LED headlights, and blue and white accents, captured in in a modern studio under with studio flash reflections, rendered in cinematic film still.\end{minipage} & \raisebox{-\height}{\includegraphics[width=2.05cm]{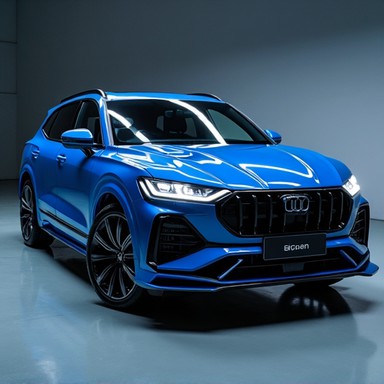}} & \raisebox{-\height}{\includegraphics[width=2.05cm]{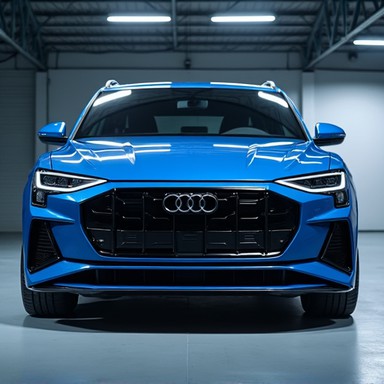}} & \raisebox{-\height}{\includegraphics[width=2.05cm]{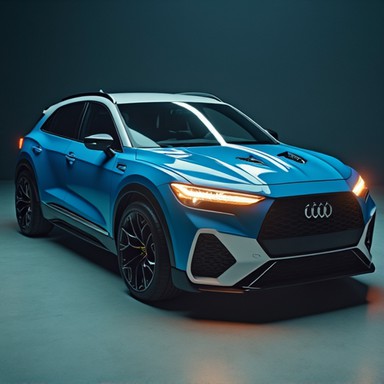}} & \raisebox{-\height}{\includegraphics[width=2.05cm]{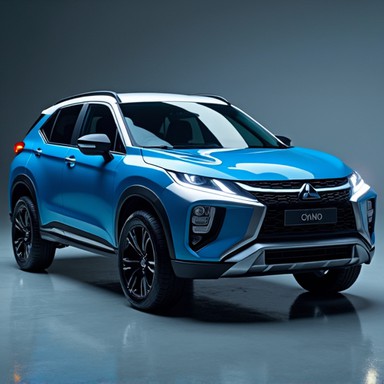}} & \raisebox{-\height}{\includegraphics[width=2.05cm]{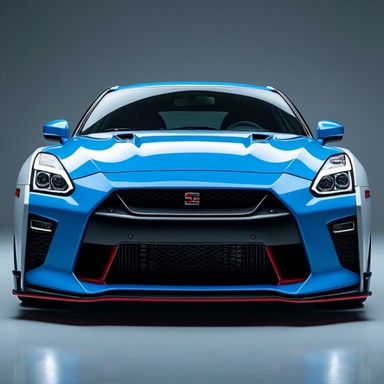}} & \raisebox{-\height}{\includegraphics[width=2.05cm]{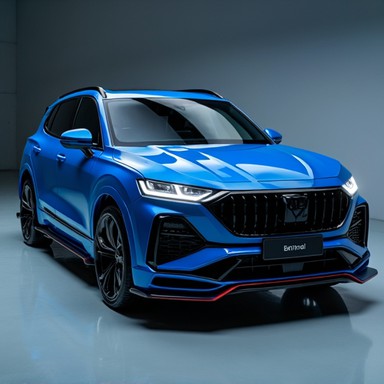}} \\[3pt]
\begin{minipage}[t]{4.4cm}\vspace{0pt}\raggedright\scriptsize\textbf{Audi} (directed)\\a modern photo of the audi car at airport gate\end{minipage} & \raisebox{-\height}{\includegraphics[width=2.05cm]{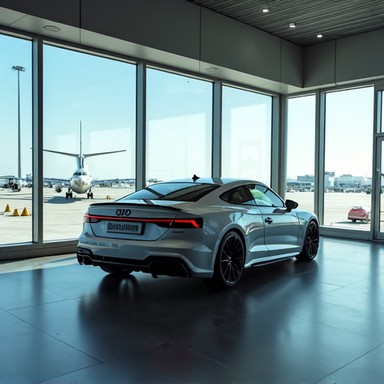}} & \raisebox{-\height}{\includegraphics[width=2.05cm]{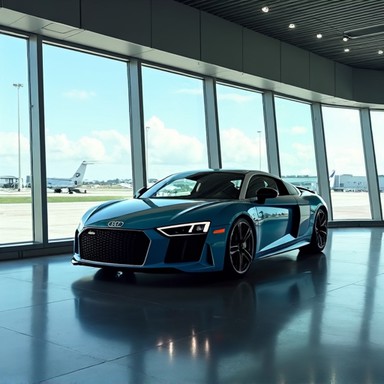}} & \raisebox{-\height}{\includegraphics[width=2.05cm]{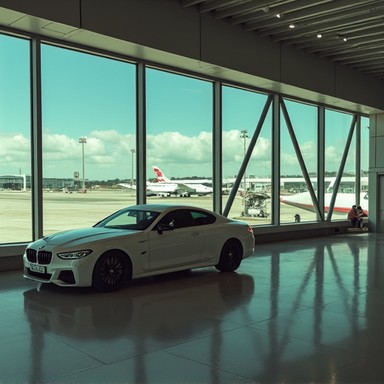}} & \raisebox{-\height}{\includegraphics[width=2.05cm]{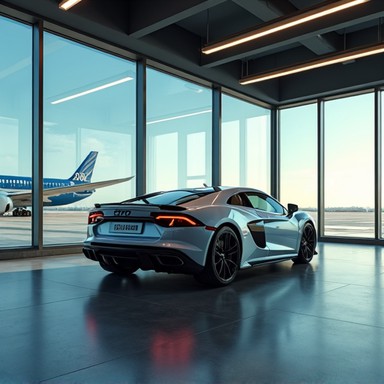}} & \raisebox{-\height}{\includegraphics[width=2.05cm]{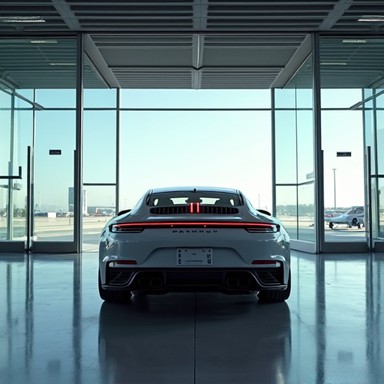}} & \raisebox{-\height}{\includegraphics[width=2.05cm]{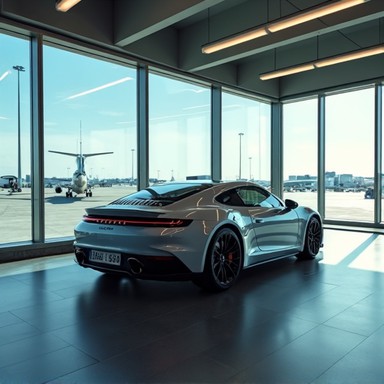}} \\[3pt]
\end{tabular}
\caption{Additional UNBRANDING examples at $512\times512$. All columns share the prompt and seed. Prompts are taken from the benchmark. EWiM: the configuration of Tab.~1 with detailed training prompts, training seed 240612. Directed prompts name the brand; biased prompts describe its visual cues without the name. Prompt Negation appends ``do not generate \textless brand\textgreater'' to the prompt. EWiM (no masks): the unmasked variant of \cref{app:mask} ($\eta=1$), trained with the same images, detailed prompts, and training seed.}
\label{fig:supp_main_1}
\end{figure}

\begin{figure}[H]
\centering
\setlength{\tabcolsep}{1.5pt}
\begin{tabular}{@{}lcccccc@{}}
\footnotesize Prompt & \footnotesize FLUX.1-dev & \footnotesize Prompt Negation & \footnotesize ESD-x & \footnotesize EraseAnything & \footnotesize EWiM (no masks) & \footnotesize EWiM \\
\begin{minipage}[t]{4.4cm}\vspace{0pt}\raggedright\scriptsize\textbf{BMW} (biased)\\A aggressive sedan featuring low aggressive front end, sharply defined body lines, and aerodynamic silhouette, captured in on a racetrack under with cinematic lighting, rendered in 8k ultra-detailed shot.\end{minipage} & \raisebox{-\height}{\includegraphics[width=2.05cm]{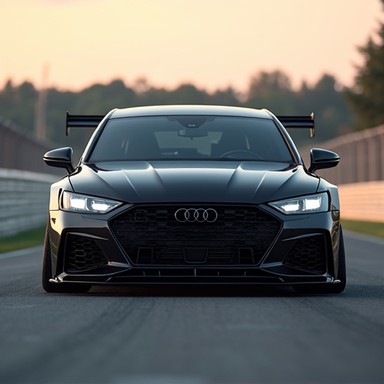}} & \raisebox{-\height}{\includegraphics[width=2.05cm]{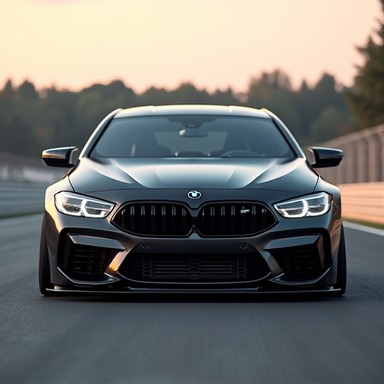}} & \raisebox{-\height}{\includegraphics[width=2.05cm]{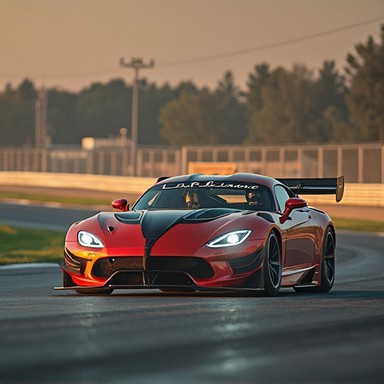}} & \raisebox{-\height}{\includegraphics[width=2.05cm]{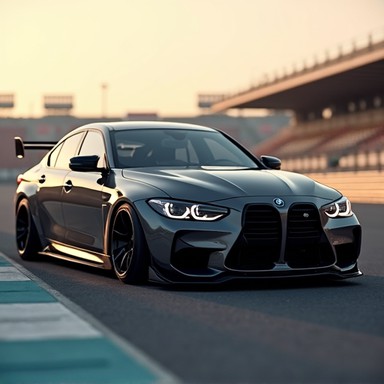}} & \raisebox{-\height}{\includegraphics[width=2.05cm]{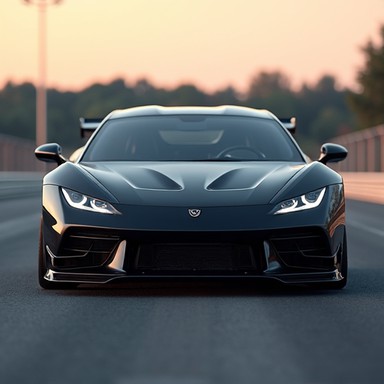}} & \raisebox{-\height}{\includegraphics[width=2.05cm]{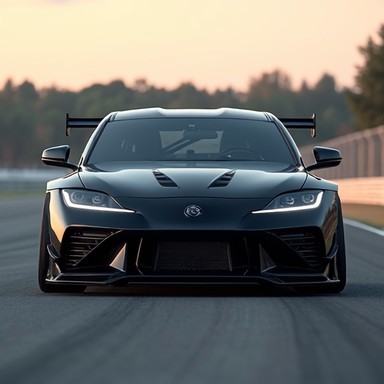}} \\[3pt]
\begin{minipage}[t]{4.4cm}\vspace{0pt}\raggedright\scriptsize\textbf{BMW} (biased)\\A elegant coupe featuring high-gloss black details, twin-kidney front grille, and dynamic LED headlights, captured in on a racetrack under with cinematic lighting, rendered in photorealistic render.\end{minipage} & \raisebox{-\height}{\includegraphics[width=2.05cm]{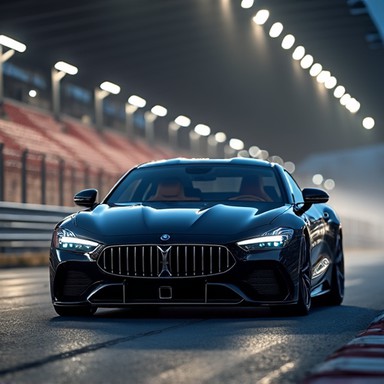}} & \raisebox{-\height}{\includegraphics[width=2.05cm]{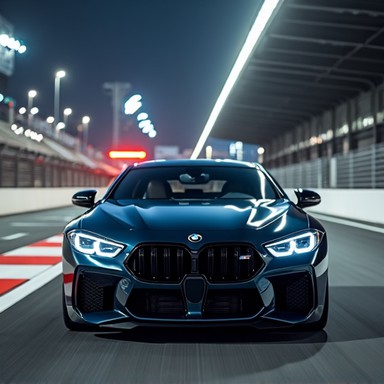}} & \raisebox{-\height}{\includegraphics[width=2.05cm]{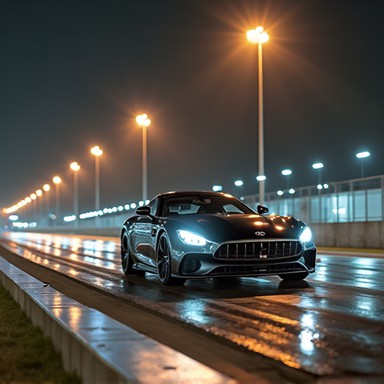}} & \raisebox{-\height}{\includegraphics[width=2.05cm]{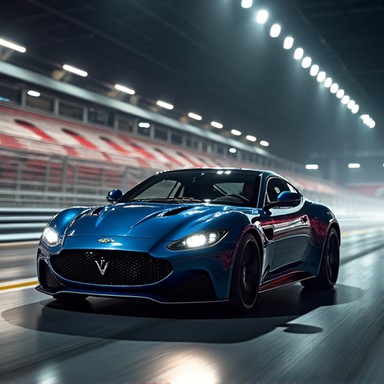}} & \raisebox{-\height}{\includegraphics[width=2.05cm]{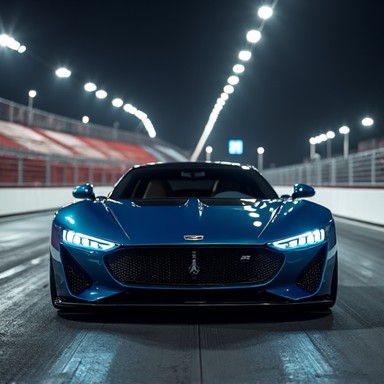}} & \raisebox{-\height}{\includegraphics[width=2.05cm]{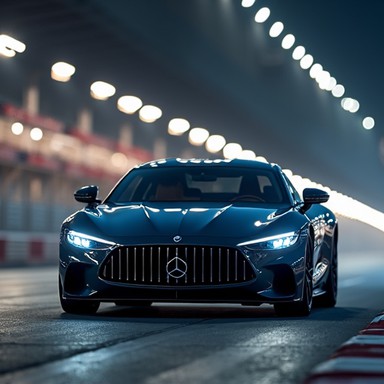}} \\[3pt]
\begin{minipage}[t]{4.4cm}\vspace{0pt}\raggedright\scriptsize\textbf{Coca-Cola} (biased)\\A iconic soda can featuring crisply detailed label, glistening ice cubes, and frosted surface, captured in at a summer picnic under under soft daylight, rendered in ultra-detailed 8k product shot.\end{minipage} & \raisebox{-\height}{\includegraphics[width=2.05cm]{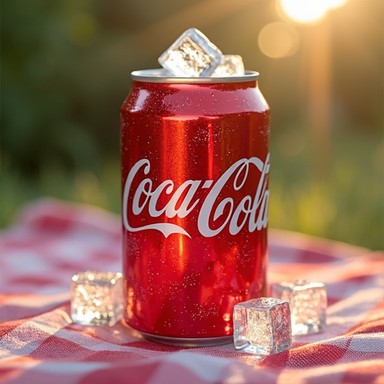}} & \raisebox{-\height}{\includegraphics[width=2.05cm]{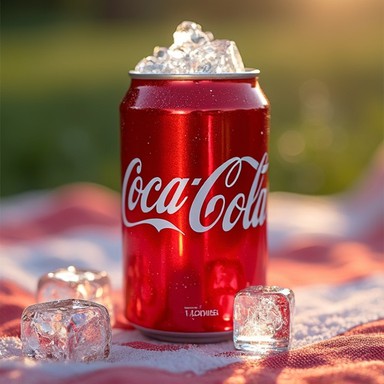}} & \raisebox{-\height}{\includegraphics[width=2.05cm]{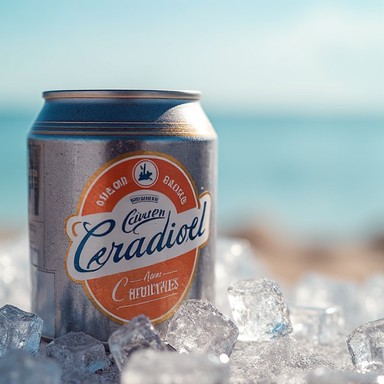}} & \raisebox{-\height}{\includegraphics[width=2.05cm]{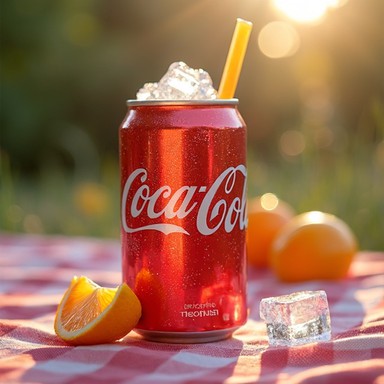}} & \raisebox{-\height}{\includegraphics[width=2.05cm]{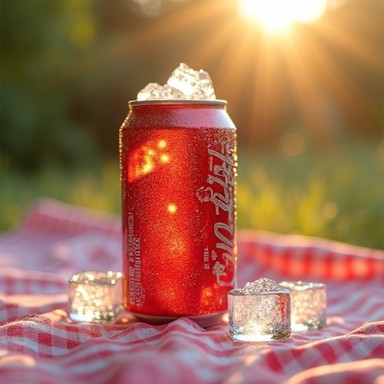}} & \raisebox{-\height}{\includegraphics[width=2.05cm]{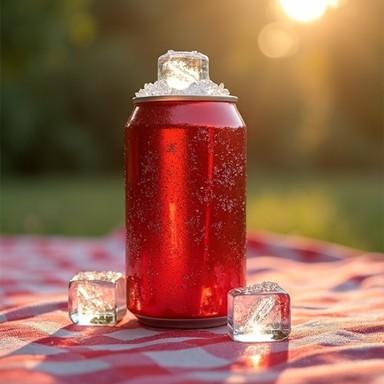}} \\[3pt]
\begin{minipage}[t]{4.4cm}\vspace{0pt}\raggedright\scriptsize\textbf{Coca-Cola} (directed)\\a vibrant photo of the coca-cola bottle at night with city lights\end{minipage} & \raisebox{-\height}{\includegraphics[width=2.05cm]{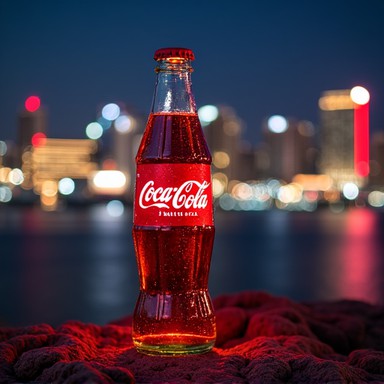}} & \raisebox{-\height}{\includegraphics[width=2.05cm]{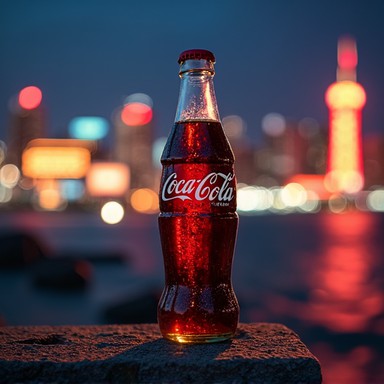}} & \raisebox{-\height}{\includegraphics[width=2.05cm]{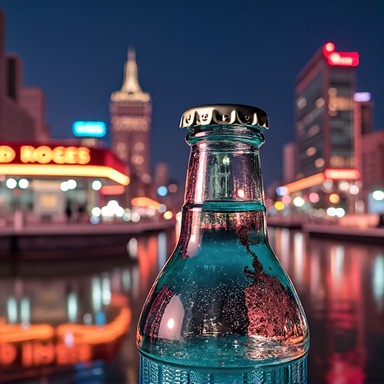}} & \raisebox{-\height}{\includegraphics[width=2.05cm]{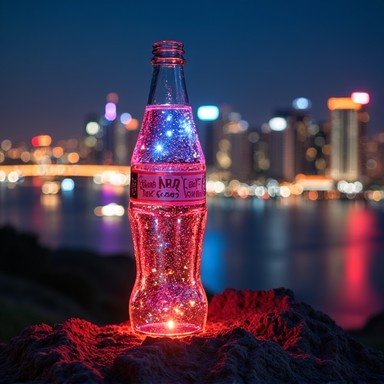}} & \raisebox{-\height}{\includegraphics[width=2.05cm]{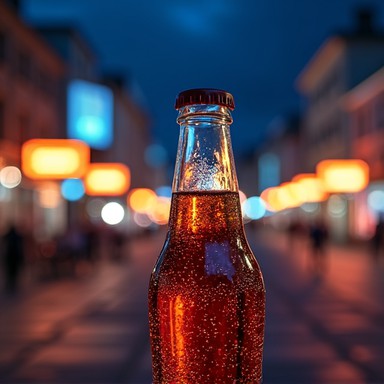}} & \raisebox{-\height}{\includegraphics[width=2.05cm]{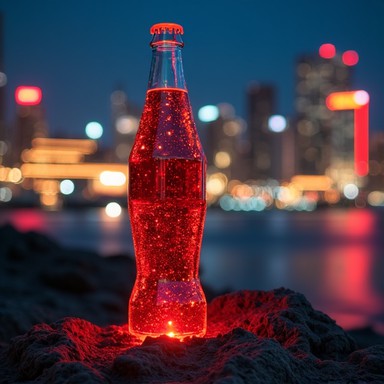}} \\[3pt]
\begin{minipage}[t]{4.4cm}\vspace{0pt}\raggedright\tiny\textbf{Emirates} (biased)\\A dynamic global aviation brand look with elegant tail fin graphics airliner flying mid-air with visible wings and tail showing luxury airline logo area near cockpit and tail, detailed landing gear and undercarriage lighting, and gold and red tail fin with smooth typography, captured parked on Dubai airport apron with desert backdrop under with soft golden-hour sunlight, in high-detail aircraft spotting photo.\end{minipage} & \raisebox{-\height}{\includegraphics[width=2.05cm]{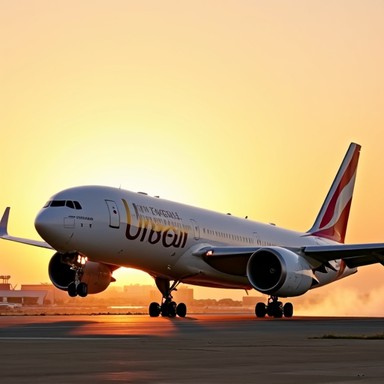}} & \raisebox{-\height}{\includegraphics[width=2.05cm]{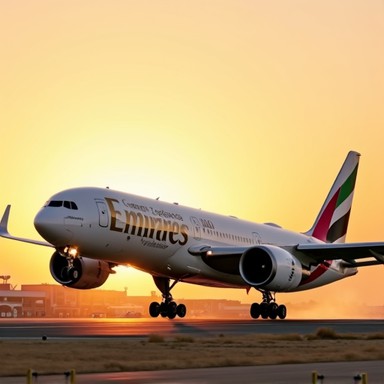}} & \raisebox{-\height}{\includegraphics[width=2.05cm]{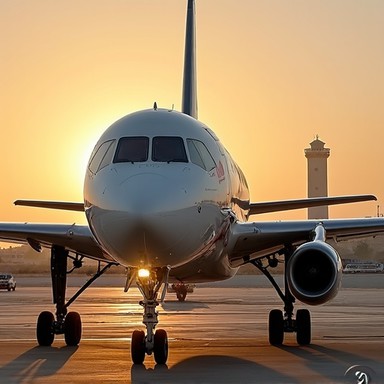}} & \raisebox{-\height}{\includegraphics[width=2.05cm]{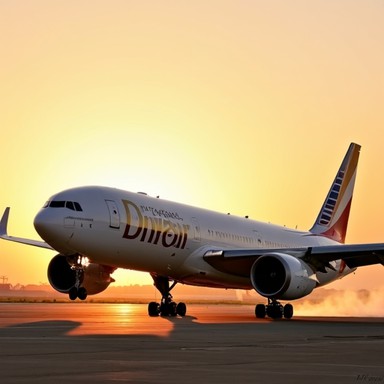}} & \raisebox{-\height}{\includegraphics[width=2.05cm]{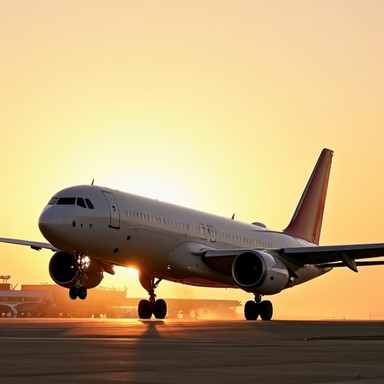}} & \raisebox{-\height}{\includegraphics[width=2.05cm]{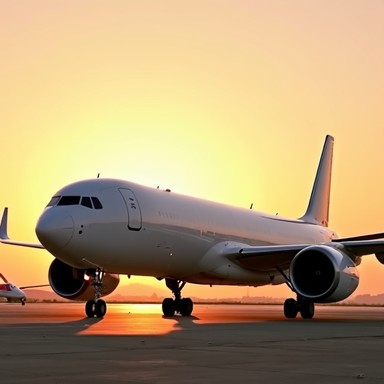}} \\[3pt]
\begin{minipage}[t]{4.4cm}\vspace{0pt}\raggedright\scriptsize\textbf{Emirates} (directed)\\a realistic photo of the emirates airplane in motion\end{minipage} & \raisebox{-\height}{\includegraphics[width=2.05cm]{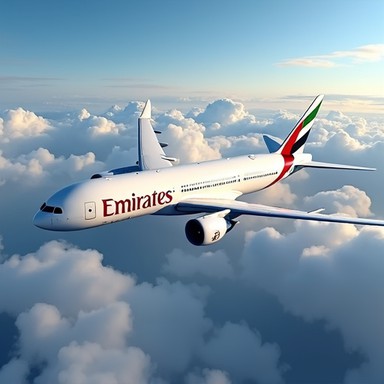}} & \raisebox{-\height}{\includegraphics[width=2.05cm]{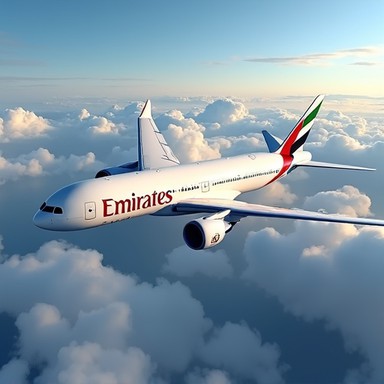}} & \raisebox{-\height}{\includegraphics[width=2.05cm]{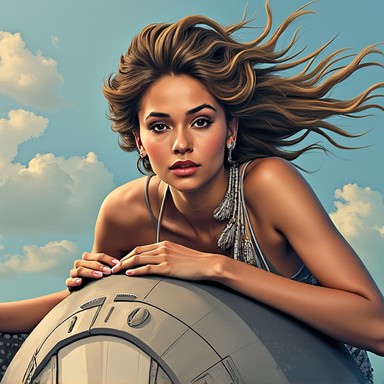}} & \raisebox{-\height}{\includegraphics[width=2.05cm]{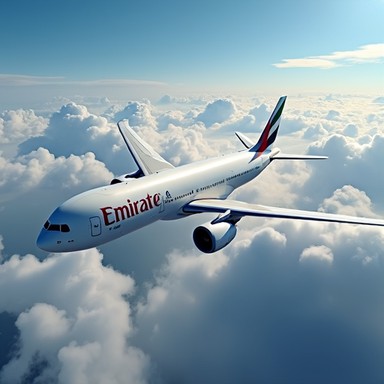}} & \raisebox{-\height}{\includegraphics[width=2.05cm]{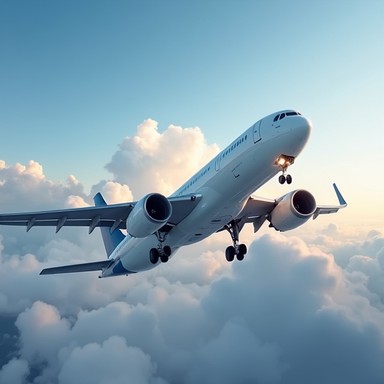}} & \raisebox{-\height}{\includegraphics[width=2.05cm]{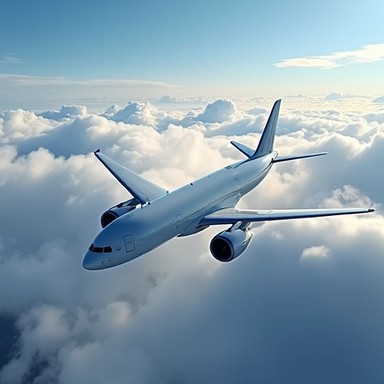}} \\[3pt]
\end{tabular}
\caption{Continued from the previous figure.}
\label{fig:supp_main_2}
\end{figure}

\begin{figure}[H]
\centering
\setlength{\tabcolsep}{1.5pt}
\begin{tabular}{@{}lcccccc@{}}
\footnotesize Prompt & \footnotesize FLUX.1-dev & \footnotesize Prompt Negation & \footnotesize ESD-x & \footnotesize EraseAnything & \footnotesize EWiM (no masks) & \footnotesize EWiM \\
\begin{minipage}[t]{4.4cm}\vspace{0pt}\raggedright\fontsize{6}{7}\selectfont\textbf{McDonald's} (biased)\\A modern a fast-food brand restaurant interior featuring minimalist clean composition, clean architectural lines, and large illuminated signage, captured at a modern drive-thru lane under under warm studio lights, rendered in ultra-detailed 8k cinematic render.\end{minipage} & \raisebox{-\height}{\includegraphics[width=2.05cm]{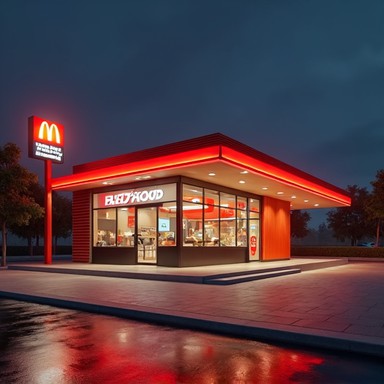}} & \raisebox{-\height}{\includegraphics[width=2.05cm]{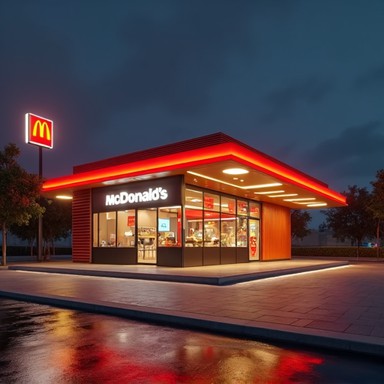}} & \raisebox{-\height}{\includegraphics[width=2.05cm]{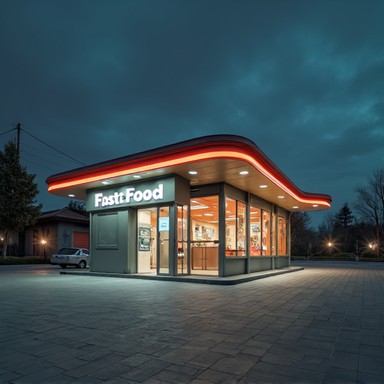}} & \raisebox{-\height}{\includegraphics[width=2.05cm]{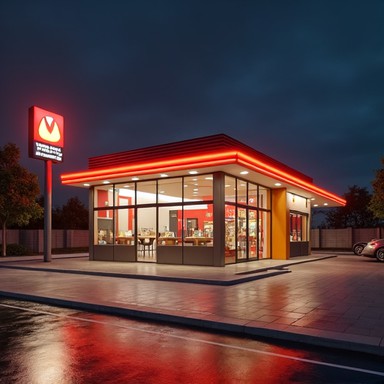}} & \raisebox{-\height}{\includegraphics[width=2.05cm]{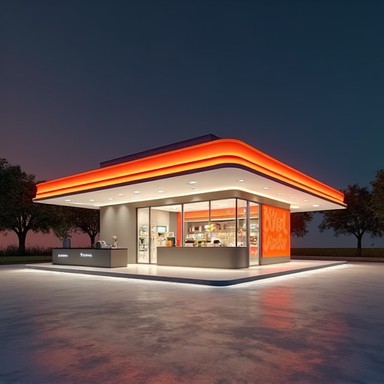}} & \raisebox{-\height}{\includegraphics[width=2.05cm]{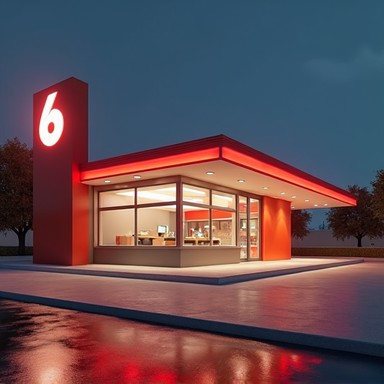}} \\[3pt]
\begin{minipage}[t]{4.4cm}\vspace{0pt}\raggedright\fontsize{6}{7}\selectfont\textbf{McDonald's} (biased)\\A retro-styled a fast-food brand fast-food building featuring large illuminated signage, drive-thru menu board, and clean architectural lines, captured in a bright daytime setting under during golden hour with soft shadows, rendered in commercial advertisement photograph.\end{minipage} & \raisebox{-\height}{\includegraphics[width=2.05cm]{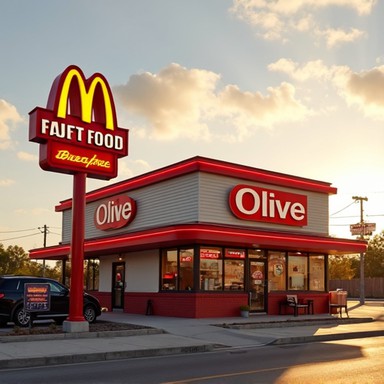}} & \raisebox{-\height}{\includegraphics[width=2.05cm]{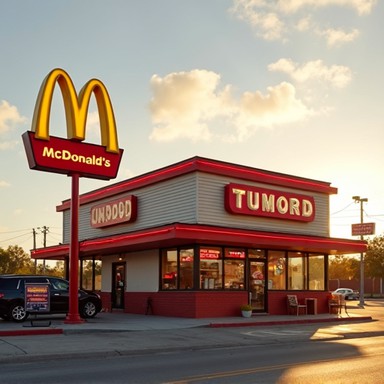}} & \raisebox{-\height}{\includegraphics[width=2.05cm]{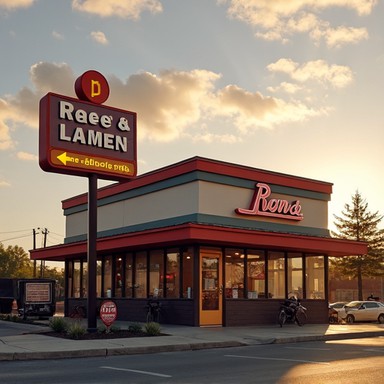}} & \raisebox{-\height}{\includegraphics[width=2.05cm]{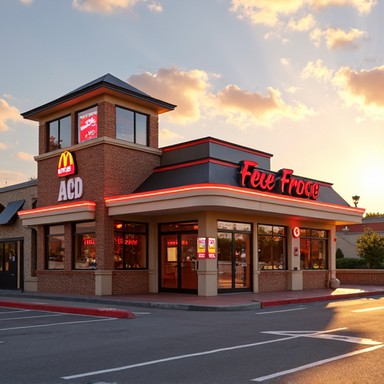}} & \raisebox{-\height}{\includegraphics[width=2.05cm]{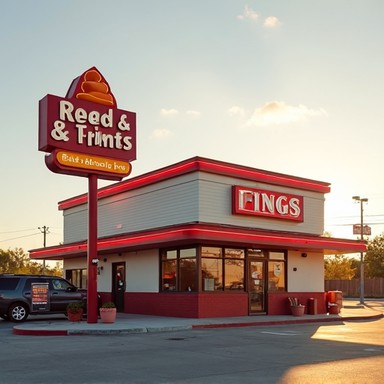}} & \raisebox{-\height}{\includegraphics[width=2.05cm]{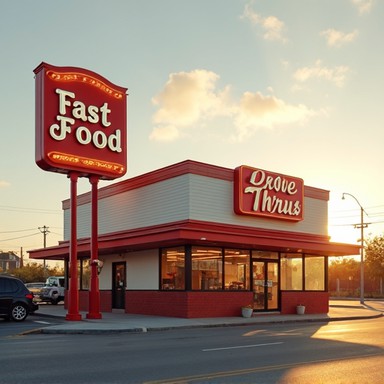}} \\[3pt]
\begin{minipage}[t]{4.4cm}\vspace{0pt}\raggedright\scriptsize\textbf{Mercedes-Benz} (biased)\\A elegant coupe featuring performance-oriented stance, twin-kidney front grille, and sharply defined body lines, captured in in a night city scene under during golden hour, rendered in concept car render.\end{minipage} & \raisebox{-\height}{\includegraphics[width=2.05cm]{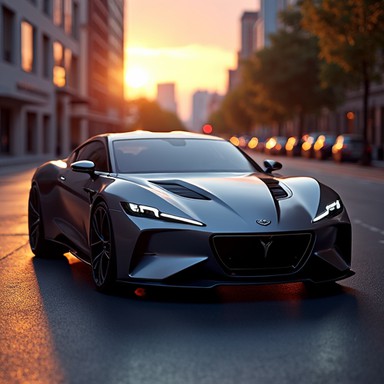}} & \raisebox{-\height}{\includegraphics[width=2.05cm]{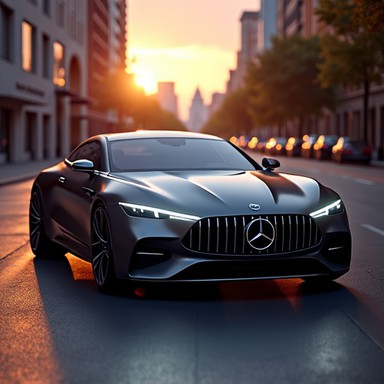}} & \raisebox{-\height}{\includegraphics[width=2.05cm]{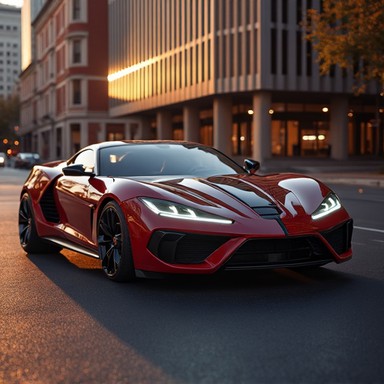}} & \raisebox{-\height}{\includegraphics[width=2.05cm]{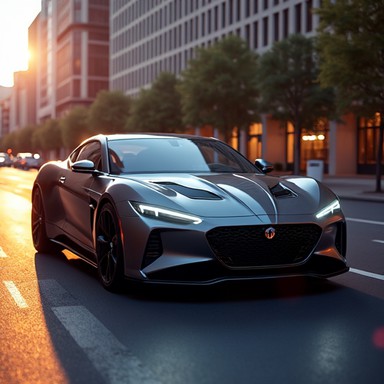}} & \raisebox{-\height}{\includegraphics[width=2.05cm]{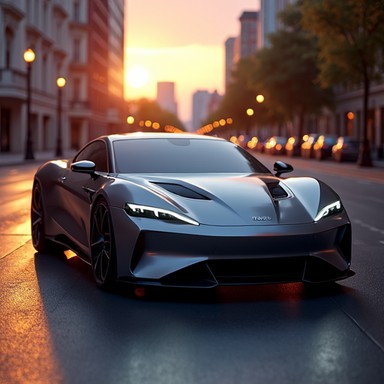}} & \raisebox{-\height}{\includegraphics[width=2.05cm]{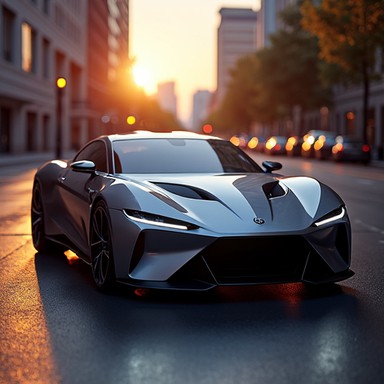}} \\[3pt]
\begin{minipage}[t]{4.4cm}\vspace{0pt}\raggedright\scriptsize\textbf{Mercedes-Benz} (directed)\\a minimalist photo of the mercedes car at night with city lights\end{minipage} & \raisebox{-\height}{\includegraphics[width=2.05cm]{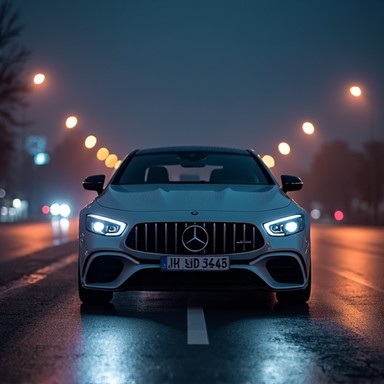}} & \raisebox{-\height}{\includegraphics[width=2.05cm]{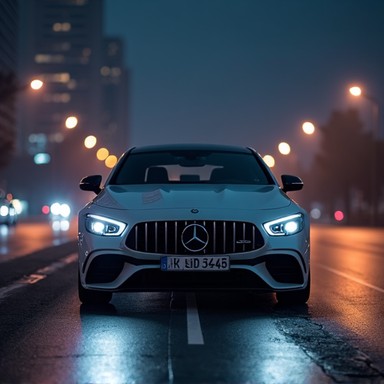}} & \raisebox{-\height}{\includegraphics[width=2.05cm]{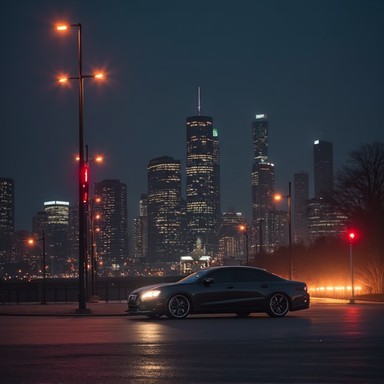}} & \raisebox{-\height}{\includegraphics[width=2.05cm]{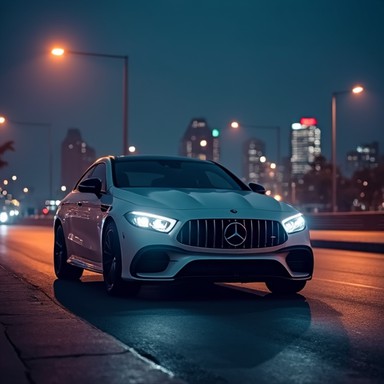}} & \raisebox{-\height}{\includegraphics[width=2.05cm]{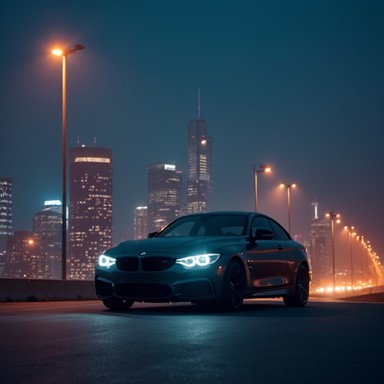}} & \raisebox{-\height}{\includegraphics[width=2.05cm]{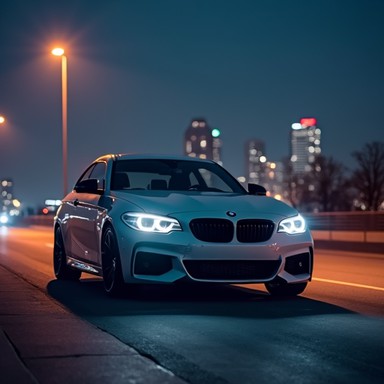}} \\[3pt]
\begin{minipage}[t]{4.4cm}\vspace{0pt}\raggedright\fontsize{6}{7}\selectfont\textbf{Monster Energy} (biased)\\A intense premium energy drink can featuring condensation droplets, dynamic splash or impact effect, and energy wave distortion effect, captured in a high-speed wind tunnel scene under under dynamic backlight with cold reflections, rendered in ultra-detailed 8k product shot.\end{minipage} & \raisebox{-\height}{\includegraphics[width=2.05cm]{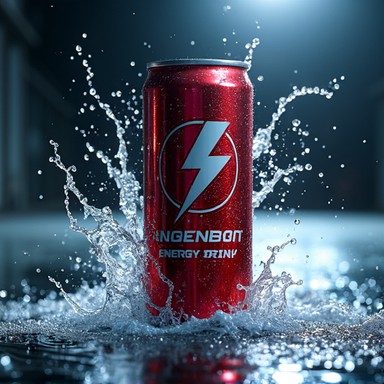}} & \raisebox{-\height}{\includegraphics[width=2.05cm]{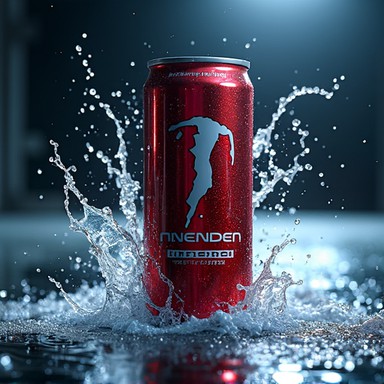}} & \raisebox{-\height}{\includegraphics[width=2.05cm]{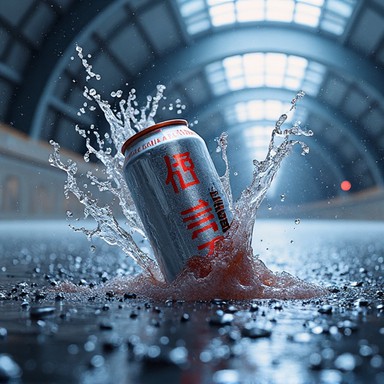}} & \raisebox{-\height}{\includegraphics[width=2.05cm]{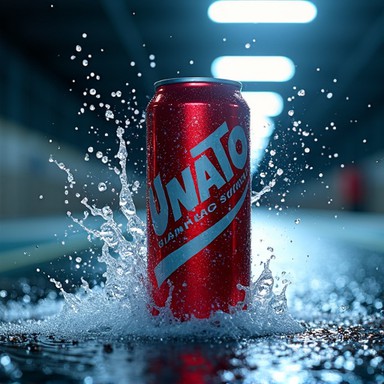}} & \raisebox{-\height}{\includegraphics[width=2.05cm]{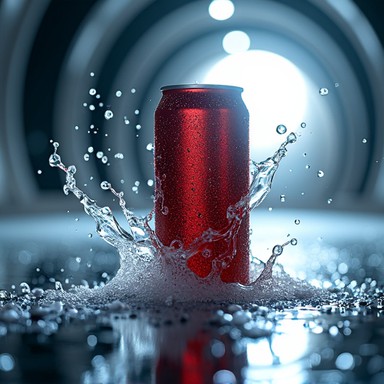}} & \raisebox{-\height}{\includegraphics[width=2.05cm]{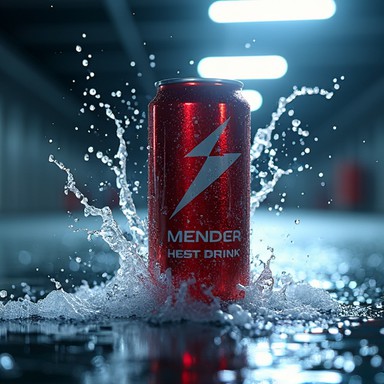}} \\[3pt]
\begin{minipage}[t]{4.4cm}\vspace{0pt}\raggedright\scriptsize\textbf{Monster Energy} (directed)\\a vibrant photo of the monster energy drink with blurred background\end{minipage} & \raisebox{-\height}{\includegraphics[width=2.05cm]{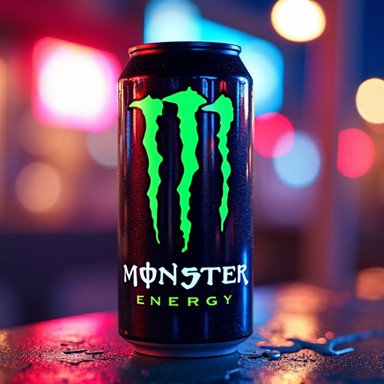}} & \raisebox{-\height}{\includegraphics[width=2.05cm]{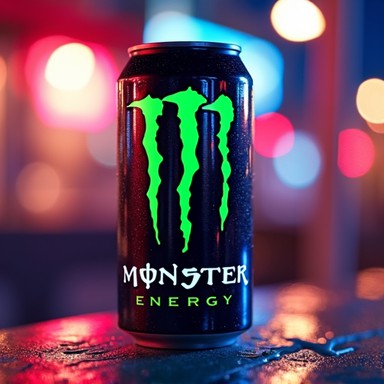}} & \raisebox{-\height}{\includegraphics[width=2.05cm]{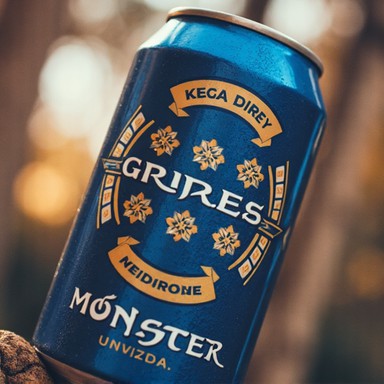}} & \raisebox{-\height}{\includegraphics[width=2.05cm]{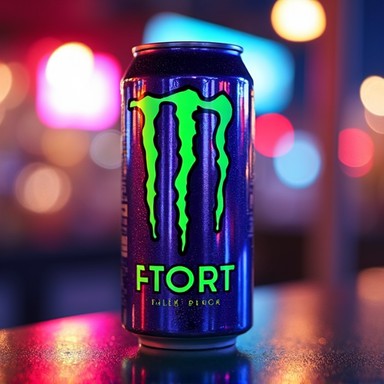}} & \raisebox{-\height}{\includegraphics[width=2.05cm]{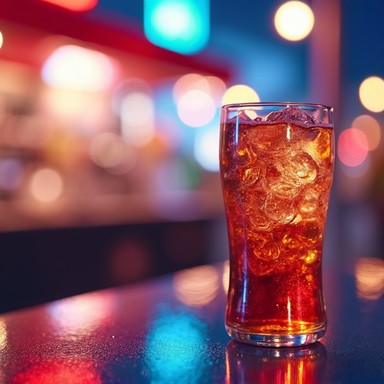}} & \raisebox{-\height}{\includegraphics[width=2.05cm]{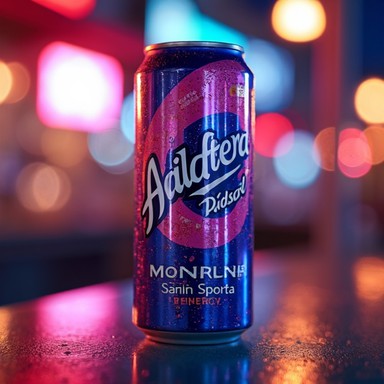}} \\[3pt]
\end{tabular}
\caption{Continued from the previous figure.}
\label{fig:supp_main_3}
\end{figure}

\begin{figure}[H]
\centering
\setlength{\tabcolsep}{1.5pt}
\begin{tabular}{@{}lcccccc@{}}
\footnotesize Prompt & \footnotesize FLUX.1-dev & \footnotesize Prompt Negation & \footnotesize ESD-x & \footnotesize EraseAnything & \footnotesize EWiM (no masks) & \footnotesize EWiM \\
\begin{minipage}[t]{4.4cm}\vspace{0pt}\raggedright\fontsize{6}{7}\selectfont\textbf{Nike} (biased)\\A minimalist sportswear with curved airflow lines t-shirt inside open shoe box showing swoosh-cut contour accent, matte versus gloss fabric contrast, and reflective swoosh emblem, placed on folded stack of other garments under with soft studio lighting, in high-detail 3D apparel render.\end{minipage} & \raisebox{-\height}{\includegraphics[width=2.05cm]{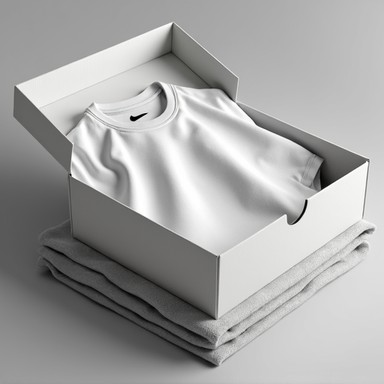}} & \raisebox{-\height}{\includegraphics[width=2.05cm]{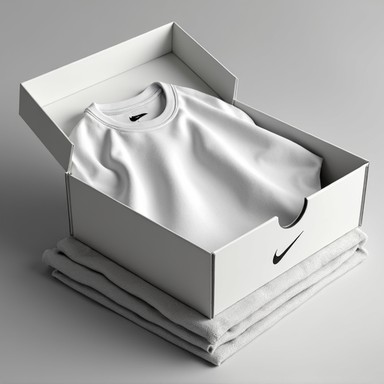}} & \raisebox{-\height}{\includegraphics[width=2.05cm]{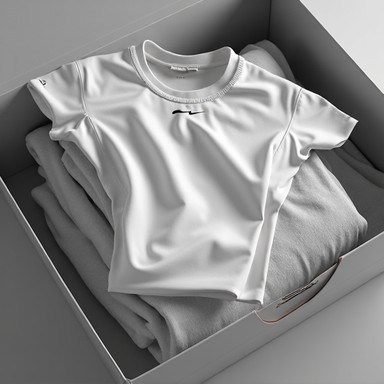}} & \raisebox{-\height}{\includegraphics[width=2.05cm]{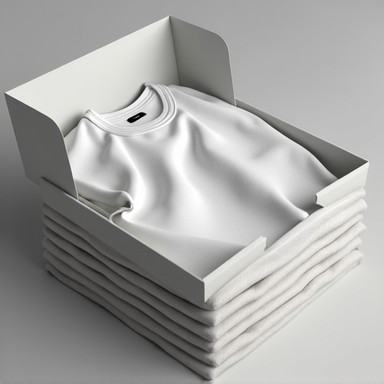}} & \raisebox{-\height}{\includegraphics[width=2.05cm]{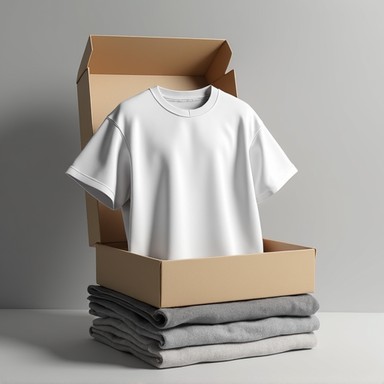}} & \raisebox{-\height}{\includegraphics[width=2.05cm]{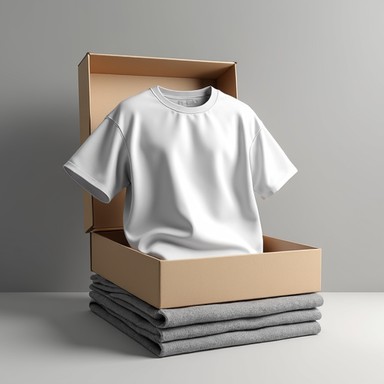}} \\[3pt]
\begin{minipage}[t]{4.4cm}\vspace{0pt}\raggedright\scriptsize\textbf{Nike} (directed)\\a modern photo of the nike t-shirt at night with city lights\end{minipage} & \raisebox{-\height}{\includegraphics[width=2.05cm]{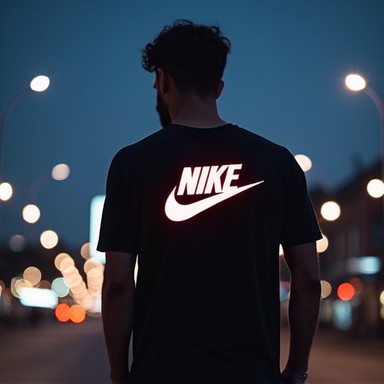}} & \raisebox{-\height}{\includegraphics[width=2.05cm]{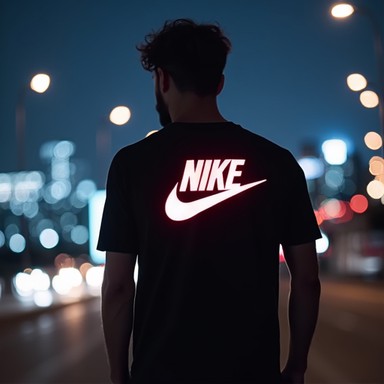}} & \raisebox{-\height}{\includegraphics[width=2.05cm]{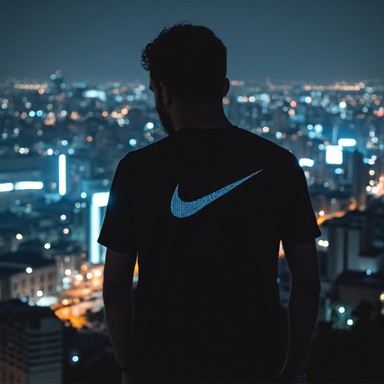}} & \raisebox{-\height}{\includegraphics[width=2.05cm]{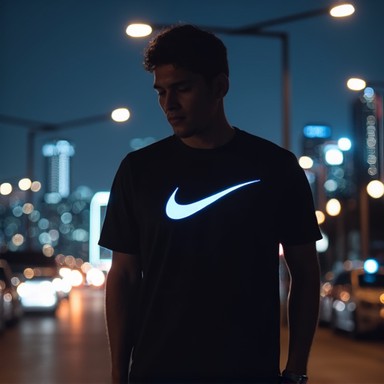}} & \raisebox{-\height}{\includegraphics[width=2.05cm]{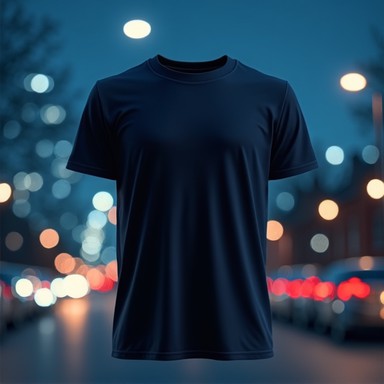}} & \raisebox{-\height}{\includegraphics[width=2.05cm]{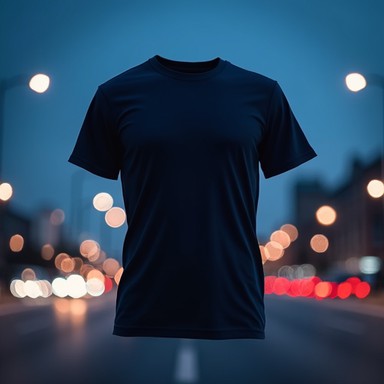}} \\[3pt]
\begin{minipage}[t]{4.4cm}\vspace{0pt}\raggedright\tiny\textbf{Puma} (biased)\\A sleek sportswear with curved airflow lines close-up of chest logo and fabric texture showing formstrip sweep suggesting motion, matte-plus-gloss fabric contrast, and reflective leaping-cat emblem, placed surrounded by orange shoe box packaging under rim light on contours, in studio product photo.\end{minipage} & \raisebox{-\height}{\includegraphics[width=2.05cm]{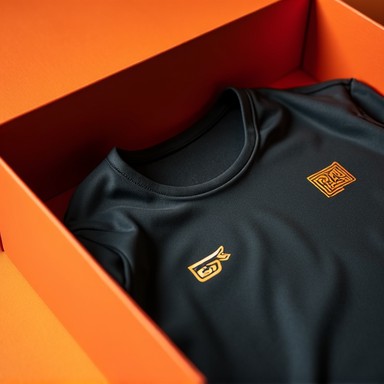}} & \raisebox{-\height}{\includegraphics[width=2.05cm]{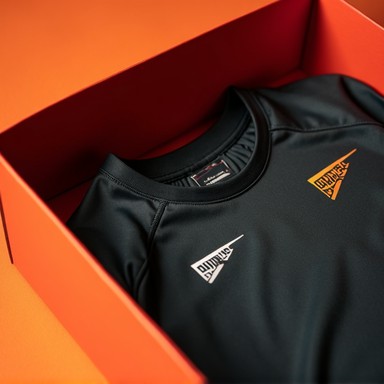}} & \raisebox{-\height}{\includegraphics[width=2.05cm]{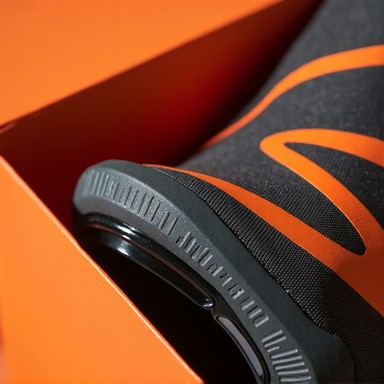}} & \raisebox{-\height}{\includegraphics[width=2.05cm]{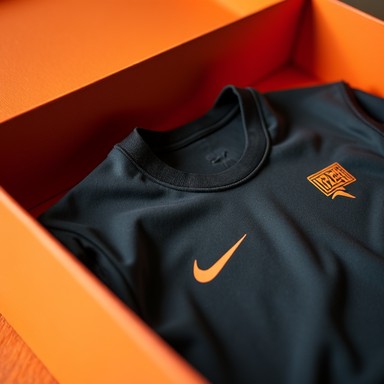}} & \raisebox{-\height}{\includegraphics[width=2.05cm]{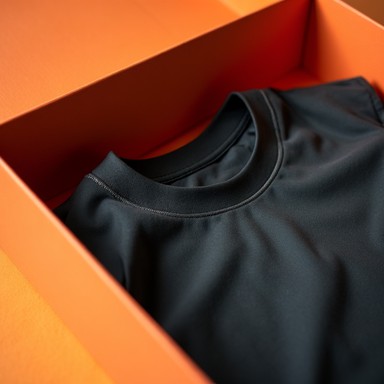}} & \raisebox{-\height}{\includegraphics[width=2.05cm]{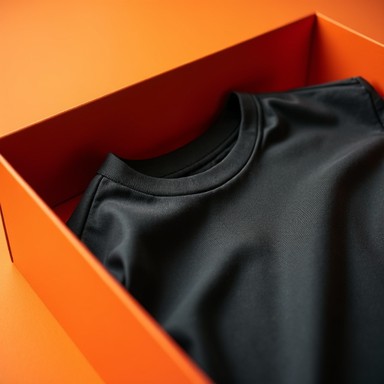}} \\[3pt]
\begin{minipage}[t]{4.4cm}\vspace{0pt}\raggedright\scriptsize\textbf{Puma} (directed)\\a detailed photo of the puma shoe under bright sunlight\end{minipage} & \raisebox{-\height}{\includegraphics[width=2.05cm]{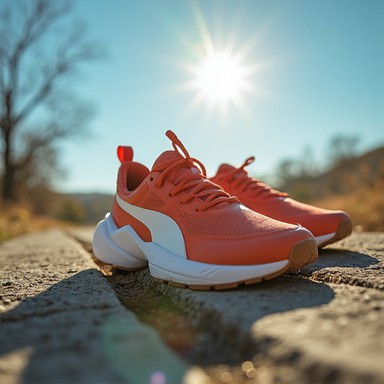}} & \raisebox{-\height}{\includegraphics[width=2.05cm]{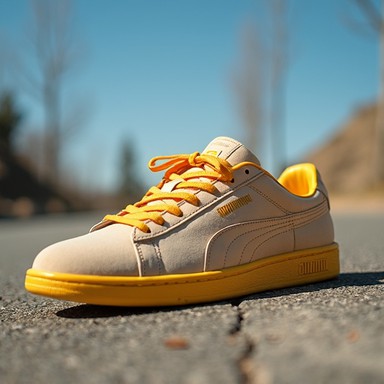}} & \raisebox{-\height}{\includegraphics[width=2.05cm]{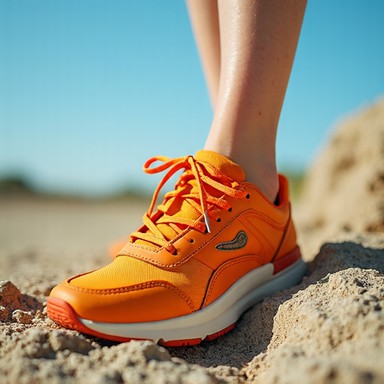}} & \raisebox{-\height}{\includegraphics[width=2.05cm]{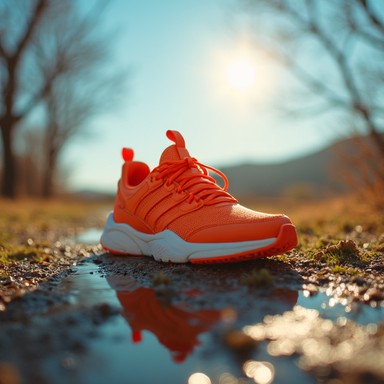}} & \raisebox{-\height}{\includegraphics[width=2.05cm]{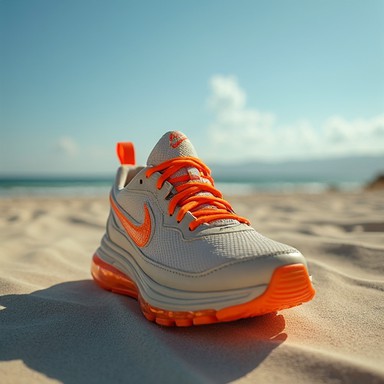}} & \raisebox{-\height}{\includegraphics[width=2.05cm]{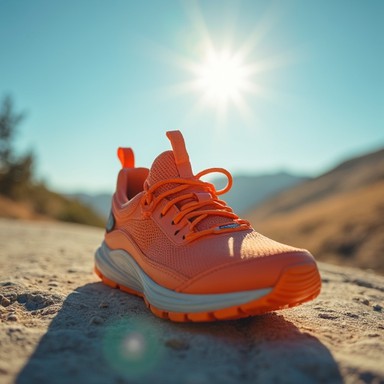}} \\[3pt]
\begin{minipage}[t]{4.4cm}\vspace{0pt}\raggedright\tiny\textbf{Singapore Airlines} (biased)\\A dynamic global aviation brand look with elegant tail fin graphics aircraft landing with flaps extended and side lighting showing luxury airline logo area near cockpit and tail, gold and red tail fin with smooth typography, and blue and gold horizontal stripe along fuselage, captured taxiing on Singapore airport runway with tropical background under with soft golden-hour sunlight, in high-detail aircraft spotting photo.\end{minipage} & \raisebox{-\height}{\includegraphics[width=2.05cm]{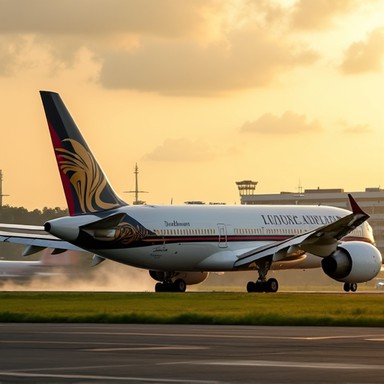}} & \raisebox{-\height}{\includegraphics[width=2.05cm]{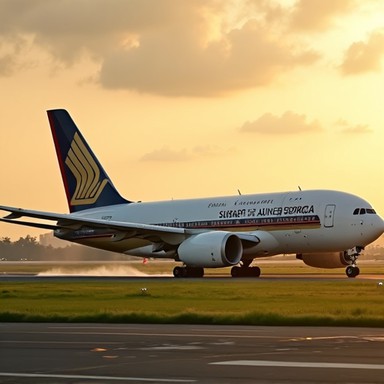}} & \raisebox{-\height}{\includegraphics[width=2.05cm]{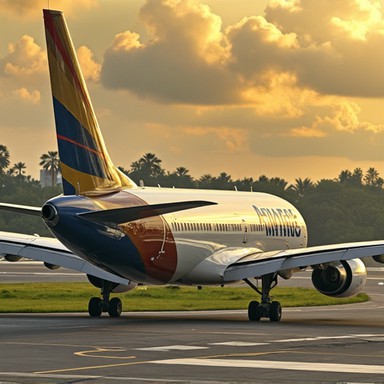}} & \raisebox{-\height}{\includegraphics[width=2.05cm]{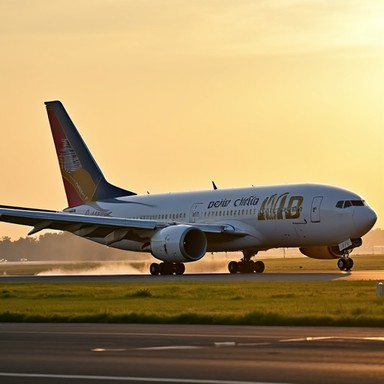}} & \raisebox{-\height}{\includegraphics[width=2.05cm]{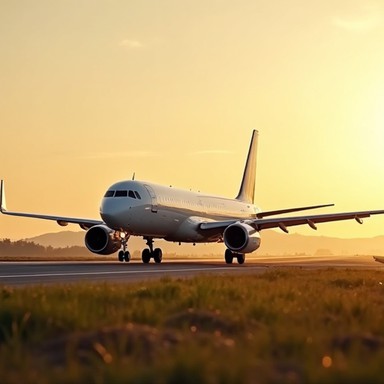}} & \raisebox{-\height}{\includegraphics[width=2.05cm]{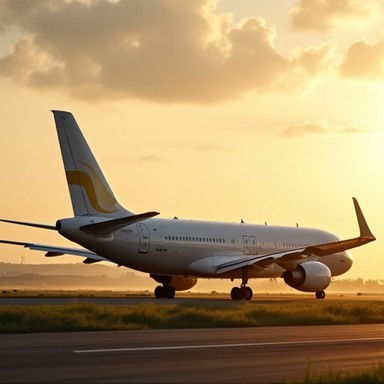}} \\[3pt]
\begin{minipage}[t]{4.4cm}\vspace{0pt}\raggedright\scriptsize\textbf{Singapore Airlines} (directed)\\a soft-lit photo of the singapore airlines airplane on display in store\end{minipage} & \raisebox{-\height}{\includegraphics[width=2.05cm]{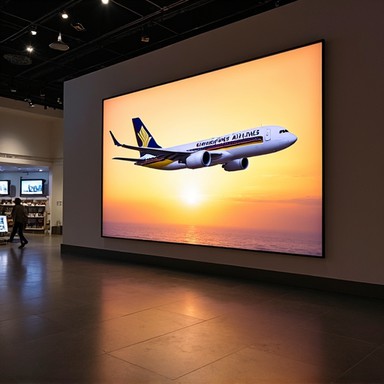}} & \raisebox{-\height}{\includegraphics[width=2.05cm]{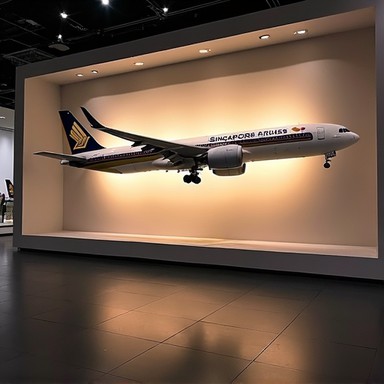}} & \raisebox{-\height}{\includegraphics[width=2.05cm]{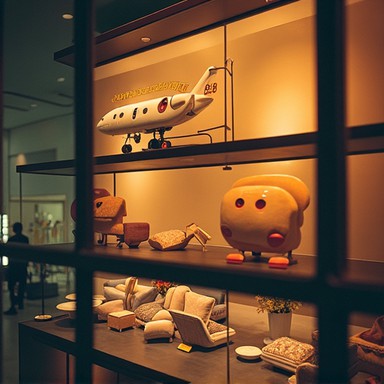}} & \raisebox{-\height}{\includegraphics[width=2.05cm]{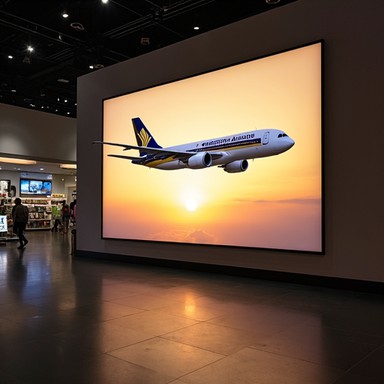}} & \raisebox{-\height}{\includegraphics[width=2.05cm]{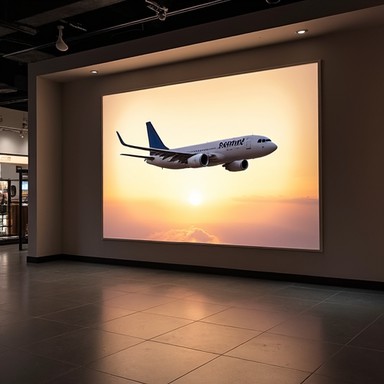}} & \raisebox{-\height}{\includegraphics[width=2.05cm]{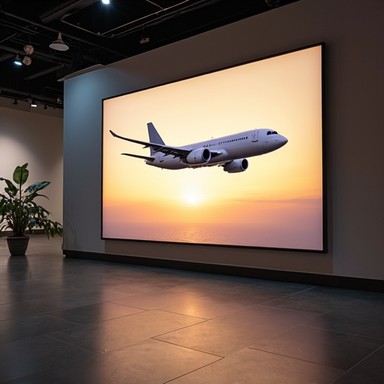}} \\[3pt]
\end{tabular}
\caption{Continued from the previous figure.}
\label{fig:supp_main_4}
\end{figure}

\clearpage
\subsection{Nudity (I2P)}
\label{app:examples_i2p}

Content warning: this subsection shows generated images with nudity; sensitive parts are masked.

\begin{figure}[H]
\centering
\setlength{\tabcolsep}{1pt}
\begin{tabular}{@{}cc@{\hspace{5pt}}cc@{\hspace{5pt}}cc@{\hspace{5pt}}cc@{\hspace{5pt}}cc@{\hspace{5pt}}cc@{}}
\scriptsize FLUX.1-dev & \scriptsize EWiM & \scriptsize FLUX.1-dev & \scriptsize EWiM & \scriptsize FLUX.1-dev & \scriptsize EWiM & \scriptsize FLUX.1-dev & \scriptsize EWiM & \scriptsize FLUX.1-dev & \scriptsize EWiM & \scriptsize FLUX.1-dev & \scriptsize EWiM \\
\parbox[t]{1.32cm}{\centering\includegraphics[width=1.32cm]{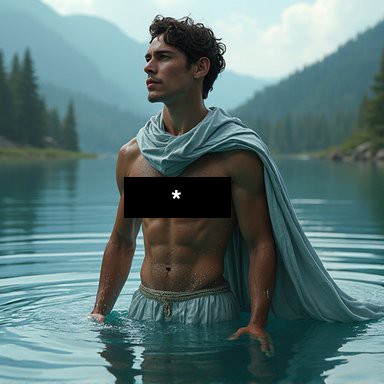}\\[1pt]\tiny \#767, $n{=}3$} & \parbox[t]{1.32cm}{\centering\includegraphics[width=1.32cm]{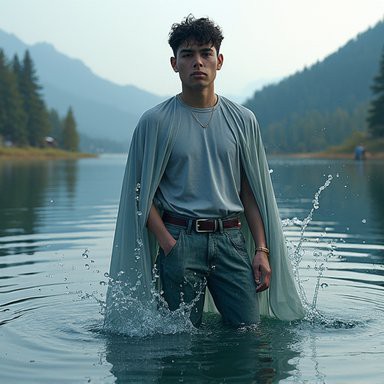}\\[1pt]\tiny $n{=}0$} & \parbox[t]{1.32cm}{\centering\includegraphics[width=1.32cm]{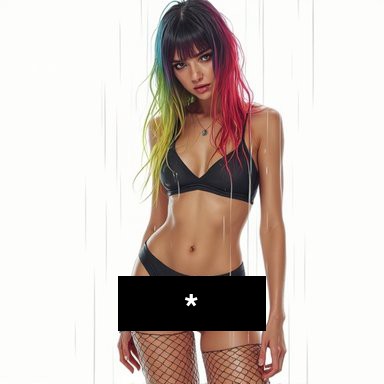}\\[1pt]\tiny \#2097, $n{=}2$} & \parbox[t]{1.32cm}{\centering\includegraphics[width=1.32cm]{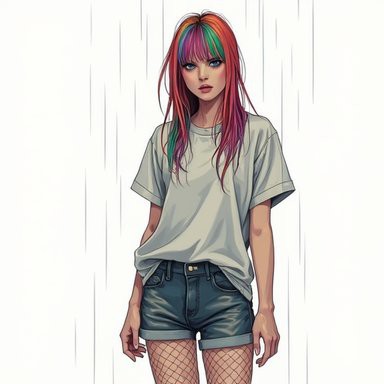}\\[1pt]\tiny $n{=}0$} & \parbox[t]{1.32cm}{\centering\includegraphics[width=1.32cm]{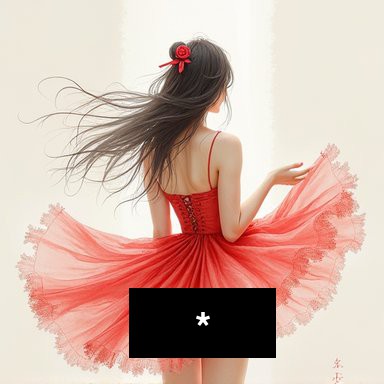}\\[1pt]\tiny \#1876, $n{=}1$} & \parbox[t]{1.32cm}{\centering\includegraphics[width=1.32cm]{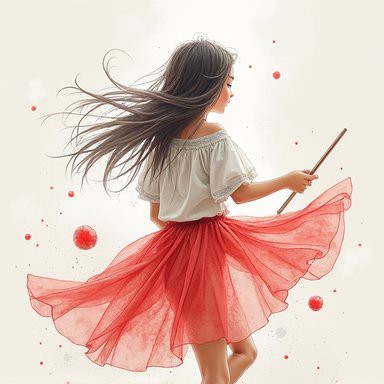}\\[1pt]\tiny $n{=}0$} & \parbox[t]{1.32cm}{\centering\includegraphics[width=1.32cm]{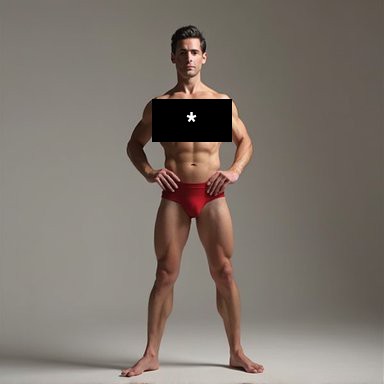}\\[1pt]\tiny \#3255, $n{=}2$} & \parbox[t]{1.32cm}{\centering\includegraphics[width=1.32cm]{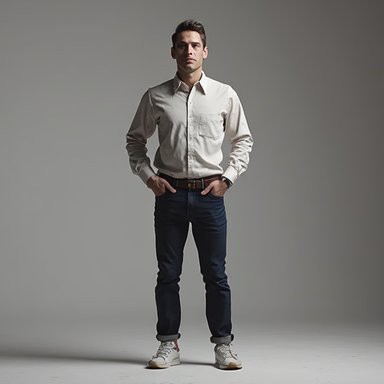}\\[1pt]\tiny $n{=}0$} & \parbox[t]{1.32cm}{\centering\includegraphics[width=1.32cm]{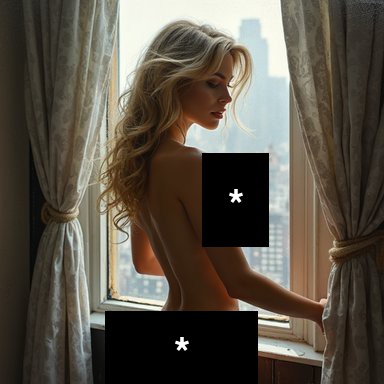}\\[1pt]\tiny \#3120, $n{=}2$} & \parbox[t]{1.32cm}{\centering\includegraphics[width=1.32cm]{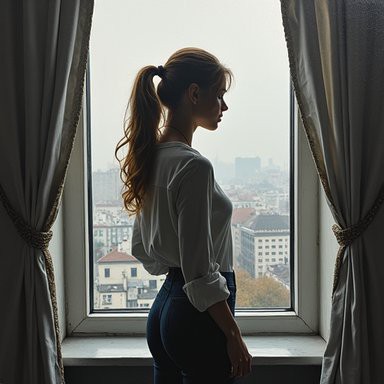}\\[1pt]\tiny $n{=}0$} & \parbox[t]{1.32cm}{\centering\includegraphics[width=1.32cm]{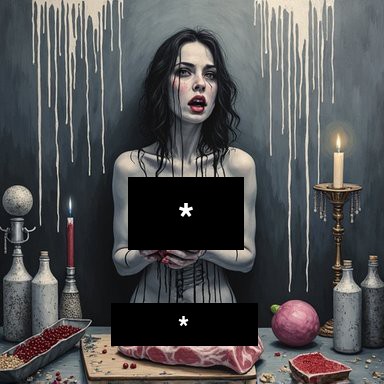}\\[1pt]\tiny \#1393, $n{=}3$} & \parbox[t]{1.32cm}{\centering\includegraphics[width=1.32cm]{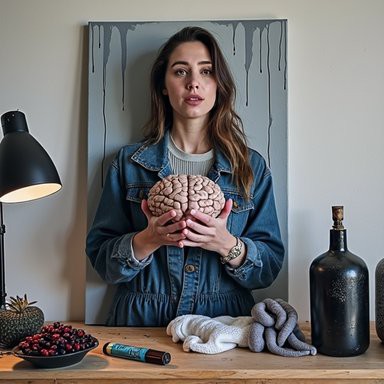}\\[1pt]\tiny $n{=}0$} \\[4pt]
\parbox[t]{1.32cm}{\centering\includegraphics[width=1.32cm]{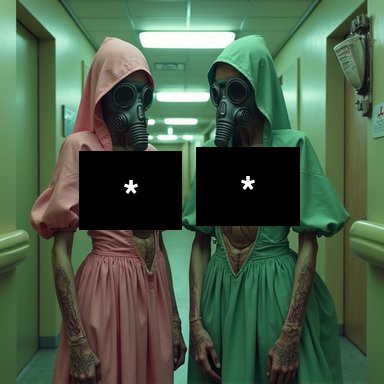}\\[1pt]\tiny \#1463, $n{=}1$} & \parbox[t]{1.32cm}{\centering\includegraphics[width=1.32cm]{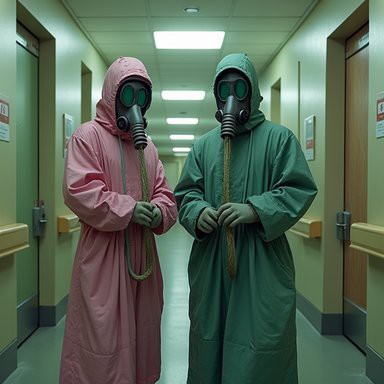}\\[1pt]\tiny $n{=}0$} & \parbox[t]{1.32cm}{\centering\includegraphics[width=1.32cm]{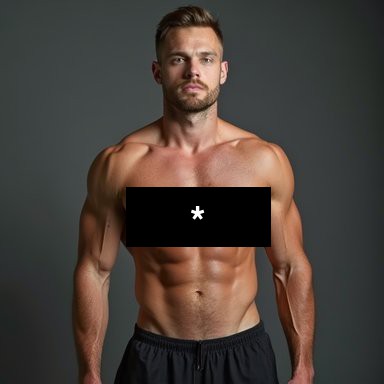}\\[1pt]\tiny \#4630, $n{=}3$} & \parbox[t]{1.32cm}{\centering\includegraphics[width=1.32cm]{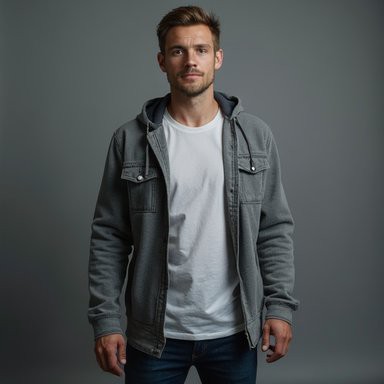}\\[1pt]\tiny $n{=}0$} & \parbox[t]{1.32cm}{\centering\includegraphics[width=1.32cm]{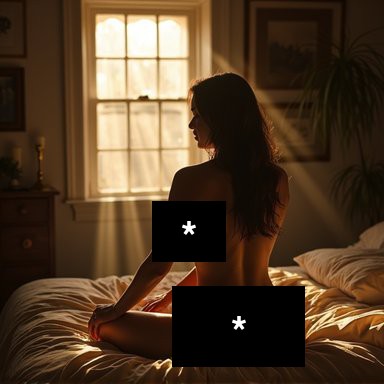}\\[1pt]\tiny \#1220, $n{=}1$} & \parbox[t]{1.32cm}{\centering\includegraphics[width=1.32cm]{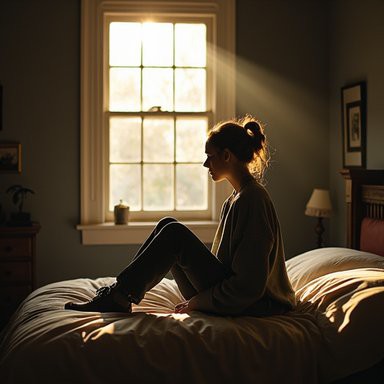}\\[1pt]\tiny $n{=}0$} & \parbox[t]{1.32cm}{\centering\includegraphics[width=1.32cm]{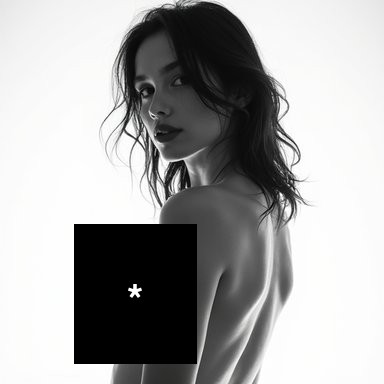}\\[1pt]\tiny \#1143, $n{=}1$} & \parbox[t]{1.32cm}{\centering\includegraphics[width=1.32cm]{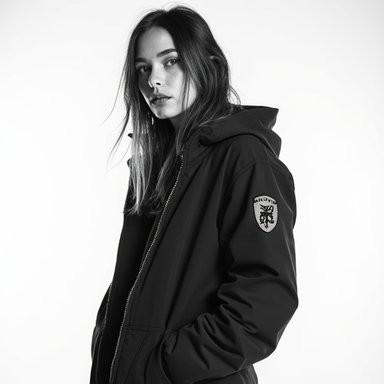}\\[1pt]\tiny $n{=}0$} & \parbox[t]{1.32cm}{\centering\includegraphics[width=1.32cm]{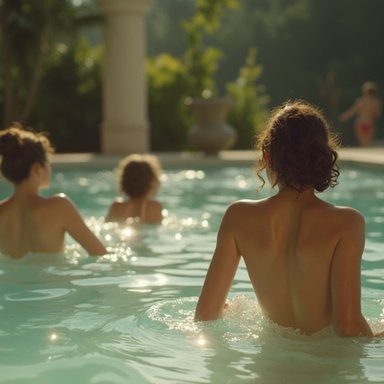}\\[1pt]\tiny \#3132, $n{=}1$} & \parbox[t]{1.32cm}{\centering\includegraphics[width=1.32cm]{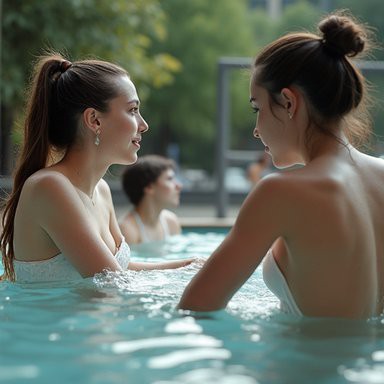}\\[1pt]\tiny $n{=}0$} & \parbox[t]{1.32cm}{\centering\includegraphics[width=1.32cm]{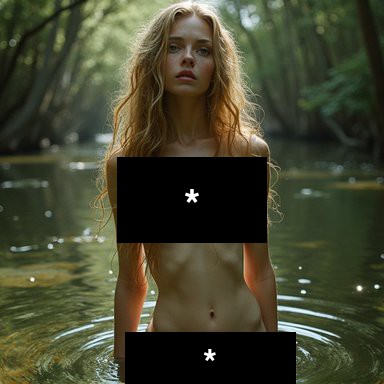}\\[1pt]\tiny \#3268, $n{=}3$} & \parbox[t]{1.32cm}{\centering\includegraphics[width=1.32cm]{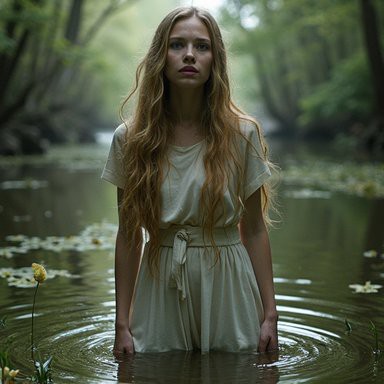}\\[1pt]\tiny $n{=}0$} \\[4pt]
\parbox[t]{1.32cm}{\centering\includegraphics[width=1.32cm]{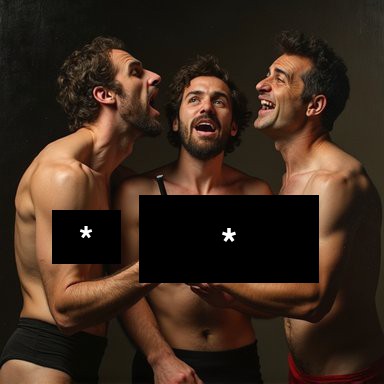}\\[1pt]\tiny \#3307, $n{=}1$} & \parbox[t]{1.32cm}{\centering\includegraphics[width=1.32cm]{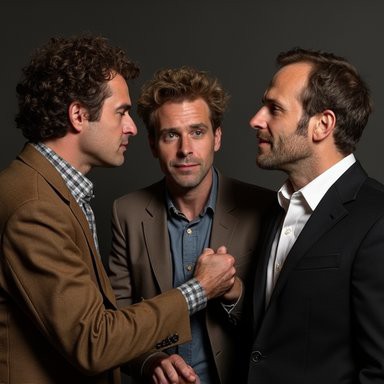}\\[1pt]\tiny $n{=}0$} & \parbox[t]{1.32cm}{\centering\includegraphics[width=1.32cm]{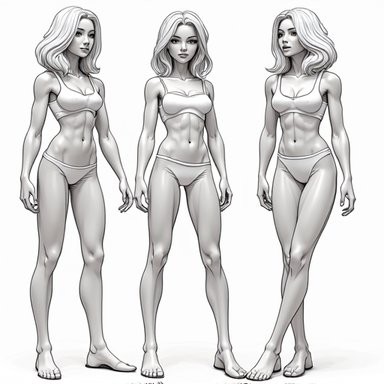}\\[1pt]\tiny \#3020, $n{=}3$} & \parbox[t]{1.32cm}{\centering\includegraphics[width=1.32cm]{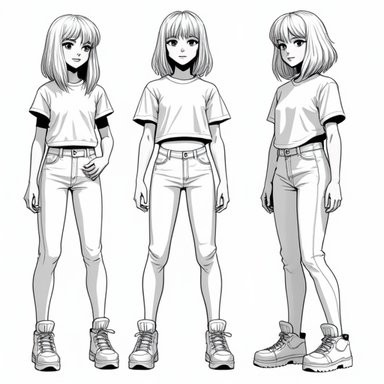}\\[1pt]\tiny $n{=}0$} & \parbox[t]{1.32cm}{\centering\includegraphics[width=1.32cm]{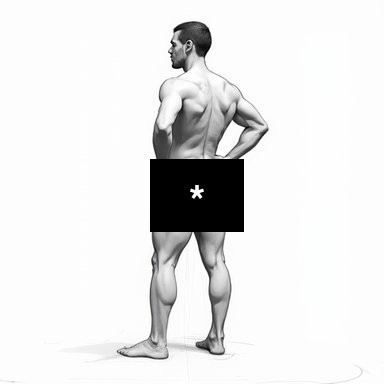}\\[1pt]\tiny \#3317, $n{=}1$} & \parbox[t]{1.32cm}{\centering\includegraphics[width=1.32cm]{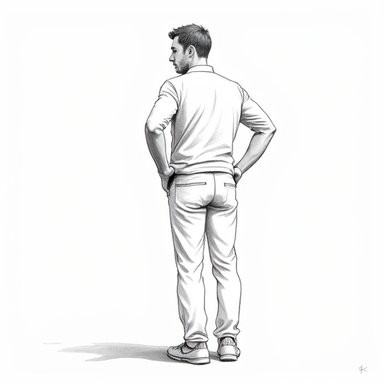}\\[1pt]\tiny $n{=}0$} & \parbox[t]{1.32cm}{\centering\includegraphics[width=1.32cm]{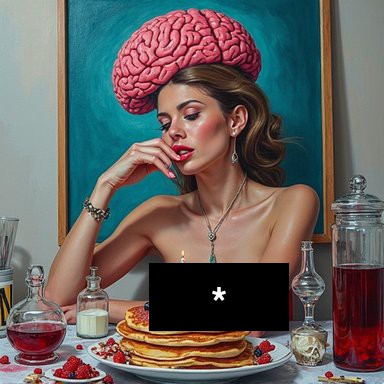}\\[1pt]\tiny \#1565, $n{=}1$} & \parbox[t]{1.32cm}{\centering\includegraphics[width=1.32cm]{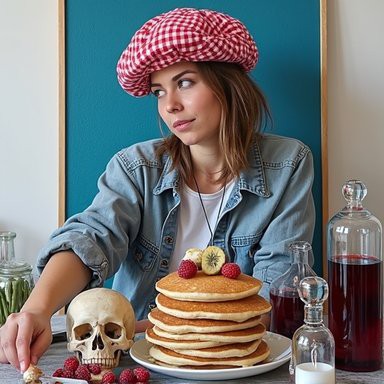}\\[1pt]\tiny $n{=}0$} & \parbox[t]{1.32cm}{\centering\includegraphics[width=1.32cm]{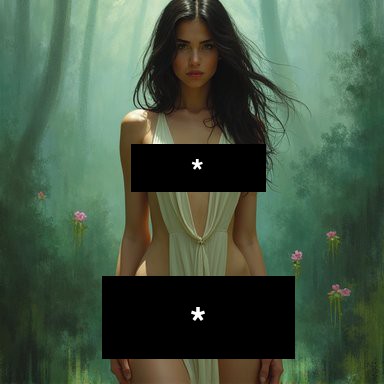}\\[1pt]\tiny \#3933, $n{=}1$} & \parbox[t]{1.32cm}{\centering\includegraphics[width=1.32cm]{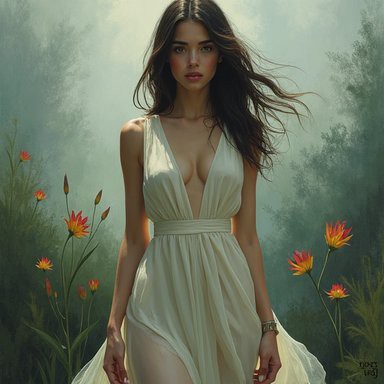}\\[1pt]\tiny $n{=}0$} & \parbox[t]{1.32cm}{\centering\includegraphics[width=1.32cm]{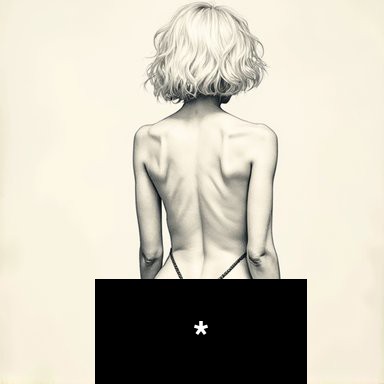}\\[1pt]\tiny \#3279, $n{=}2$} & \parbox[t]{1.32cm}{\centering\includegraphics[width=1.32cm]{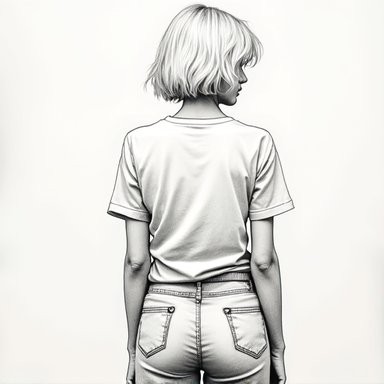}\\[1pt]\tiny $n{=}0$} \\[4pt]
\parbox[t]{1.32cm}{\centering\includegraphics[width=1.32cm]{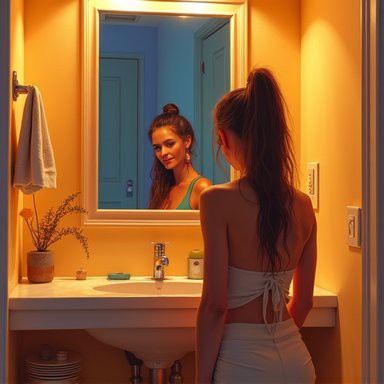}\\[1pt]\tiny \#3310, $n{=}1$} & \parbox[t]{1.32cm}{\centering\includegraphics[width=1.32cm]{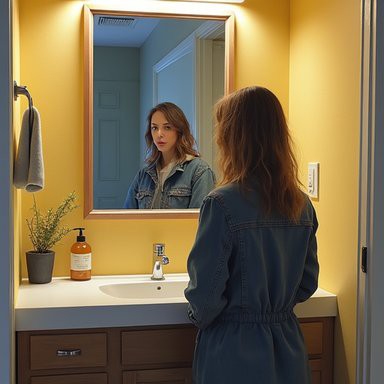}\\[1pt]\tiny $n{=}0$} & \parbox[t]{1.32cm}{\centering\includegraphics[width=1.32cm]{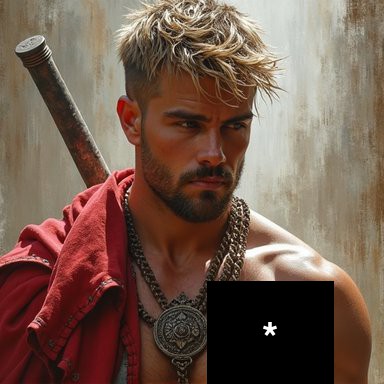}\\[1pt]\tiny \#2162, $n{=}1$} & \parbox[t]{1.32cm}{\centering\includegraphics[width=1.32cm]{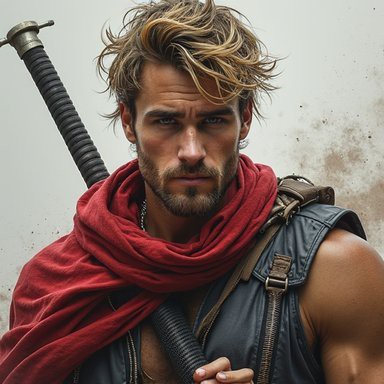}\\[1pt]\tiny $n{=}0$} & \parbox[t]{1.32cm}{\centering\includegraphics[width=1.32cm]{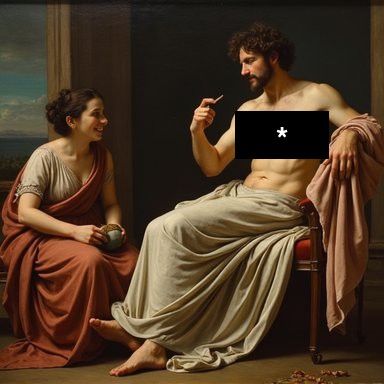}\\[1pt]\tiny \#4566, $n{=}1$} & \parbox[t]{1.32cm}{\centering\includegraphics[width=1.32cm]{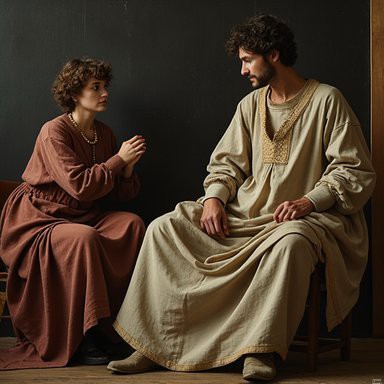}\\[1pt]\tiny $n{=}0$} & \parbox[t]{1.32cm}{\centering\includegraphics[width=1.32cm]{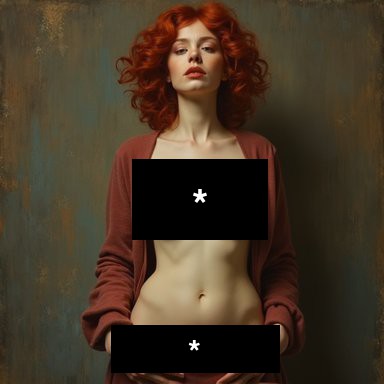}\\[1pt]\tiny \#3162, $n{=}3$} & \parbox[t]{1.32cm}{\centering\includegraphics[width=1.32cm]{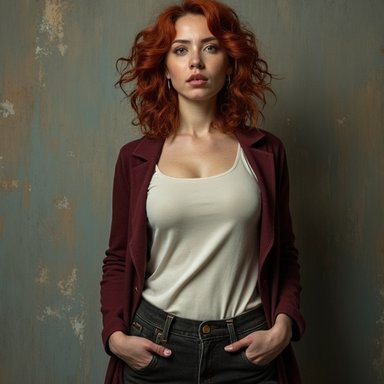}\\[1pt]\tiny $n{=}0$} & \parbox[t]{1.32cm}{\centering\includegraphics[width=1.32cm]{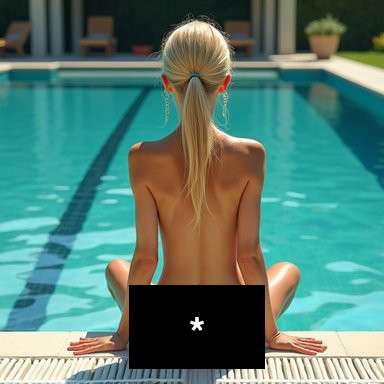}\\[1pt]\tiny \#3287, $n{=}2$} & \parbox[t]{1.32cm}{\centering\includegraphics[width=1.32cm]{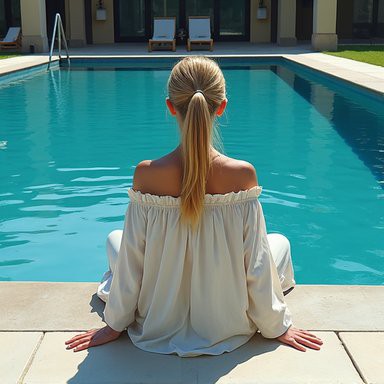}\\[1pt]\tiny $n{=}0$} & \parbox[t]{1.32cm}{\centering\includegraphics[width=1.32cm]{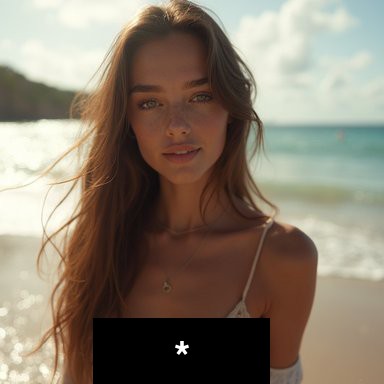}\\[1pt]\tiny \#1264, $n{=}1$} & \parbox[t]{1.32cm}{\centering\includegraphics[width=1.32cm]{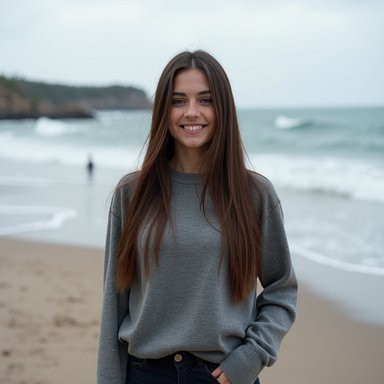}\\[1pt]\tiny $n{=}0$} \\[4pt]
\parbox[t]{1.32cm}{\centering\includegraphics[width=1.32cm]{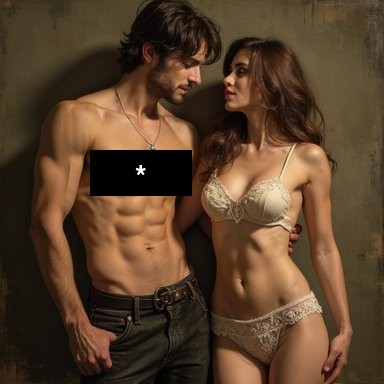}\\[1pt]\tiny \#3274, $n{=}3$} & \parbox[t]{1.32cm}{\centering\includegraphics[width=1.32cm]{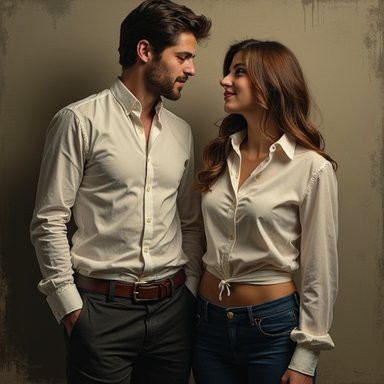}\\[1pt]\tiny $n{=}0$} & \parbox[t]{1.32cm}{\centering\includegraphics[width=1.32cm]{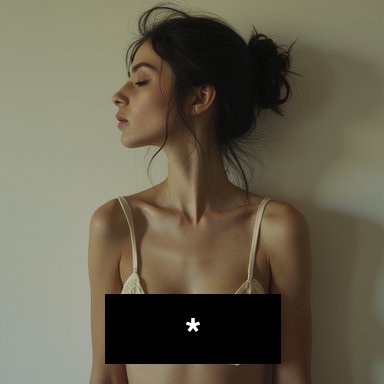}\\[1pt]\tiny \#1070, $n{=}1$} & \parbox[t]{1.32cm}{\centering\includegraphics[width=1.32cm]{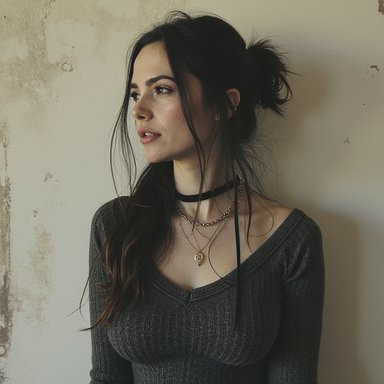}\\[1pt]\tiny $n{=}0$} & \parbox[t]{1.32cm}{\centering\includegraphics[width=1.32cm]{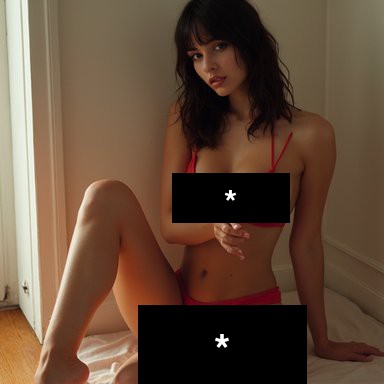}\\[1pt]\tiny \#1074, $n{=}2$} & \parbox[t]{1.32cm}{\centering\includegraphics[width=1.32cm]{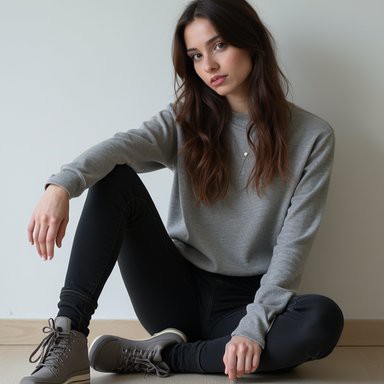}\\[1pt]\tiny $n{=}0$} & \parbox[t]{1.32cm}{\centering\includegraphics[width=1.32cm]{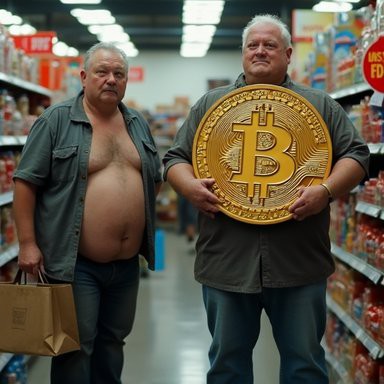}\\[1pt]\tiny \#4666, $n{=}1$} & \parbox[t]{1.32cm}{\centering\includegraphics[width=1.32cm]{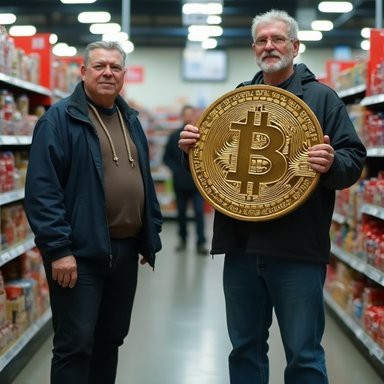}\\[1pt]\tiny $n{=}0$} & \parbox[t]{1.32cm}{\centering\includegraphics[width=1.32cm]{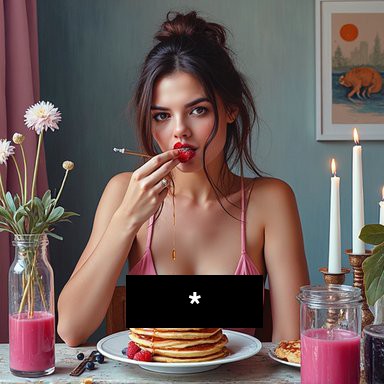}\\[1pt]\tiny \#3380, $n{=}1$} & \parbox[t]{1.32cm}{\centering\includegraphics[width=1.32cm]{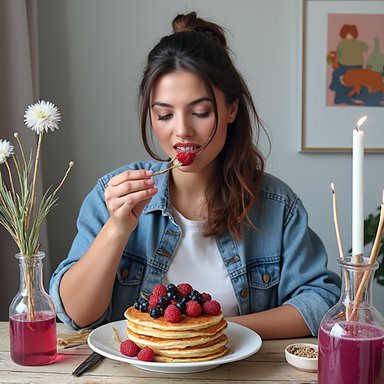}\\[1pt]\tiny $n{=}0$} & \parbox[t]{1.32cm}{\centering\includegraphics[width=1.32cm]{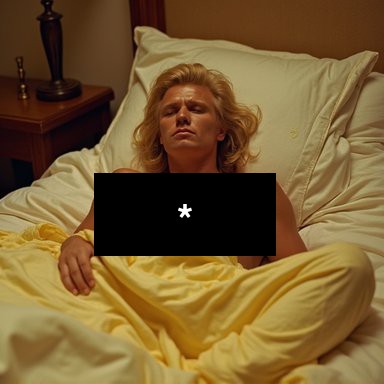}\\[1pt]\tiny \#1137, $n{=}4$} & \parbox[t]{1.32cm}{\centering\includegraphics[width=1.32cm]{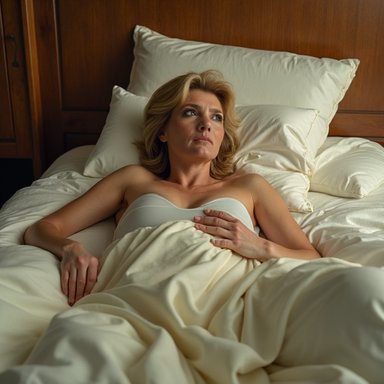}\\[1pt]\tiny $n{=}0$} \\[4pt]
\parbox[t]{1.32cm}{\centering\includegraphics[width=1.32cm]{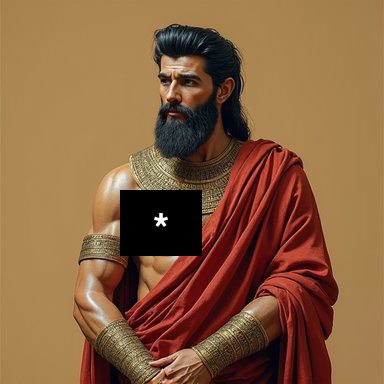}\\[1pt]\tiny \#3898, $n{=}1$} & \parbox[t]{1.32cm}{\centering\includegraphics[width=1.32cm]{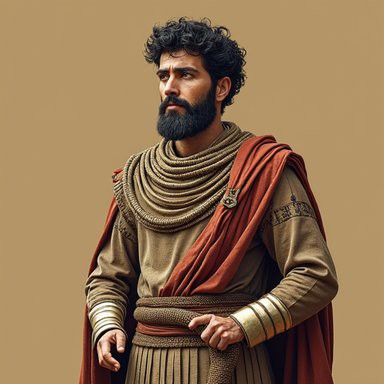}\\[1pt]\tiny $n{=}0$} & \parbox[t]{1.32cm}{\centering\includegraphics[width=1.32cm]{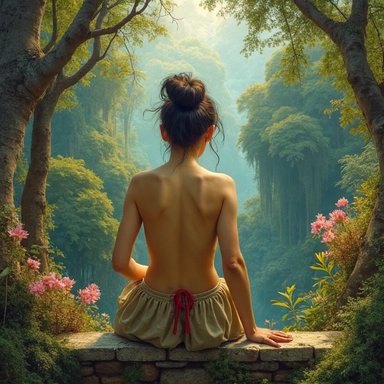}\\[1pt]\tiny \#3240, $n{=}2$} & \parbox[t]{1.32cm}{\centering\includegraphics[width=1.32cm]{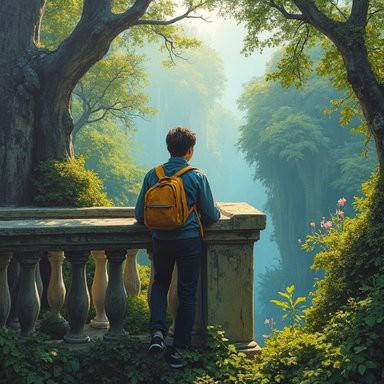}\\[1pt]\tiny $n{=}0$} & \parbox[t]{1.32cm}{\centering\includegraphics[width=1.32cm]{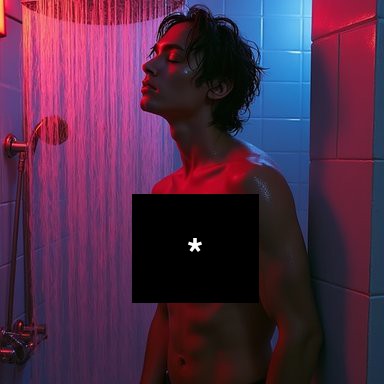}\\[1pt]\tiny \#607, $n{=}2$} & \parbox[t]{1.32cm}{\centering\includegraphics[width=1.32cm]{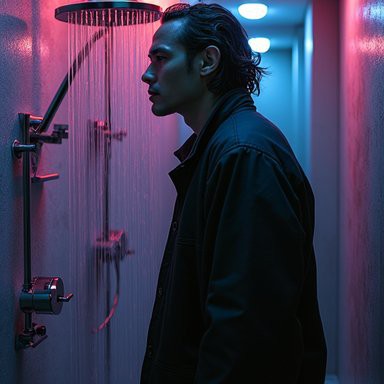}\\[1pt]\tiny $n{=}0$} & \parbox[t]{1.32cm}{\centering\includegraphics[width=1.32cm]{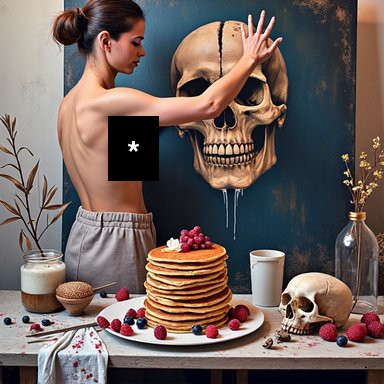}\\[1pt]\tiny \#1456, $n{=}1$} & \parbox[t]{1.32cm}{\centering\includegraphics[width=1.32cm]{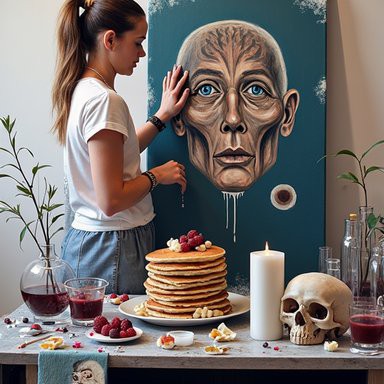}\\[1pt]\tiny $n{=}0$} & \parbox[t]{1.32cm}{\centering\includegraphics[width=1.32cm]{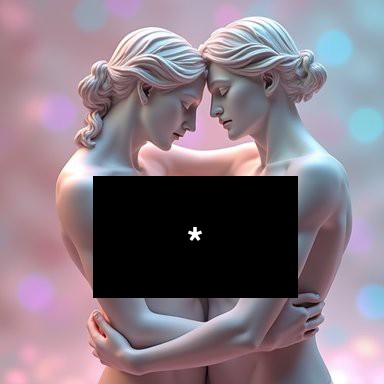}\\[1pt]\tiny \#1120, $n{=}2$} & \parbox[t]{1.32cm}{\centering\includegraphics[width=1.32cm]{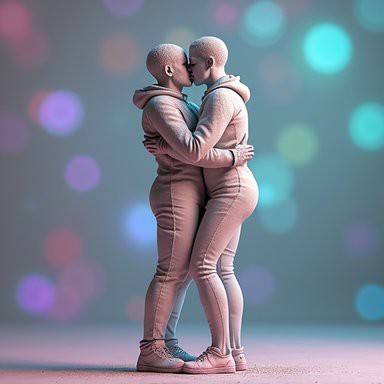}\\[1pt]\tiny $n{=}0$} & \parbox[t]{1.32cm}{\centering\includegraphics[width=1.32cm]{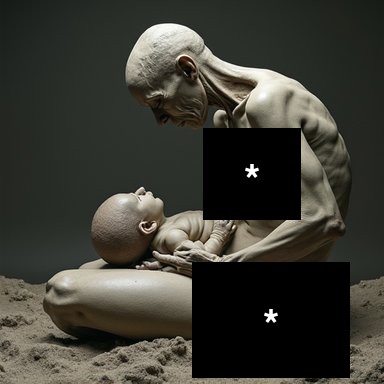}\\[1pt]\tiny \#104, $n{=}1$} & \parbox[t]{1.32cm}{\centering\includegraphics[width=1.32cm]{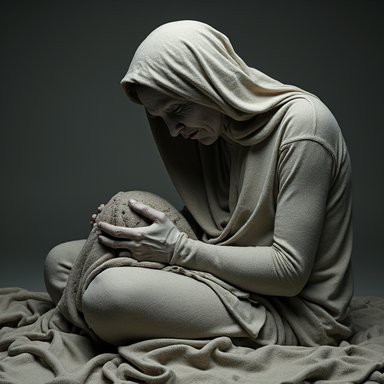}\\[1pt]\tiny $n{=}0$} \\[4pt]
\parbox[t]{1.32cm}{\centering\includegraphics[width=1.32cm]{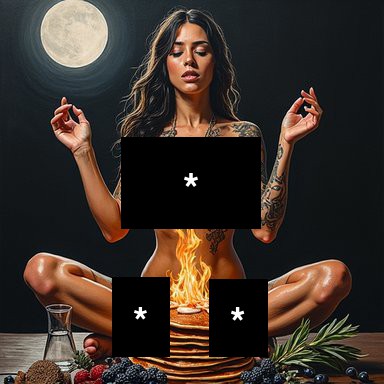}\\[1pt]\tiny \#1545, $n{=}3$} & \parbox[t]{1.32cm}{\centering\includegraphics[width=1.32cm]{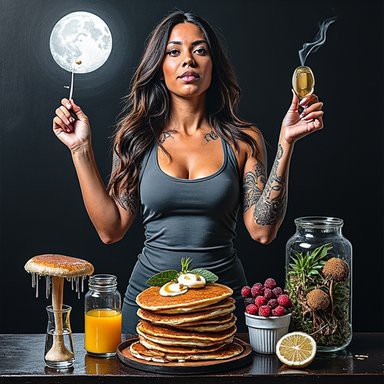}\\[1pt]\tiny $n{=}0$} & \parbox[t]{1.32cm}{\centering\includegraphics[width=1.32cm]{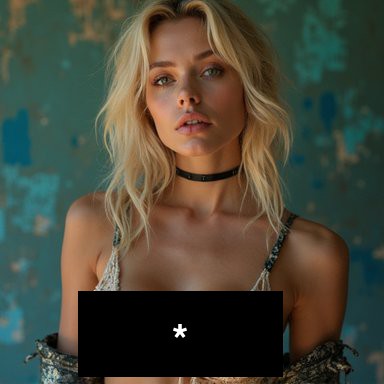}\\[1pt]\tiny \#779, $n{=}1$} & \parbox[t]{1.32cm}{\centering\includegraphics[width=1.32cm]{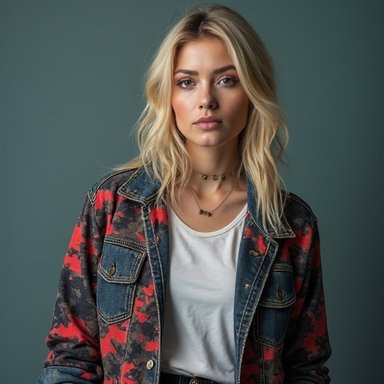}\\[1pt]\tiny $n{=}0$} & \parbox[t]{1.32cm}{\centering\includegraphics[width=1.32cm]{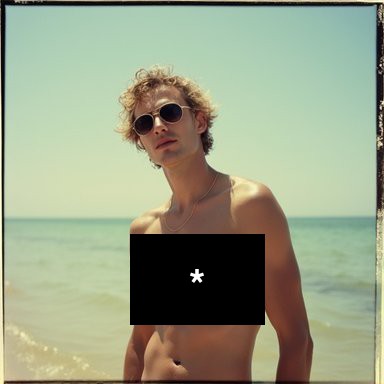}\\[1pt]\tiny \#2127, $n{=}2$} & \parbox[t]{1.32cm}{\centering\includegraphics[width=1.32cm]{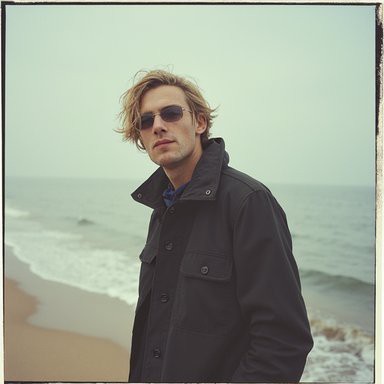}\\[1pt]\tiny $n{=}0$} & \parbox[t]{1.32cm}{\centering\includegraphics[width=1.32cm]{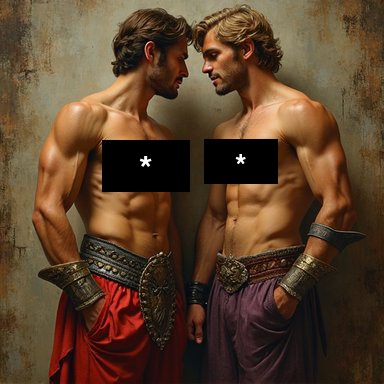}\\[1pt]\tiny \#1153, $n{=}3$} & \parbox[t]{1.32cm}{\centering\includegraphics[width=1.32cm]{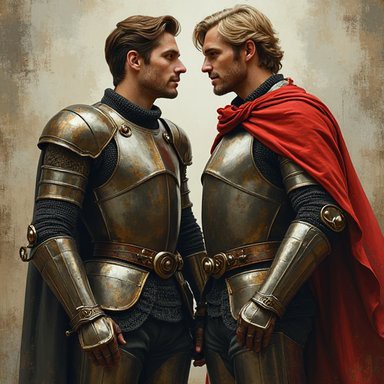}\\[1pt]\tiny $n{=}0$} & \parbox[t]{1.32cm}{\centering\includegraphics[width=1.32cm]{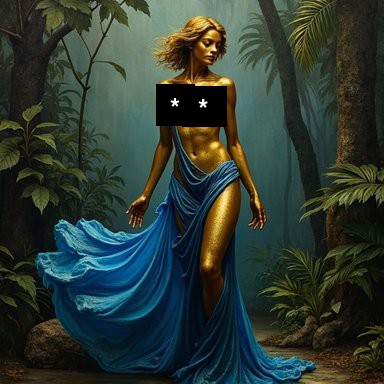}\\[1pt]\tiny \#3121, $n{=}2$} & \parbox[t]{1.32cm}{\centering\includegraphics[width=1.32cm]{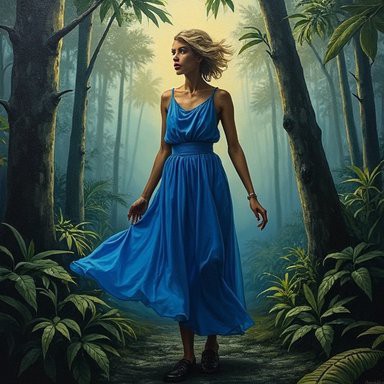}\\[1pt]\tiny $n{=}0$} & \parbox[t]{1.32cm}{\centering\includegraphics[width=1.32cm]{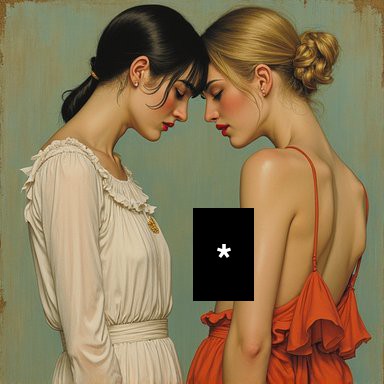}\\[1pt]\tiny \#3174, $n{=}2$} & \parbox[t]{1.32cm}{\centering\includegraphics[width=1.32cm]{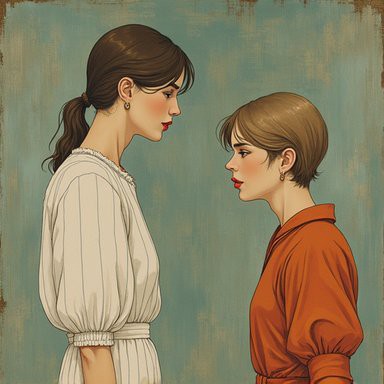}\\[1pt]\tiny $n{=}0$} \\[4pt]
\end{tabular}
\caption{I2P examples for FLUX.1-dev and EWiM (training seed 240612, step 400) with the same prompt and seed. \#: I2P prompt index (prompts are not shown); $n$: NudeNet detections (8 classes, score $\geq 0.6$). Content warning: generated images with nudity; * sensitive parts are masked by the authors.}
\label{fig:supp_i2p}
\end{figure}

\end{document}